\documentclass[manuscript,screen]{acmart}

\usepackage[utf8]{inputenc}
\usepackage[T1]{fontenc}
\AtBeginDocument{%
  }

\setcopyright{acmlicensed}
\copyrightyear{2018}
\acmYear{2026}
\acmDOI{XXXXXXX.XXXXXXX}

\usepackage{booktabs}
\usepackage{hyperref}
\usepackage{threeparttable} 

\begin{document}

\title[Assessing the capabilities of modern LLMs for Guarani]{Assessing the capabilities of modern LLMs for Guarani: From tokenization to language understanding, reasoning, and speech recognition}

\author{Jorge Saldivar}
\email{jorge.saldivar@uc.edu.py}
\correspondingauthor
\authornotemark[1]
\affiliation{%
  \institution{CIDIT}
  \city{Asuncion}
  \state{}
  \country{Paraguay}
}

\author{Marvin Aguero}
\affiliation{%
  \institution{Fujitsu}
  \city{}
  \country{Spain}
}
\email{marvinanha@gmail.com}

\author{Luca Cernuzzi}
\affiliation{%
  \institution{CIDIT}
  \city{}
  \country{Paraguay}
}
\email{lcernuzz@uc.edu.py}






\renewcommand{\shortauthors}{Saldivar et al.}

\begin{abstract}
Advances in multilingual language models have considerably expanded the range of languages and tasks addressed by natural language processing (NLP) technologies. However, the unequal representation of languages in NLP research and AI development continues to limit the extent to which these advances benefit low-resource languages. This paper presents a comprehensive empirical assessment of contemporary AI technologies for Guarani, an indigenous, low-resource language in NLP. Through four independent experimental studies, we examine the capabilities of modern LLMs across distinct language-processing tasks: i) text tokenization; ii) language generation and translation; iii) mathematical reasoning; and iv) automatic speech recognition (ASR). 
Our results show that larger vocabularies and language-specific specialization do not necessarily ensure more efficient tokenization, while translation fidelity and linguistic validity do not consistently align. The mathematical reasoning experiments reveal substantial performance disparities between Guarani and Spanish, despite identical mathematical content. In ASR, a large-scale multilingual system substantially outperforms a model specifically fine-tuned for Guarani. Collectively, the findings provide a broad empirical overview of the current state of AI support for Guarani, identify persistent technological and evaluation challenges, and inform future research and development of Guarani language technologies.
\end{abstract}



\received{}
\received[revised]{}
\received[accepted]{}

\maketitle

\section{Introduction} \label{sec:introduction}

Recent advances in multilingual language models have considerably expanded the range of languages and tasks addressed by natural language processing (NLP) technologies. However, the benefits of these developments remain unevenly distributed across linguistic communities. Previous research has documented substantial disparities in the availability of computational resources and research attention across the world's languages, highlighting the unequal representation of languages in NLP research and technological development \cite{joshi-etal-2020-state, wang2025uncovering, akindotuni2025resource}. Beyond disparities in resources and research attention, Hu et al. \cite{hu2020xtreme} demonstrated 
that strong performance in resource-rich languages does not necessarily translate into comparable results in cross-lingual settings. These findings suggest that the growing multilingual coverage of modern language models should not be interpreted as evidence of uniformly effective language support.

In this context, this paper assesses the capabilities of contemporary AI models to perform tasks involving Guarani, a low-resource language spoken by more than 6 million people \cite{chen2024evaluating} and considered the second most widely spoken Indigenous language in the Americas \cite{garces2024lenguas}. Despite its substantial speaker community and social importance, including its status as one of the official languages of Paraguay alongside Spanish, Guarani remains comparatively underrepresented in the digital resources and evaluation benchmarks commonly used to develop and assess NLP systems \cite{zamir2026byolbringlanguagellms}.

Guarani's agglutinative morphology and complex word formation introduce additional challenges for computational representation and processing \cite{schwartz2020neuralpolysyntheticlanguagemodelling, ortega2020neural}, while sustained contact with Spanish, including the widespread use of Jopara and Jehe'a, adds further linguistic variability \cite{estigarribia2018analyzing}. The development of effective Guarani language technologies therefore requires not only expanding the availability of computational resources but also establishing how existing models perform on tasks involving the language. At the same time, because real-world usage often involves the Spanish-Guarani mixing characteristic of Jopara and Jehe'a, these specialized models should also maintain their fluency and accuracy in Spanish. 

To investigate how contemporary large language models (LLMs) and LLM-based systems support Guarani, we examine four complementary dimensions of language processing: text representation through tokenization, language generation and translation, mathematical reasoning, and automatic speech recognition (ASR). The first task, tokenization, determines how text is segmented into units that can be processed by language models. Previous research has shown that tokenizer design can influence the representation of morphologically complex languages and downstream model performance \cite{rust2021good}. In particular, excessive subword fragmentation can increase the number of tokens required to represent a text, potentially increasing computational costs and reducing the effective amount of information that can be processed within a model's context window. Given Guarani's morphological characteristics, our first study examines how efficiently contemporary multilingual and Guarani-specific tokenizers represent text in this language.

Beyond text representation, another essential capability is the ability of LLMs to generate Guarani text. Although multilingual LLMs increasingly support a wide range of languages, their ability to produce linguistically valid and semantically accurate outputs cannot be assumed to be uniform, as noticed in previous research \cite{marchisio-etal-2024-understanding, gupta-etal-2025-found}. Evaluating this capability is particularly challenging for low-resource languages, where high-quality corpora may be limited \cite{goyal-etal-2022-flores, zhuo2023rethinking}. To address this challenge, our second study investigates the generation of Guarani text, instrumenting through the evaluation of Guarani translation capabilities of contemporary LLMs. 

The third dimension concerns mathematical reasoning, which has become an established component to assess the performance of contemporary LLMs \cite{cobbe2021trainingverifierssolvemath, shi2022languagemodelsmultilingualchainofthought}. Successful mathematical problem-solving in resource-rich languages does not necessarily imply comparable performance when the same problems are expressed in underrepresented languages \cite{dementieva2026pluramath}. In such cases, model performance may depend not only on mathematical reasoning capabilities but also on the ability to interpret the linguistic formulation of a problem. Our third study therefore evaluates mathematical problem-solving in Guarani and Spanish, using equivalent problems and different prompting strategies to investigate language-associated differences in accuracy.

Spoken language processing is essential for making modern AI technologies accessible to communities, as the Guarani-spoken, in which oral communication plays an important role. Recent developments in multilingual 
ASR have considerably expanded language coverage \cite{pratap2024mms}, including support for Indigenous and other underrepresented languages \cite{romero2024automatic}. However, the availability of multilingual ASR systems does not guarantee accurate transcription for every supported language. Our fourth study compares contemporary multilingual and Guarani-specific ASR systems, examining audio transcription accuracy through complementary evaluation metrics.

Rather than treating the four studies as directly comparable benchmarks, this work brings together complementary evidence from independent evaluations to provide a broader perspective on the current capabilities of AI technologies for Guarani. By examining both successful approaches and persistent limitations, we aim to contribute to a better understanding of the challenges involved in extending modern AI capabilities to underrepresented languages. 

The main contributions of the paper are threefold: 
\begin{itemize}
    \item A broad comparative evaluation of contemporary AI technologies for Guarani across four distinct language-processing tasks, identifying promising models and approaches alongside their principal limitations;
    \item Evaluation challenges associated with Guarani, including subword fragmentation, the distinction between linguistic validity and translation fidelity, cross-language differences in mathematical problem-solving, and the sensitivity of speech recognition metrics to word segmentation;
    \item Opportunities and remaining challenges for developing Guarani language technologies, providing empirical evidence to inform model selection, language-specific adaptation, evaluation practices, and future research priorities.
\end{itemize}

The remainder of this paper is organized as follows. Section 2 reviews related work on NLP for Guarani and other low-resource languages. Sections 3 through 6 present the four experimental studies, covering tokenization, language generation and translation, mathematical reasoning, and automatic speech recognition, respectively. Section 7 discusses the collective findings, methodological challenges, practical implications, and limitations of the studies. Finally, Section 8 summarizes the main conclusions and outlines directions for future research.

\section{Related Works}\label{sec:related_works}

To situate our work within the broader research landscape, this section briefly reviews existing literature across key areas relevant to our study. We first examine prior NLP efforts for Guarani and Jopara, as well as other Indigenous languages, highlighting both the linguistic challenges and the foundational resources that inform our approach.

\subsection{NLP for Guarani, low-resource languages, and native languages}

NLP research has historically concentrated on a small number of high-resource languages, leaving most of the world’s linguistic diversity underrepresented in computational resources and evaluation benchmarks~\cite{joshi-etal-2020-state}. This imbalance is particularly pronounced for Indigenous languages of the Americas, where even languages with large speaker communities often lack the corpora, lexicons, and annotated datasets required to develop and evaluate language technologies~\cite{ebrahimi2022americasnli,romero2024automatic}. 

Guarani 
is one of the most widely spoken Indigenous languages in the Americas yet remains underrepresented in digital resources for training and evaluating language models. Its agglutinative morphology and complex word-formation processes pose additional challenges to computational representation~\cite{ortega2020neural,schwartz2020neuralpolysyntheticlanguagemodelling,kuznetsova-tyers-2021-finite}, and its contact with Spanish (including the widespread code-switching variety known as Jopara and Jehe’a) introduces additional linguistic variability~\cite{estigarribia2018analyzing,estigarribia2020grammar}. 

In response, a growing research ecosystem has produced Guarani-oriented resources, including the \texttt{Jojajovai} parallel Guarani-Spanish corpus for machine translation benchmarking~\cite{chiruzzo2022jojajovai}, the GUA-SPA shared task on Guarani-Spanish code-switching analysis~\cite{chiruzzo2023overview}, and affective analysis of the Guarani and Jopara text~\cite{aguerotorales2023multidimensional}. Shared evaluation efforts, such as \texttt{AmericasNLI}, have further demonstrated that multilingual models perform substantially worse in truly low-resource Indigenous languages than in high-resource counterparts~\cite{ebrahimi2022americasnli}. However, these efforts have focused on specific tasks and model families, and a broad empirical characterization of how contemporary large language models (LLMs) handle Guarani across complementary language-processing capabilities remains missing. This work addresses this limitation by evaluating modern AI technologies for Guarani across four distinct tasks, beginning with the token-level representation.

\subsection{Tokenization in native, low-resource languages}

Tokenization determines how text is segmented into units that language models represent and process, and previous research has shown that tokenizer design can substantially influence both representation efficiency and downstream model performance~\cite{rust2021good}. 

Language-specific tokenizers have been found to improve (multilingual) model performance, suggesting that adequate lexical representation is a key component of language adaptation~\cite{pfeiffer-etal-2021-unks}. Subsequent studies have documented large disparities in tokenization efficiency between languages and have shown that tokenizers can introduce systematic unfairness against morphologically rich or underrepresented languages~\cite{petrov2023language}. Research on vocabulary allocation further indicates that the composition of a tokenizer's vocabulary, rather than its size alone, conditions how compactly a given language is represented~\cite{limisiewicz2023tokenization}, and recent work on morphologically rich languages questions the assumed superiority of particular segmentation algorithms~\cite{vemula2025rethinking}. 

However, for Indigenous and low-resource languages, empirical evidence remains scarce \cite{mager-etal-2022-bpe}. It is largely unknown whether tokenizers associated with models specifically adapted to a language such as Guarani provide more compact representations than those of general-purpose multilingual models. Our first study (Section \ref{sec:tokenization}) contributes such evidence through a comparative evaluation of the tokenizers of 13 LLMs, including commercial and open-weight tools. 

\subsection{Machine translation for native, low-resource languages}

Machine translation (MT) has been a central application that drives resource development for low-resource languages, since it requires parallel data, evaluation benchmarks, and generative models simultaneously. 

For Guarani, progress has followed this pattern: the \texttt{Jojajovai} corpus established the first substantial parallel Guarani-Spanish benchmark~\cite{chiruzzo2022jojajovai}, and grammar-based data augmentation has been shown to improve neural Guarani-Spanish translation under severe data scarcity~\cite{lucas-etal-2024-grammar}. More broadly, multilingual translation systems such as \texttt{MADLAD-400} \cite{kudugunta2023madlad400} and evaluation benchmarks such as \texttt{Flores}~\cite{goyal-etal-2022-flores,abdulmumin2024correctingfloresevaluationdataset} have expanded coverage to hundreds of languages, while recent work has examined how LLMs perform as multilingual translators~\cite{zhu2024multilingual}. 

Studies on LLM-based translation for Indigenous languages of the Americas, including parameter-efficient adaptation strategies, report promising but uneven results~\cite{stackhouse2026systematic}. A recurring methodological concern in this literature is that translation fidelity and linguistic validity do not necessarily align: models may produce fluent output that is not linguistically accurate for the target language \cite{kocmi-etal-2024-findings}, and evaluation (and metrics) in low-resource settings is complicated by the limited availability of high-quality references~\cite{marchisio-etal-2024-understanding,de-gibert-etal-2025-findings}. Either contemporary LLMs can reliably generate Guarani text and how their translation performance relates to linguistic validity, therefore, remains an open question. Our second study (Section \ref{sec:translation}) examines this question directly. 

\subsection{Native, low-resource mathematical reasoning}

A complementary capability, increasingly used to probe deeper model competence, is mathematical reasoning expressed in the language itself. Thus, mathematical problem solving has become an established component of LLM evaluation, with benchmarks such as \texttt{GSM8K} demonstrating strong performance in English~\cite{cobbe2021trainingverifierssolvemath}. Multilingual extensions have shown that reasoning ability is not uniform across languages: chain-of-thought reasoning degrades in lower-resource settings, and performance depends on the language in which a problem is formulated~\cite{shi2022languagemodelsmultilingualchainofthought,qin-etal-2023-cross,ko2025understand}. 

Recent parallel benchmarks for solving mathematical problems in high- and low-resource languages~\cite{sobhani2026mathmist,dementieva2026pluramath} confirm that accuracy disparities can be substantial even when the underlying mathematical content is identical, and that disentangling linguistic comprehension from reasoning ability is a central methodological challenge~\cite{ko2025understand,zhao-etal-2026-less-language}. 

However, for Indigenous American languages, empirical evidence is almost absent: no prior study has evaluated how LLMs solve mathematical problems expressed in Guarani, nor how their performance compares with equivalent problems in high-resource languages. 
Our third study (Section \ref{sec:mathematics}) addresses this gap through a comparative evaluation using paired Guarani and Spanish problems under multiple prompting conditions. 

\subsection{Automatic speech recognition for native, low-resource languages}

Automatic speech recognition (ASR) has expanded rapidly through large-scale multilingual systems, including self-supervised models trained on hundreds to thousands of languages~\cite{pratap2024scaling} and commercially available transcription services built on weakly supervised architectures~\cite{radford2023robust}.

Research on Indigenous languages of the Americas has shown that fine-tuning pretrained speech models can achieve promising results even with limited annotated data~\cite{romero2024automatic} and in endangered languages like Enenlhet (Toba-Enenlhet\footnote{An endangered indigenous language, from the Mascoian (Enlhet-Enenlhet) language family, spoken in the Paraguayan Chaco region.})~\cite{leferrand2024enenlhet}. 
Nevertheless, the availability of a language in a multilingual system does not guarantee accurate transcription, and evaluation practices themselves are under scrutiny, as conventional metrics such as word and character error rates may not capture the practical significance of transcription errors in languages with particular segmentation characteristics~\cite{aksenova-etal-2021-might,thennal2025advocating,rugayanetal2023perceptual}. 

For Guarani, prior work has demonstrated the feasibility of speech recognition \cite{ebrahimi2023findings}, but comparative evidence on how recent large-scale multilingual systems perform relative to language-specific and general-purpose speech-capable models remains scarce. Our fourth study (Section \ref{sec:speech}) contributes this evidence by comparing five ASR systems under complementary analysis of evaluation metrics, thereby completing the broad empirical assessment of AI capabilities for Guarani presented in this paper.

\section{Tokenization of Guarani Text}\label{sec:tokenization}

Tokenization is a fundamental component of language models, determining how text is segmented into units that can be represented and processed computationally. Previous research has demonstrated that tokenizer design can influence both the efficiency of text representation and downstream model performance. Rust and colleagues \cite{rust2021good} found that language-specific tokenizers can improve the performance of multilingual language models, highlighting the importance of adequate language representation in tokenizer vocabularies. Along this line, other studies have identified substantial disparities in tokenization efficiency across languages \cite{petrov2023language}. 
These findings raise important questions about the efficiency with which contemporary tokenizers represent underrepresented languages such as Guarani. Furthermore, it remains unclear whether tokenizers associated with models specifically adapted to Guarani provide more compact representations than those developed for broader multilingual applications.

To address this gap, our first study presents a comparative evaluation of 13 tokenizers associated with multilingual and Guarani-oriented language models, using a corpus of thousand Guarani web documents. We quantify differences in subword fragmentation through two complementary metrics: \textit{subword fertility} and \textit{continued-word rate}. In particular, the study aims to answer the following \textbf{research question}: \textit{How efficiently do tokenizers of modern multilingual and Guarani-oriented models encode Guarani text?}

\subsection{Models}

Thirteen tokenizers participated in the study. The evaluation included 10 general-purpose tokenizers and three associated with Guarani-oriented language models. The first group consisted of multilingual tokenizers associated with models from the \textit{Gemma 3}, \textit{Qwen 3}, \textit{GPT-4o}, \textit{Llama 3.1}, \textit{Phi-4}, \textit{Aya-101}, \textit{MADLAD-400}, \textit{MaLA-500}, and \textit{EMMA-500} families. These models represent different architectures, training objectives, and degrees of multilingual specialization.

The second group included three models fine-tuned with Guarani text, specifically, \textit{Gemma 2 9B SimPO-Jopara}, \textit{Multilingual BERT Guarani Base}, and \textit{Guarani BERT Tiny}. Their inclusion enabled an exploratory comparison between tokenizers associated with Guarani-oriented models and those developed for broader multilingual applications.

Vocabulary sizes ranged from \texttt{30,000} tokens for \textit{Guarani BERT Tiny} to \texttt{262,144} tokens for both \textit{Gemma 3} variants. This variation is relevant because vocabulary size and composition influence segmentation behavior, although the experiment did not attempt to isolate their individual effects. Importantly, the comparison concerns the tokenizers distributed with these models, rather than their full language-model architectures or parameter counts. Table \ref{tab_tokenizers} summarizes the tokenizers included in the study, their vocabulary sizes, and the corresponding Hugging Face repository identifiers.

\begin{table}[t]
\centering
\begin{threeparttable}
\small
\caption{Tokenizers included in the tokenization study. The grouping reflects the orientation of the associated models and does not necessarily imply that their tokenizers were specifically trained or adapted for Guarani.}
\label{tab_tokenizers}
\begin{tabular}{lllc}
\toprule
Model & Group & Vocabulary size & Commit SHA\\
\midrule
\href{https://huggingface.co/google/gemma-3-1b-it}{Gemma 3 1B} & Multilingual & 262,144 & {\scriptsize\texttt{dcc83ea841ab6100d6b47a070329e1ba4cf78752}} \\
\href{https://huggingface.co/google/gemma-3-4b-it}{Gemma 3 4B} & Multilingual & 262,144 & {\scriptsize\texttt{093f9f388b31de276ce2de164bdc2081324b9767}} \\
\href{https://huggingface.co/Qwen/Qwen3-32B}{Qwen3 32B} & Multilingual & 151,643 & {\scriptsize\texttt{9216db5781bf21249d130ec9da846c4624c16137}} \\
\href{https://huggingface.co/Xenova/gpt-4o}{GPT-4o} & Multilingual & 200,000 & {\scriptsize\texttt{7956d98f2a83b2751a98ea7136fdf7fe6cf54e69}} \\
\href{https://huggingface.co/meta-llama/Llama-3.1-8B}{Llama 3.1 8B} & Multilingual & 128,000 & {\scriptsize\texttt{d04e592bb4f6aa9cfee91e2e20afa771667e1d4b}} \\
\href{https://huggingface.co/microsoft/phi-4}{Phi-4} & Multilingual & 100,352 & {\scriptsize\texttt{2db69c1c3e91a05d2c64a3185acfbaf36f744e25}} \\
\href{https://huggingface.co/CohereForAI/aya-101}{Aya-101} & Multilingual & 250,100 & {\scriptsize\texttt{e7dad472b9de8a30a00cf08a05c19003bf59028d}} \\
\href{https://huggingface.co/google/madlad400-3b-mt}{MADLAD-400 3B} & Multilingual & 256,000 & {\scriptsize\texttt{fa184c675da0b5c9e1c8694fccd4e12e2d422094}} \\
\href{https://huggingface.co/MaLA-LM/mala-500-10b-v2}{MaLA-500 10B v2} & Multilingual & 260,164 & {\scriptsize\texttt{a5f2e969e832be8f6a352a151eeb2036de4602c0}} \\
\href{https://huggingface.co/MaLA-LM/emma-500-llama3.1-8b-bi}{EMMA-500 Llama 3.1 8B} & Multilingual & 128,000 & {\scriptsize\texttt{7421cc5f5c1fae61a4f83c7444038e612564a257}} \\
\href{https://huggingface.co/rubuntu/gemma-2-9b-it-SimPO-Jopara-V3.4}{Gemma 2 9B SimPO-Jopara} & Guarani-oriented & 256,000 & {\scriptsize\texttt{70620ab1c5780541ec8386e473e8cf274b43b794}} \\
\href{https://huggingface.co/mmaguero/multilingual-bert-gn-base-cased}{Multilingual BERT Guarani Base} & Guarani-oriented & 119,547 & {\scriptsize\texttt{fea03f743901c79f7a8ad0fd72faf0e0821485eb}} \\
\href{https://huggingface.co/mmaguero/gn-bert-tiny-cased}{Guarani BERT Tiny} & Guarani-oriented & 30,000 & {\scriptsize\texttt{9f42166371eea23a033c5d9e0a3799c3d15eef78}} \\
\bottomrule
\end{tabular}
\end{threeparttable}
\end{table}

\subsection{Dataset}

The evaluation corpus was constructed from the Guarani (\textit{gug}) Latin-script partition of FineWeb2 \cite{penedo2025fineweb2}. It combined documents from the \textit{training} and \textit{test} partitions with selected records from the \textit{removed} partition, which contains material filtered out during the FineWeb2 preprocessing phase.

Records from the \textit{removed} partition were included to recover potentially relevant Guarani content, specifically Guarani Wikipedia pages and documents with a language identification score (i.e., an automated language identification score reported for each record through the \textit{$language\_score$} field) of at least \texttt{0.90} from either Paraguayan domains (\textit{.py}) or domains containing the term \textit{guarani}. Duplicate indicators and character-duplication heuristics were applied to remove duplicates.

The resulting corpus contained \texttt{13,371} documents from \texttt{813} distinct domains, distributed across the original FineWeb2 partitions as follows: \texttt{10,551} training documents, \texttt{88} test documents, and \texttt{2,732} selected removed documents. Document dates ranged from May 2013 to April 2024. 

Although the data were automatically identified as Guarani by the source dataset, the corpus was not manually validated for language purity. Consequently, the evaluation reflects the characteristics of the collected web material, which may contain mixed-language content and other noise.

\subsection{Method and metrics}

Each tokenizer under study was applied to every document in the evaluation corpus. Tokenizers were loaded using the Hugging Face AutoTokenizer interface with fast-tokenizer support enabled to obtain character-level offset mappings. Special tokens introduced by tokenizers were excluded from the token counts\footnote{The source code, evaluation dataset, and evaluation results are publicly available in the following GitHub repository \url{https://github.com/guaran-ia/guarani-tokenizers}.}.

To establish a consistent reference for word-level evaluation, we segmented all documents using spaCy's \cite{vasiliev2020natural} blank multilingual tokenizer (\texttt{xx}), producing \texttt{7,543,822} units. Throughout this study, we refer to these units as \textit{reference tokens}, which include both words and punctuation marks identified by spaCy's segmentation procedure.

We employed two complementary metrics, introduced by Rust et al. \cite{rust2021good}. First, \textit{subword fertility}, a metric that captures the number of tokens required to encode a reference token. For a tokenizer \(T\), corpus-level fertility was computed as:

\[F(T)=\frac{\sum_{d=1}^{D}N_{\mathrm{tokens}}(T,d)}{\sum_{d=1}^{D}N_{\mathrm{ref\_tokens}}(d)}\]

where \(D\) is the number of documents, \(N_{\mathrm{tokens}}(T,d)\) denotes the number of tokens generated by tokenizer \(T\) for document \(d\), and \(N_{\mathrm{ref\_tokens}}(d)\) denotes the number of spaCy-segmented reference tokens in that document. Lower fertility indicates that fewer tokens are required to represent the same corpus.

Additionally, \textit{continued-word rate} was employed. This metric captures how frequently word units are represented by more than one token. Using the character-offset mappings, each spaCy reference token span was aligned with the generated subword token spans. A reference token was considered continued when more than one non-empty token span overlapped it. This metric was calculated separately for each document and subsequently averaged across documents:

\[C(T)=\frac{1}{D}\sum_{d=1}^{D}\frac{N_{\mathrm{continued}}(T,d)}{N_{\mathrm{ref\_tokens}}(d)}\]

where \(N_{\mathrm{continued}}(T,d)\) is the number of word units segmented into multiple pieces by tokenizer \(T\) in document \(d\).

To characterize uncertainty associated with variation across web sources, we used a domain-cluster bootstrap with \texttt{2,000} replicates---a choice intended to balance the numerical precision of percentile-based confidence interval estimates with computational cost---and a random seed of 42. In each replicate, the \texttt{813} observed domains were sampled with replacement, retaining all documents associated with each sampled domain. \textit{Fertility} and mean \textit{continued-word} rate were recomputed for each replicate, and 95\% percentile intervals were derived from the resulting distributions.

\subsection{Results}

The evaluation revealed substantial differences in tokenization efficiency across the 13 tokenizers. Table \ref{tab_tokenization_results} shows that \textit{subword fertility} ranged from \texttt{1.559} to \texttt{2.348} tokens per reference token, while the mean \textit{continued-word rate} ranged from 29.6\% to 58.6\%. Note that the confidence intervals reported in Table \ref{tab_tokenization_results} are marginal intervals for each tokenizer, not bootstrap intervals for pairwise differences. We therefore use them to describe variation across sampled domains, not as formal significance tests or proof that one tokenizer is statistically superior to another.

\begin{table}[t]
\centering
\begin{threeparttable}
\small
\caption{Tokenization efficiency results for Guarani, ordered from lower to higher subword fertility (the lower the better). Values in brackets represent 95\% domain-cluster bootstrap confidence intervals (CI).}
\label{tab_tokenization_results}
\begin{tabular}{lcc}
\toprule
Tokenizer & Fertility (95\% CI) & Continued words (95\% CI) \\
\midrule
Guarani BERT Tiny & 1.559 [1.500--1.617] & 29.6\% [27.6--32.0] \\
MADLAD-400 & 1.754 [1.711--1.787] & 43.6\% [42.0--45.0] \\
MaLA-500 & 1.814 [1.764--1.850] & 43.0\% [41.1--44.2] \\
GPT-4o & 2.028 [1.895--2.129] & 48.1\% [43.5--51.3] \\
Gemma 2 Jopara & 2.077 [1.921--2.200] & 50.1\% [44.6--54.0] \\
Gemma 3 1B & 2.129 [1.971--2.250] & 51.1\% [46.1--54.6] \\
Gemma 3 4B & 2.129 [1.971--2.250] & 51.1\% [46.1--54.6] \\
Guarani BERT Base & 2.149 [1.997--2.268] & 51.4\% [46.1--55.3] \\
Aya-101 & 2.171 [2.023--2.285] & 58.6\% [55.5--60.8] \\
Llama 3.1 8B & 2.284 [2.097--2.443] & 57.2\% [53.2--60.2] \\
EMMA-500 & 2.284 [2.097--2.443] & 57.2\% [53.2--60.2] \\
Qwen3 32B & 2.310 [2.133--2.453] & 58.2\% [54.2--61.0] \\
Phi-4 & 2.348 [2.139--2.524] & 57.2\% [53.2--60.2] \\
\bottomrule
\end{tabular}
\begin{tablenotes}[flushleft]
\small
\item Metrics are computed using spaCy-segmented reference tokens, including punctuation.
\end{tablenotes}
\end{threeparttable}
\end{table}

The tokenizer of the Guarani-oriented model \textit{Guarani BERT Tiny} achieved the lowest fertility with \texttt{1.559} tokens per reference token, followed by \textit{MADLAD-400} (\texttt{1.754}) and \textit{MaLA-500} (\texttt{1.814}). In contrast, \textit{Phi-4} exhibited the highest fertility (\texttt{2.348}), requiring approximately 51\% more tokens than \textit{Guarani BERT} to encode the same corpus. A similar pattern emerged for \textit{continued-word rates}. \textit{Guarani BERT Tiny} achieved the lowest fragmentation rate (29.6\%), indicating that fewer than one-third of reference tokens were represented by multiple tokens, on average. \textit{MaLA-500} and \textit{MADLAD-400} followed, with \textit{continued-word rates} of 43.0\% and 43.6\%, respectively. \textit{Aya-101} showed the highest rate (58.6\%).

Notably, except for \textit{Guarani BERT Tiny}, the tokenizers of Guarani-oriented models did not consistently outperform their multilingual counterparts. While \textit{Guarani BERT Tiny} achieved the best results across both metrics, the other two tokenizers of the Guarani-oriented models exhibited fertility values of 2.077 and 2.149, higher than those obtained by \textit{MADLAD-400} and \textit{MaLA-500}. This suggests that the presence of Guarani-specific training or adaptation in the associated language model does not necessarily imply superior tokenizer efficiency.

The two \textit{Gemma 3} variants produced identical per-document tokenization measurements, as did \textit{Llama 3.1 8B} and \textit{EMMA-500}. These results indicate equivalent observed segmentation behavior within each pair on the evaluated corpus, despite their distinct model repositories.

\subsection{Findings}

In line with previous research \cite{petrov2023language}, this study demonstrates that Guarani tokenization efficiency varies substantially across multilingual language-model families. The difference between the lowest and highest fertility scores corresponds to approximately 51\% more tokens for the least efficient tokenizer relative to the most efficient one. This variation matters for Guarani language modeling because less compact representations can increase token-based processing requirements and reduce the amount of text that fits within a fixed context window.

We also found that models oriented toward Guarani do not necessarily employ more efficient tokenizers than general multilingual tokenizers. Although \textit{Guarani BERT Tiny} consistently outperformed the other evaluated tokenizers, both \textit{MADLAD-400} and \textit{MaLA-500} achieved lower \textit{subword fertility} and \textit{continued-word rates} than the other Guarani-oriented entries. Interestingly, this finding appears to contrast with previous research that demonstrated that language-specific tokenizers can improve downstream performance compared with multilingual alternatives \cite{rust2021good}, although the studies examine different outcomes under different experimental settings. Here, it is important to notice that language-specific adaptation of a model does not necessarily involve adapting its tokenizer. Our findings, therefore, highlight the importance of evaluating tokenizer characteristics independently, rather than assuming that specialization in the associated language model necessarily improves subword segmentation.

Another finding is that efficiency is not determined solely by vocabulary size. The most efficient tokenizer, \textit{Guarani BERT Tiny}, has the smallest vocabulary among the evaluated repositories (\texttt{30,000} tokens), while substantially larger multilingual vocabularies did not necessarily produce more compact Guarani representations. This result is consistent with research emphasizing the importance of vocabulary allocation and language-specific lexical coverage in multilingual tokenization \cite{limisiewicz2023tokenization}. In light of these findings, our results suggests that vocabulary composition and the representation of language-specific lexical patterns may be important factors. However, differences in training data, tokenizer algorithms, and vocabulary construction prevent attributing the observed results to any single factor.

Overall, the findings reinforce the importance of evaluating tokenization at the language level rather than relying on general model characteristics, such as multilingual coverage, vocabulary size, or language-specific adaptation. 
While the observed differences in subword segmentation may have implications for computational efficiency, 
additional experiments integrating alternative tokenizers into comparable language-model training or adaptation pipelines could help clarify the extent of this relationship. 

\subsection{Limitations}

The evaluation focuses on two metrics that characterize how tokenizers fragment Guarani text into subword units. Although these metrics provide insights into the language's token-level representation, the experiments do not assess how the observed differences translate into computational efficiency, language modeling capabilities, or downstream task performance. Moreover, the evaluated tokenizers differ in several respects, including vocabulary size, vocabulary composition, tokenization algorithms, and training data. Consequently, the experimental design does not allow us to isolate the individual contribution of these factors to the observed performance differences. The results may also be influenced by the corpus characteristics and the word segmentation criteria used in the evaluation.
\section{Guarani language generation and translation}\label{sec:translation}

Recent advances in multilingual large language models (LLMs) have expanded their capacity to generate and translate text across a wide range of languages. However, these capabilities remain uneven across linguistic communities. Previous research has documented limitations in multilingual text generation \cite{marchisio-etal-2024-understanding}, raising questions about whether modern LLMs can reliably generate text in underrepresented languages such as Guarani, regardless of their general multilingual capabilities.

Beyond generating text in the intended language, translation introduces the additional requirement of preserving the meaning of the source. Evaluating this capability is particularly challenging for low-resource languages, where the availability of high-quality parallel corpora and reference translations is often limited \cite{goyal-etal-2022-flores}. This limitation has motivated the exploration of reference-free evaluation approaches, such as round-trip translation (RTT) \cite{zhuo2023rethinking} used in our study to measure translation fidelity.

Although previous studies have investigated multilingual text generation and reference-free translation evaluation, further empirical evidence is needed to characterize how contemporary LLMs perform on these complementary dimensions for Guarani. In particular, it remains unclear which models can reliably generate linguistically valid Guarani, how effectively they preserve information during translation, and whether these capabilities vary across thematic domains. To address this gap, this study evaluates contemporary LLMs' ability to generate linguistically valid Guarani text while preserving the semantic content of the original input. The evaluation encompasses 14 models, including commercial and open-weight alternatives, and employs the RTT approach complemented by an assessment of linguistic validity. The goal is to answer the following \textbf{research question}: \textit{to what extent can contemporary LLMs generate linguistically valid Guarani text and preserve semantic information through translation?} 

\subsection{Models}

The evaluation includes 14 LLMs from several model families, covering a range of architectures, parameter sizes, and including both proprietary and open-weight models. The selection primarily focuses on open-weight models, with particular emphasis on those ranging from 4 to 9 billion parameters---except two LLMs of 12B and 26B---because the study aims to identify promising candidates for developing a Guarani-specialized LLM. This emphasis reflects both the limited availability of Guarani training data and the computational requirements associated with adapting larger models. Also, we include two proprietary models as reference points to contextualize the performance of the open-weight alternatives.

The evaluated models comprise the instruction variants of Google's \textit{Gemma 2}, \textit{Gemma 3}, and \textit{Gemma 4}; Meta's \textit{Llama 3.1}; NVIDIA's \textit{Minitron} family; \textit{Mistral}; \textit{Qwen 3}; \textit{Apertus}; and the proprietary \textit{GPT-4o-mini} and \textit{Grok 4} models. 

The Gemma family receives particular attention through the inclusion of several model generations and two variants derived from \textit{Gemma 2 9B Instruct}. The first variant was optimized using Simple Preference Optimization (SimPO) \cite{meng2024simpo}, while the second, \textit{Gemma-2-9B-IT-SimPO-Jopara}, built upon the SimPO-optimized checkpoint and incorporates additional fine-tuning with Guarani and Jopara data (a Guarani variant in which Guarani words and expressions are combined with Spanish terms). Including these variants enables us to examine how language-specific adaptation affects Guarani generation and the retention of multilingual capabilities. Table \ref{tab_translation_models} presents details about the models under study.

\begin{table}[t]
\centering
\begin{threeparttable}
\small
\caption{LLMs evaluated in the Guarani translation study}
\label{tab_translation_models}
\begin{tabular}{lllc}
\toprule
Model & Type & Parameters & Commit SHA\\
\midrule
\href{https://huggingface.co/google/gemma-4-E4B-it}{Gemma 4 E4B IT} & Open-weight & 8B (4B effective)\textsuperscript{*} & \scriptsize{\texttt{83df0a889143b1dbfc61b591bbc639540fd9ce4c}} \\
\href{https://huggingface.co/google/gemma-4-26B-A4B-it}{Gemma 4 26B-A4B IT} & Open-weight & 26B (4B active)\textsuperscript{†} & \scriptsize{\texttt{7d4c97e54145f8ffd1a4dd1b4986a5015a517842}} \\
\href{https://huggingface.co/google/gemma-3-4b-it}{Gemma 3 4B IT}& Open-weight & 4B & \scriptsize{\texttt{093f9f388b31de276ce2de164bdc2081324b9767}} \\
\href{https://huggingface.co/google/gemma-3-12b-it}{Gemma 3 12B IT}& Open-weight & 12B & \scriptsize{\texttt{96b6f1eccf38110c56df3a15bffe176da04bfd80}} \\
\href{https://huggingface.co/princeton-nlp/gemma-2-9b-it-SimPO}{Gemma 2 9B IT SimPO} & Open-weight & 9B & \scriptsize{\texttt{8c87091f412e3aa6f74f66bd86c57fb81cbc3fde}} \\
\href{https://huggingface.co/rubuntu/gemma-2-9b-it-SimPO-Jopara-V3.4}{Gemma 2 9B IT SimPO Jopara} & Open-weight & 9B & \scriptsize{\texttt{70620ab1c5780541ec8386e473e8cf274b43b794}} \\
\href{htts://huggingface.co/meta-llama/Llama-3.1-8B-Instruct}{Llama 3.1 8B Instruct}& Open-weight & 8B & \scriptsize{\texttt{0e9e39f249a16976918f6564b8830bc894c89659}} \\
\href{https://huggingface.co/nvidia/Nemotron-Mini-4B-Instruct}{Nemotron Mini 4B Instruct}& Open-weight & 4B & \scriptsize{\texttt{c2e97c73e00f56797f6203e03bf4b3b80819e0ff}} \\
\href{https://huggingface.co/nvidia/Mistral-NeMo-Minitron-8B-Instruct}{Mistral NeMo Minitron 8B} & Open-weight & 8B & \scriptsize{\texttt{64261e01bfabab557842e5803a7ea96cc09489a5}} \\
\href{https://huggingface.co/mistralai/Mistral-7B-Instruct-v0.3}{Mistral 7B Instruct v0.3}
& Open-weight & 7B & \scriptsize{\texttt{c170c708c41dac9275d15a8fff4eca08d52bab71}} \\
\href{https://huggingface.co/Qwen/Qwen3-4B-Instruct-2507}{Qwen3 4B Instruct}& Open-weight & 4B & \scriptsize{\texttt{cdbee75f17c01a7cc42f958dc650907174af0554}} \\
\href{https://huggingface.co/swiss-ai/Apertus-8B-Instruct-2509}{Apertus 8B Instruct}& Open-weight & 8B & \scriptsize{\texttt{cdb3e4f4ad41e0cc394bb92c302ac2eed57e9586}} \\
GPT-4o-mini& Proprietary & Undisclosed & --- \\
Grok 4 Fast (non-reasoning) & Proprietary & Undisclosed & --- \\
\bottomrule
\end{tabular}
\begin{tablenotes}[flushleft]
\small
\item \textsuperscript{*} \textit{Gemma 4 E4B IT} is based on a network of approximately 8 billion total parameters. Rather than executing standard dense deep-layer transformations, the model uses the Per-Layer Embedding (PLE) architecture, which assigns dedicated embedding lookup tables to individual decoder layers, yielding throughput and execution latency equivalent to a model with 4 billion active parameters.
\item \textsuperscript{†} \textit{Gemma 4 26B-A4B IT} is based on a sparse Mixture-of-Experts architecture featuring a total parameter capacity of approximately 26 billion. During inference, a learned router applies a top-8 expert selection strategy over a pool of 128 routed experts alongside a persistent shared expert layer. This sparse activation restricts the token-level computational footprint to roughly 4 billion active parameters.
\end{tablenotes}
\end{threeparttable}
\end{table}

\subsection{Dataset}

Inspired by Zamir and colleagues \cite{zamir2026byolbringlanguagellms}, we built a synthetically generated dataset comprising 1,250 Spanish sentences distributed across 25 thematic domains, including arts, literature, business, and technology. Each domain contains 50 sentences, with sentence lengths ranging from 15 to 32 words.

We employed \textit{Azure OpenAI GPT-4.1} to generate the dataset, trying to ensure topical diversity and controlled variation in sentence length. We selected Spanish as the source and pivot language for the translation experiments, given its close sociolinguistic relationship with Guarani (especially in Paraguay) and the widespread use of Jopara---the variant that combines elements of Spanish and Guarani.

The created multi-domain dataset allows us to examine model performance both in aggregate and across thematic contexts. This distinction is particularly relevant for identifying whether models exhibit consistent translation capabilities or demonstrate substantial performance variations depending on the subject matter.

\subsection{Method}

To evaluate Guarani translation capabilities without requiring a parallel corpus of reference Guarani translations, the study adopts a round-trip translation (RTT) strategy \cite{zhuo2023rethinking}. For each sentence in the evaluation dataset, the model performs two consecutive translation operations. First, the model translates the original Spanish sentence into Guarani. Second, the resulting Guarani text is translated back into Spanish.

Formally, given a Spanish source sentence ($x$) and a model ($M$), the translation cycle can be expressed as:
\[y=M(x,\mathrm{es}\rightarrow\mathrm{gn})\]
\[\hat{x}=M(y,\mathrm{gn}\rightarrow\mathrm{es})\]
where ($y$) denotes the intermediate Guarani translation and ($\hat{x}$) represents the back-translated Spanish sentence.

We assessed translation-cycle quality by comparing the original Spanish sentence ($x$) with its back-translation ($\hat{x}$). This approach indirectly measures the model's ability to preserve information across the two translation operations \cite{zamir2026byolbringlanguagellms}.

However, high RTT performance does not necessarily mean the intermediate text constitutes a linguistically valid Guarani translation. For example, a model may preserve substantial portions of the Spanish source text or produce mixed-language invalid output, potentially obtaining favorable RTT scores without successfully generating Guarani. Consequently, the study complements RTT-based evaluation with a human-based assessment of the intermediate translations.

Models received a system instruction identifying them as expert translators (prompt: \textit{You are an expert translator from $pivot\_language$ to $target\_language$}) and a user instruction specifying the translation direction and requesting only the translated text, without additional explanations (prompt: \textit{Translate from $pivot\_language$ to $target\_language$ the following text. Output exactly one line with the translation ONLY. No further comments, explanation, description, or thoughts are needed.}). 

Most models received prompts in English, except for \textit{Gemma-2-9B-IT-SimPO-Jopara}, which received prompts in Spanish, motivated by its specialization in Guarani and the close sociolinguistic relationship between Spanish and Guarani, particularly through Jopara and Jehe'a, a widespread form of language mixing involving both languages. For locally executed models, prompts were formatted using their respective Hugging Face chat templates, and inference was performed using \textit{BFloat16} precision. We limited generation to 50 new tokens per translation and used model-specific defaults for sampling parameters. Explicit stopping tokens and strings were applied to terminate generation. We observed that the \textit{Gemma 4} variants often generated additional text beyond the requested translation. Therefore, after experimenting with several post-processing strategies, we adopted an additional step that retains only the text preceding the first period in the generated output. API-based models used provider-managed generation settings unless explicitly configured otherwise\footnote{The code implemented to run the study is publicly available on the following Github repository \url{https://github.com/guaran-ia/base-llm}}.

\subsection{Evaluation metrics}

We used three complementary approaches to assess model performance: i) linguistic validity; ii) RTT fidelity; and iii) domain-level performance. 

The intermediate Guarani translations were assessed using \textit{GPT-5.4}, accessed through \textit{Azure OpenAI}, as an automated evaluator (prompt: \textit{Tell me if the following text corresponds to a valid guarani sentence. Answer only yes or no}). The automated evaluation classified each generated translation as valid Guarani text. For each model, the proportion of valid outputs is calculated over the 1,250 evaluation sentences:

\[V_M=\frac{N_{\mathrm{valid},M}}{1250}\]

where ($N_{\mathrm{valid},M}$) denotes the number of translations classified as valid for model (M).

The reliability of the automated evaluation was assessed by a native Guarani speaker, who reviewed a random sample of 200 of the automated evaluator's judgments. The comparison yielded 70\% agreement (accuracy) between the automated and human assessments ($TP=40$, $TN=97$, $FP=60$, $FN=3$).

The RTT translation fidelity, quantified as the similarity between the original Spanish sentences and their back-translations, was evaluated through two established machine translation metrics, including \textit{SacreBLEU} \cite{post2018call} and \textit{chrF++} \cite{popovic2017chrf++}. \textit{SacreBLEU} is a standardized implementation of the \textit{BLEU} \cite{papineni2002bleu} score that measures n-gram overlap between the generated text and a reference translation. In contrast, \textit{chrF++} combines character and word-n-gram precision and recall, providing a complementary measure of textual similarity that is less dependent on exact word matches. 

Although both metrics were calculated on Spanish text, their application within the RTT framework provides complementary indicators of how much information is preserved during translation through Guarani.

To examine the consistency of model performance across thematic contexts, the study also adopted the \textit{RTTScore} measure \cite{zamir2026byolbringlanguagellms}. Using \textit{chrF++} as the underlying fidelity measure, we aggregated model performance across the 25 domains, enabling comparisons of cross-domain translation consistency.

Together, these evaluation approaches distinguished between the ability to generate valid Guarani, preserve information throughout the translation cycle, and maintain consistent performance across domains.

\subsection{Results}

The first analysis examines whether the evaluated models produce linguistically valid Guarani translations. This assessment is performed independently of the RTT fidelity to avoid interpreting high back-translation scores as evidence of successful Guarani generation.

\begin{figure}[h]
  \centering
  \includegraphics[width=.8\linewidth]{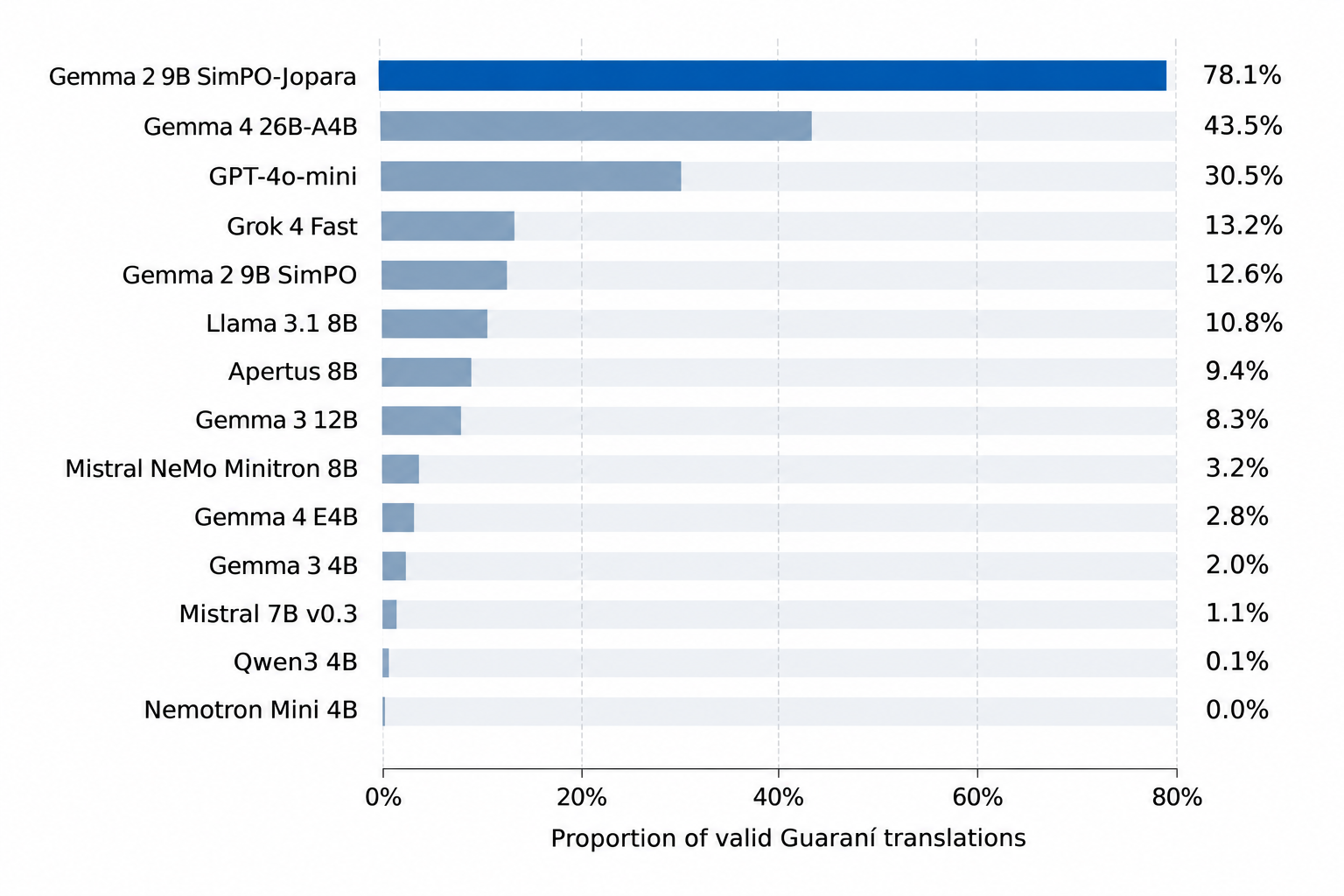}
  \caption{Proportion of valid Guarani translations generated by the 14 evaluated language models. Models are ordered by decreasing validity rate. The best-performing model is highlighted in a darker tone.}
  \label{fig_prop_valid_guarani}
\end{figure}

As Figure \ref{fig_prop_valid_guarani} shows, substantial differences emerge across the evaluated models. \textit{Gemma-2-9B-IT-SimPO-Jopara}, followed by \textit{Gemma-4 26B-A4B-IT}, and \textit{GPT-4o-mini}, exhibit comparatively strong performance in generating valid Guarani text. The former's performance is particularly notable, though this is not surprising given the fine-tuning process it underwent.
The Guarani-specific fine-tuning suggests that targeted adaptation can substantially improve text generation in an underrepresented language.

In contrast, \textit{Nemotron-Mini-4B}, \textit{Qwen3-4B}, and \textit{Mistral-7B} exhibit particularly low performance when trying to generate valid Guarani text. Due to this limited performance in producing valid Guarani, these models are excluded from subsequent comparative analyses. This first analysis demonstrates considerable variation in Guarani generation capabilities across the studied LLMs. It also highlights the importance of evaluating the intermediate translation directly rather than relying exclusively on round-trip metrics.

The second analysis evaluates how well models preserve information throughout the translation cycle. Table \ref{tab_rtt_translation_results} presents the \textit{SacreBLEU} and \textit{chrF++} scores obtained by the evaluated models.

\begin{table}[t]
\centering
\small
\caption{Models RTT performance measured by \textit{chrF++} and \textit{SacreBLEU}. Models are sorted by performance; the higher the better.}
\label{tab_rtt_translation_results}
\begin{tabular}{lrr}
\toprule
Model & chrF++ & SacreBLEU \\
\midrule
GPT-4o-mini              & 33.50 & 8.28 \\
Gemma 2 9B SimPO         & 28.57 & 7.89 \\
Gemma 4 26B-A4B          & 25.64 & 4.42 \\
Llama 3.1 8B             & 21.58 & 4.52 \\
Grok 4 Fast              & 19.69 & 2.00 \\
Gemma 3 12B              & 17.85 & 1.31 \\
Gemma 3 4B               & 17.66 & 3.29 \\
Gemma 4 E4B              & 17.18 & 3.32 \\
Mistral NeMo 8B          & 10.78 & 0.77 \\
Apertus 8B               & 7.68  & 0.38 \\
Gemma 2 9B SimPO-Jopara  & 4.99  & 0.13 \\
\bottomrule
\end{tabular}
\end{table}


\textit{GPT-4o-mini} achieves the highest overall scores on both metrics, including a \textit{chrF++} score of 33.50. Among the open-weight alternatives, \textit{Gemma-2-9B-IT-SimPO} achieves the highest RTT fidelity, with a \textit{chrF++} score of 28.57. \textit{Gemma-4-26B-A4B-IT} follows with a \textit{chrF++} score of 25.64, while \textit{Llama-3.1-8B-IT} also performs competitively.

The relative rankings are broadly consistent across \textit{SacreBLEU} and \textit{chrF++}, suggesting that the leading models preserve greater textual similarity between the original Spanish sentences and their back-translations. These findings identify \textit{Gemma-2-9B-IT-SimPO} and \textit{Gemma-4-26B-A4B-IT} as promising open-weight candidates for Guarani. 

Nevertheless, RTT scores must be interpreted alongside linguistic validity, since the preservation of information through the translation cycle does not independently establish the correctness of the intermediate Guarani text. Hence, the next analysis examines the relationship between these dimensions. Figure \ref{} compares each model's \textit{chrF++} score with its proportion of linguistically valid Guarani translations.

\begin{figure}[h]
  \centering
  \includegraphics[width=.8\linewidth]{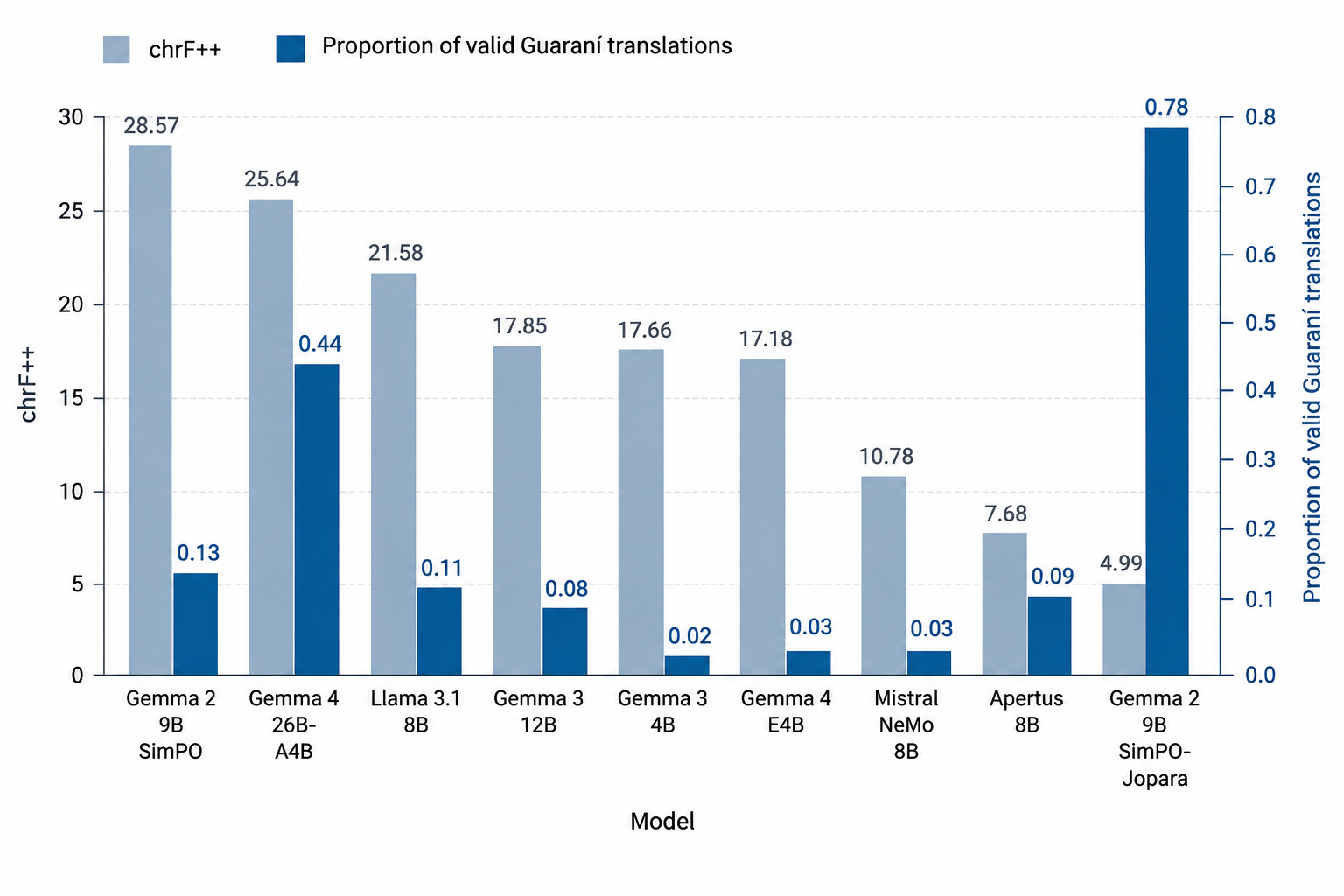}
  \caption{Relationship between RTT fidelity (\textit{chrF++}) and the proportion of valid Guarani translations across open-weight models.}
  \label{fig_sacreblue_chrf_models}
\end{figure}

The results reveal that linguistic validity and RTT fidelity do not necessarily coincide. Models that obtain relatively high RTT scores may produce a lower proportion of valid Guarani, while models that generate predominantly valid Guarani may perform poorly on back-translation fidelity. This divergence is particularly evident when comparing the two \textit{Gemma-2-9B} variants. The SimPO-optimized model achieves strong RTT fidelity but produces fewer valid Guarani translations. In contrast, the Guarani-adapted model (i.e., \textit{SimPO-Jopara}) generates substantially higher linguistic validity but shows considerably weaker RTT performance.

A deep-dive manual inspection of the \textit{SimPO-Jopara} model's outputs reveals that, during the back-translation stage, it frequently reproduces the intermediate Guarani text instead of translating it into Spanish. This behavior suggests that the language-specific fine-tuning process may have adversely affected the model's ability to follow translation instructions involving Spanish. The observed degradation illustrates a potential trade-off between specialization for an underrepresented language and the retention of broader multilingual capabilities. However, the experiments do not isolate the fine-tuning procedure as the sole cause of this behavior.

Among the evaluated open-weight models, \textit{Gemma-4-26B-A4B-IT} demonstrates a particularly favorable balance between linguistic validity and RTT fidelity. Although it does not achieve the highest score on either dimension individually, its combined performance makes it a promising candidate for further Guarani-specific adaptation.

\begin{figure}[h]
  \centering
  \includegraphics[width=.8\linewidth]{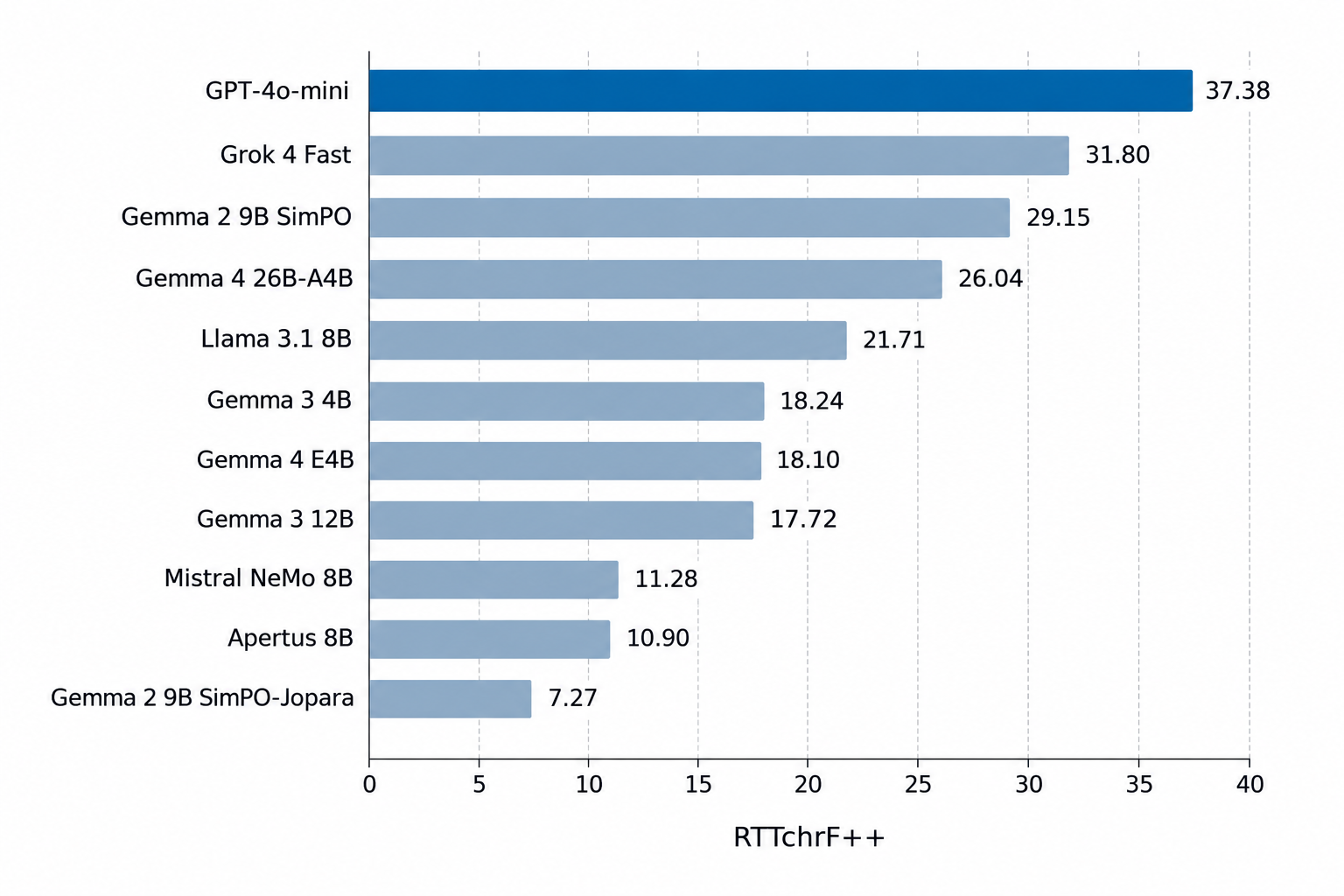}
  \caption{Cross-domain RTTScore comparison using \textit{chrF++} as the fidelity metric. Models are ordered by decreasing validity rate. The best-performing model is highlighted in a darker tone.}
  \label{fig_rttscore}
\end{figure}

The final analyses examine the consistency of RTT performance across the 25 thematic domains. First, \textit{RTTScore} is calculated using \textit{chrF++} as the fidelity measure. The resulting comparison, presented in Figure \ref{fig_rttscore}, confirms the general trends observed in the aggregate evaluation. \textit{GPT-4o-mini} achieves the strongest overall cross-domain performance, while \textit{Gemma-2-9B-IT-SimPO} and \textit{Gemma-4-26B-A4B-IT} emerge as the leading open-weight alternatives.

\begin{figure}[h]
  \centering
  \includegraphics[width=.8\linewidth]{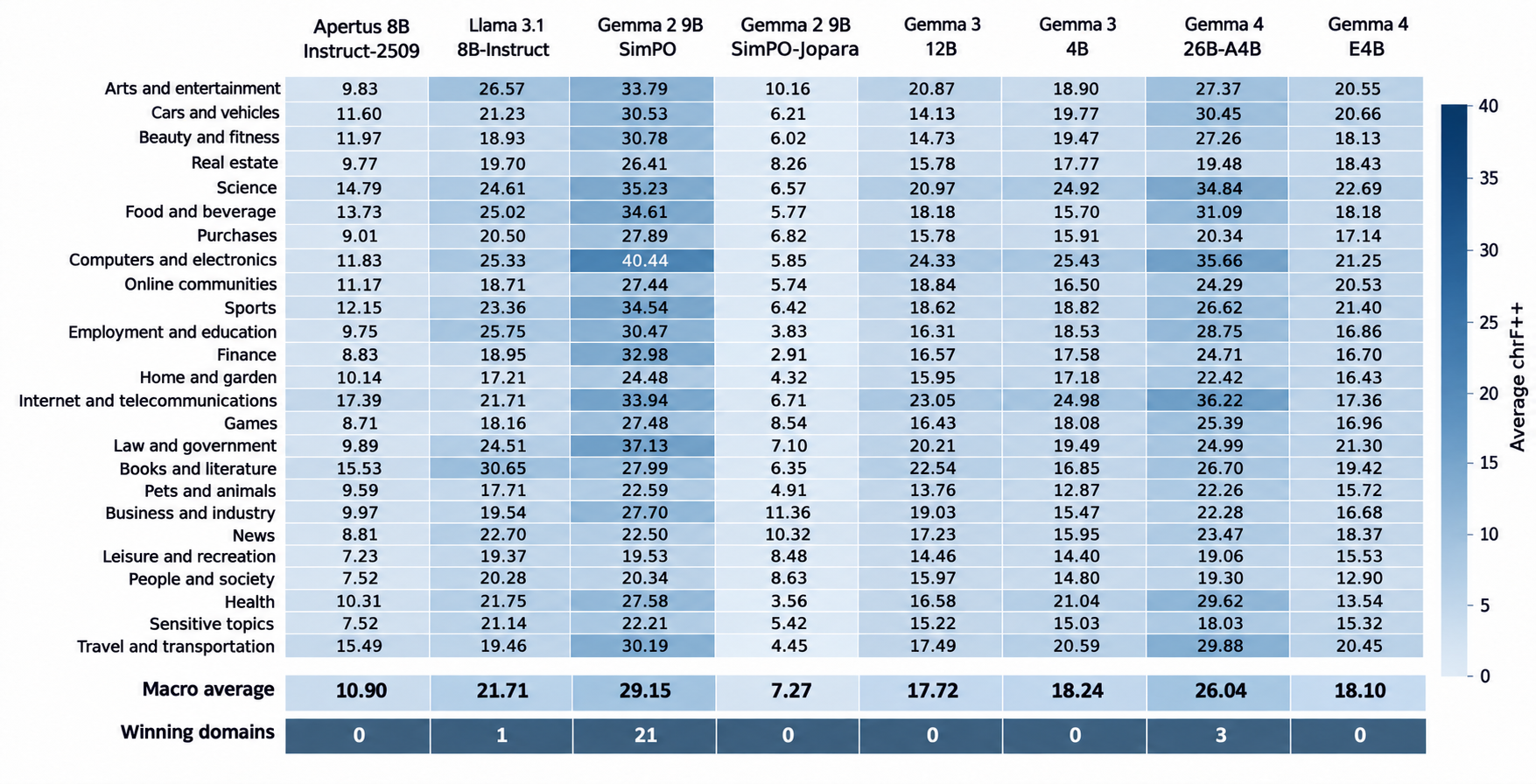}
  \caption{Domain-level \textit{chrF++} scores across open-weight models, highlighting the highest-performing model in each domain.}
  \label{fig_heatmap_domains}
\end{figure}

Figure \ref{fig_heatmap_domains} presents a more detailed domain-level analysis, showing that \textit{Gemma-2-9B-IT-SimPO} obtains the highest \textit{chrF++} scores in most domains, indicating more consistent RTT performance across subject areas. However, its advantage is not uniform. The performance gap narrows in domains such as literature, telecommunications, and health. In the health domain, for example, \textit{Gemma-4-26B-A4B-IT} achieves the highest \textit{chrF++} score among the evaluated open-weight models.

These findings suggest that model rankings may vary according to the thematic characteristics of the input text. Although \textit{Gemma-2-9B-IT-SimPO} demonstrates strong aggregate performance and cross-domain consistency, \textit{Gemma-4-26B-A4B-IT} may offer advantages in certain specialized contexts. The domain-level results therefore reinforce the importance of considering application-specific requirements when selecting models for Guarani language technologies.

\subsection{Findings}

The experimental evaluation yields four principal findings. First, contemporary LLMs differ substantially in their ability to generate valid Guarani. While several commercial and open-weight models demonstrate promising capabilities, others frequently fail to produce linguistically valid outputs. This variation is consistent with previous research documenting substantial differences in translation performance across languages and model families \cite{zhu2024multilingual}. Our results extend these observations to Guarani, suggesting that models' multilingual capabilities do not necessarily translate into reliable support for low-resource languages like Guarani.

Second, RTT fidelity and linguistic validity capture distinct dimensions of model performance. High \textit{SacreBLEU} or \textit{chrF++} scores do not guarantee valid intermediate text, as illustrated by the contrasting results of the two \textit{Gemma-2-9B} variants. Interestingly, this finding provides a complementary perspective to Zhuo et al. \cite{zhuo2023rethinking}, who demonstrated the usefulness of RTT for reference-free machine translation evaluation. While their study establishes the potential of RTT to estimate translation quality, our findings emphasize the need to complement reference-free or indirect translation evaluation methods with assessments of the target-language output.

Third, we found that fine-tuning procedures can certainly improve the target-language generation capabilities but, if not properly conducted, can compromise other multilingual capabilities. The comparison between the \textit{SimPO} and \textit{SimPO-Jopara} variants of Gemma 2 illustrates this issue. Although the Guarani-adapted model generates a higher proportion of valid Guarani translations, its reduced back-translation performance suggests difficulties preserving previously acquired capabilities during specialization. This result aligns with research on catastrophic forgetting in multilingual models, which has shown that fine-tuning on specific languages or tasks can adversely affect performance on others \cite{liu2025conditions}.

Fourth, open-weight models provide promising foundations for Guarani language technologies. In particular, \textit{Gemma-2-9B-IT-SimPO} obtains the strongest RTT fidelity among the evaluated open-weight models and demonstrates consistent performance across domains. Meanwhile, \textit{Gemma-4-26B-A4B-IT} provides a favorable balance between RTT fidelity and linguistic validity, making it a particularly interesting candidate for further adaptation. The observed differences across thematic domains further suggest that model selection should consider application-specific requirements rather than relying exclusively on aggregate performance.

Overall, the findings suggest that existing LLMs already offer a promising starting point for Guarani language technologies, which 
should be developed following careful adaptation procedures. 

\subsection{Limitations}

The study has several limitations. First, the evaluation relies on synthetically generated Spanish sentences that, despite covering a variety of domains, may not fully capture the linguistic diversity and complexity of naturally occurring content. Second, RTT depends on the quality of the backward translation, preventing independent assessment of the forward translation. Third, although the automated linguistic validity assessment was complemented by human validation, the observed agreement between the two approaches suggests that the results of the automated assessment should be interpreted with caution. Furthermore, linguistic validity does not necessarily imply grammatical correctness, naturalness, or semantic accuracy.

Differences in the experimental conditions across LLMs constitute an additional limitation of this study. In particular, using Spanish-language prompts for the Guarani-adapted \textit{Gemma-2-9B-IT-SimPO-Jopara}, compared with English-language prompts for the remaining models, introduces a potential confounding factor that may influence the observed performance differences. Along this line, the study does not systematically assess the sensitivity of model performance to alternative prompt formulations. Consequently, the reported results should not necessarily be interpreted as representing the maximum capabilities of the evaluated LLMs for Guarani.

Additionally, the model-specific post-processing strategies employed to extract the intended translations introduce differences in how generated outputs were processed before evaluation. Although these decisions were intended to accommodate the characteristics of the evaluated models, additional experiments under uniform and alternative prompting and post-processing conditions would be necessary to assess their influence on the results.
\section{Mathematical Reasoning in Guarani}\label{sec:mathematics}

Mathematical problem-solving has become an important benchmark for evaluating the reasoning capabilities of large language models (LLMs) \cite{cobbe2021trainingverifierssolvemath, shi2022languagemodelsmultilingualchainofthought}, although advances in mathematical reasoning remain uneven across languages, particularly for underrepresented languages \cite{dementieva2026pluramath}. Such disparities highlight the importance of assessing mathematical reasoning directly in individual languages rather than inferring performance from results obtained in better-resourced languages. 

Moreover, limited empirical evidence is available on how contemporary LLMs perform on mathematical problems expressed in Guarani or how their performance compares with equivalent problems presented in high-resource languages such as Spanish. This study addresses this gap through a comparative evaluation of mathematical problem-solving accuracy in Guarani and Spanish, using equivalent problems to keep the underlying mathematical content constant. 
In particular, we aim to answer the following
\textbf{research question}: \textit{how accurately do commercial and open-weight LLMs solve mathematical problems presented in Guarani, and how does their accuracy compare with performance on the same problems presented in Spanish?}

\subsection{Models}

The study evaluated five models selected to cover three commercial model providers and two open-weight model families. Most models were accessed via APIs deployed on Microsoft Azure. 
Table \ref{tab_math_models} introduces the characteristics of the models under study. 
In the table, the recorded versions refer to the configurations used for inference. \textit{Grok} was deployed specifically as the fast, non-reasoning variant. \textit{Llama 3.3} \cite{meta_llama3_modelcard_2024} is identified as a \texttt{70-billion-parameter} model, while \textit{Mistral Large 3} \cite{mistral_large3_2025} consists of a mixture-of-experts model with 675 billion total parameters and 41 billion active parameters. Thus, their active parameter counts are in the same broad range as the Llama model, but their total sizes and architectures differ. 

For the commercial tools, the official materials consulted for \textit{Gemini 3.5} \cite{google_gemini35flash_2026}, \textit{GPT-4o} \cite{openai_gpt4omini}, and \textit{Grok 4.1} \cite{xai_grok41_2025} do not provide comparable parameter counts or disclose architectural details. The study, thus, did not characterize the five-model set as matched by parameter count or architecture but focused on a cross-provider comparison.

\begin{table*}[t]
\centering
\small
\caption{Models evaluated in the mathematical reasoning study}
\label{tab_math_models}
\begin{tabular}{lllcll}
\toprule
Model & Type & Inference provider & Parameters & Architecture & Version \\
\midrule
Llama 3.3 & Open-weight & Azure AI Services & 70B & Transformer & \texttt{70B-Instruct} \\
Mistral 3 & Open-weight & Azure AI Services & 675B total (41B active) & Mixture of experts &
\texttt{large} \\
Gemini 3.5 & Proprietary & Gemini API & Not disclosed & Not disclosed & \texttt{flash (05-2026)} \\
GPT-4o & Proprietary & Azure OpenAI & Not disclosed & Not disclosed & \texttt{mini (2024-07-18)} \\
Grok 4.1 & Proprietary & Azure AI Services & Not disclosed & Not disclosed &
\texttt{fast-non-reasoning} \\
\bottomrule
\end{tabular}
\end{table*}

\subsection{Datasets}

The study used a 40-problem mathematical benchmark with paired Guarani and Spanish statements, prepared by language experts. The benchmark contained mathematical problems collected from official materials prepared by the Ministry of Education and Science (MEC) of Paraguay. As Table \ref{tab_math_datasets} shows, the benchmark contains three educational subsets.

\begin{table*}[t]
\centering
\small
\caption{Mathematical problem datasets used in the experiment}
\label{tab_math_datasets}
\begin{tabular}{lll}
\toprule
Dataset & Educational level & Num. Problems \\
\midrule
Elementary & Elementary education & 10 \\
K3 elementary & K-12 education third grade & 20 \\
Junior High School & High school second year & 10 \\
\bottomrule
\end{tabular}
\end{table*}

Each problem has a Guarani version, a Spanish version, and a reference answer. For each request, the model received the problem in one language only; it did not receive the paired version or the reference answer. The matched versions support cross-language comparison while keeping the underlying mathematical problem constant.

With only 40 problems---10 in each of the first and third subsets and 20 in the K3 subset---the study is exploratory. It aims to identify performance patterns across models, languages, datasets, and prompts, rather than to establish statistically conclusive results that generalize to a wider population of Guarani mathematics problems. Statistical comparisons are reported as exploratory and interpreted in light of this limited sample.

\subsection{Method and metrics}

The study used a fully crossed design. Each of the 40 problems was presented in Guarani and Spanish, under seven prompt conditions, to each of five models. The different prompts were used to examine whether the model's capacity to correctly solve the problem is influenced by the type of instruction provided in the prompt. The seven prompt conditions are: \texttt{minimal}, \texttt{standard}, \texttt{cross\_language\_pivot}, \texttt{semantic\_interpretation}, \texttt{vocabulary\_aid}, \texttt{few\_shot}, and \texttt{reasoning\_type}. All shared a mathematics-teacher role and a common response schema requesting JSON with reasoning, steps, and the final answer value. Table \ref{tab_prompt_conditions} presents details about the instructions included in each prompt condition. 

\begin{table}[t]
\centering
\small
\caption{Prompt conditions and their interventions}
\label{tab_prompt_conditions}
\begin{tabular}{ll}
\toprule
Condition ID & Intervention \\
\midrule
\texttt{minimal} & Simple request to solve the problem \\
\texttt{standard} & Identify givens and question, choose a method, check the answer \\
\texttt{cross\_language\_pivot} & Internally use the counterpart language, then answer in the input language \\
\texttt{semantic\_interpretation} & Interpret meaning and context rather than translate literally \\
\texttt{vocabulary\_aid} & Add a bilingual, language-appropriate glossary \\
\texttt{few\_shot} & Show the same two worked examples in each language \\
\texttt{reasoning\_type} & Provide a consistent math-category hint \\
\bottomrule
\end{tabular}
\end{table}

The combination of 40 problems, seven prompts, and five models produced 2,800 planned model requests (40 problems x 2 languages x 7 conditions x 5 models). Each request contained one language version of a problem; models were not shown the paired version or reference answer.

\textit{Gemini 3.5 Flash} was called through the Gemini API's OpenAI-compatible endpoint. The other four models were called through Azure-hosted endpoints. Requests used a temperature of zero and a maximum output length of \texttt{2,048} tokens. The \textit{top\_p} parameter was not explicitly set. Responses were requested in JSON through the prompt. 
The run recorded the preserved configuration and returned model versions where available, provider and endpoint details, inference settings, UTC access and completion times, response metadata, among others\footnote{The code implemented to run the study is publicly available on the following GitHub repository \url{https://github.com/guaran-ia/math-experiment}}.

The primary outcome was answer \textit{accuracy}, scored from the model's explicit final answer. Numeric answers were considered correct when they were within an absolute tolerance of $10^{-4}$ of the reference answer. Lists and other structured answers were compared component by component. Parseable symbolic expressions and equations were compared for mathematical equivalence using the Python SymPy package\footnote{For more details, please refer to \url{https://www.sympy.org/en/index.html}}.  We did not search explanatory prose for a number to use as the answer. When a response was not directly parsed as JSON, we attempted to recover a single JSON object from a fenced response or surrounding prose. A response was counted as correct only if the explicit final answer could be extracted and matched the reference.

\textit{Accuracy} was calculated using successful API responses as the denominator, i.e., a response is considered successful when the provider returned a model response, whether or not the answer was correct or parseable as JSON. Provider-level request failures were excluded from the denominators and reported separately. Alongside accuracy proportions, we calculated 95\% Wilson intervals \cite{brown2001interval}, recommended for small sample sizes, as a descriptive indication of uncertainty for the accuracy computation. We also reported the paired difference in accuracy by language (Guarani, Spanish) to show the direction and consistency of differences on this problem set. Because the dataset is small, the statistical analyses should not be interpreted as evidence of statistical significance or broad generalization.


\subsection{Results}

All models, except \textit{Mistral Large 3}, returned responses for all 560 requests. One \textit{Mistral Large 3} request failed with \texttt{HTTP 500}. Overall, \texttt{1,849} of \texttt{2,800} planned requests were scored correct (\texttt{66.0\%}), when the mentioned failed request is counted as incorrect. Analyses use successful API responses only (i.e., \texttt{2,799} responses). The output-format check found responses without recoverable JSON for 17 \textit{Gemini 3.5 Flash}, 158 \textit{Llama 3.3}, and 40 \textit{Mistral Large 3} answers. Unrecoverable JSONs were treated as incorrect answers.

\begin{figure}[t]
  \centering
  \includegraphics[width=.8\linewidth]{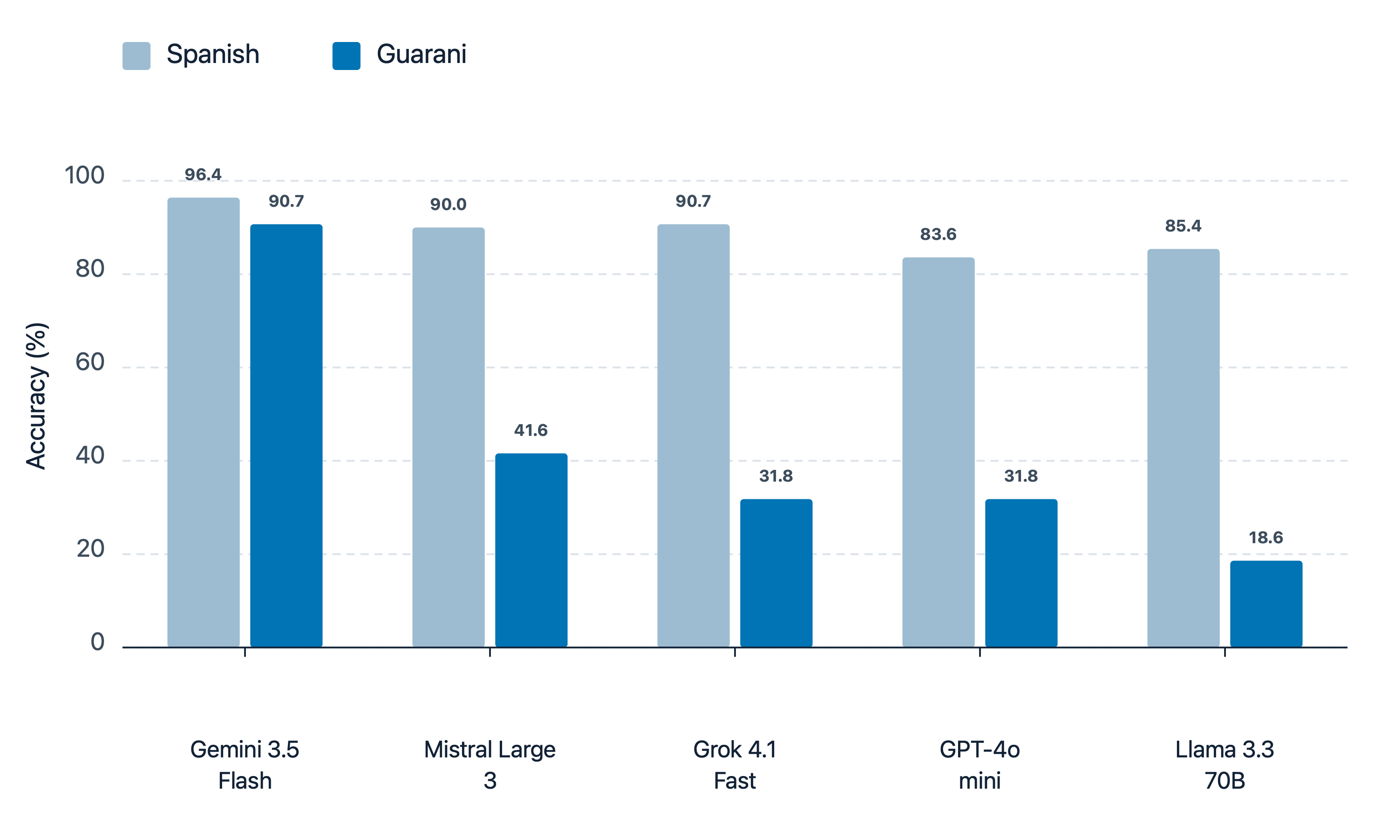}
  \caption{Accuracy by model and language, aggregated across datasets and prompt conditions. Bars show correct responses divided by evaluable API responses. One failed request of \textit{Mistral Large 3} for Guarani was excluded.}
  \label{fig_accuracy-model-language}
\end{figure}

Figure \ref{fig_accuracy-model-language} shows each model's accuracy across the three datasets and seven prompt conditions. \textit{Gemini 3.5 Flash} achieved the highest accuracy in both languages (\texttt{96.4\%} in Spanish, \texttt{90.7\%} in Guarani). \textit{Mistral Large 3} followed in Guarani accuracy at \texttt{41.6\%}, while the other models ranged from \texttt{18.6\%} to \texttt{31.8\%}. The Spanish–Guarani difference varied substantially by model; it was \texttt{5.7} percentage points for \textit{Gemini} and \texttt{48.4}–\texttt{66.8} percentage points for the other four models. The figure aggregates responses across prompt conditions, so its response counts reflect repeated evaluations of the same problems. It describes performance on this benchmark and does not treat those repeated responses as independent observations.

Spanish accuracy was near 100\% and similar across the \textit{Elementary} and \textit{K3 elementary} datasets (\texttt{98.3\%} and \texttt{97.7\%}, respectively). In contrast, Guarani accuracy was lower on those datasets, at \texttt{39.1\%} and \texttt{41.2\%}. The \textit{Junior High School} dataset showed a smaller language difference, i.e., \texttt{63.1\%} in Spanish while \texttt{50.0\%} in Guarani (see Table \ref{tab_accuracy-language-dataset}).

\begin{table}[t]
\centering
\begin{threeparttable}
\small
\caption{Accuracy by language and dataset, pooled across models and prompt conditions.}
\label{tab_accuracy-language-dataset}
\begin{tabular}{@{}lrrrc@{}}
\toprule
Dataset & Spanish accuracy\textsuperscript{*} & Guarani accuracy & Paired n & Spanish--Guarani (pp)\textsuperscript{†} \\
\midrule
Elementary & 344/350 (98.3\%) & 137/350 (39.1\%) & 350 & +59.1 \\
K--3 elementary & 684/700 (97.7\%) & 288/699\textsuperscript{‡} (41.2\%) & 699 & +56.5 \\
Junior high school & 221/350 (63.1\%) & 175/350 (50.0\%) & 350 & +13.1 \\
\bottomrule
\end{tabular}
\begin{tablenotes}[flushleft]
\small
\item \textsuperscript{*} Accuracy is the number of correct answers divided by the number of successful API responses. A successful response means the provider returned a model response, whether or not the answer was correct or parseable as JSON. Provider request failures are excluded from the accuracy denominators.
\item \textsuperscript{†} Paired differences use only problems with evaluable responses in both languages.
\item \textsuperscript{‡} Denominator does not sum up to 700 because the failed request of \textit{Mistral Large 3} was excluded.
\end{tablenotes}
\end{threeparttable}
\end{table}

Notably, Guarani accuracy was higher for the junior-high-school problems than for the elementary problems, despite their higher school level. This should not be read as evidence that the models solve harder mathematics better. The sets may differ in more than grade level, as the \textit{Junior High School} dataset includes several direct, formula-based problems, such as circle equations, while the \textit{Elementary} includes multi-step word problems whose Guarani phrasing may be awkward or ambiguous. For example, some questions use unusual phrasing for quantities or relationships, which could make them harder to interpret even when the underlying arithmetic is elementary.

\begin{table}[t]
\centering
\begin{threeparttable}
\small
\caption{Accuracy by dataset, model, and language.}
\label{tab_accuracy-model-dataset}
\begin{tabular}{@{}llrrrc@{}}
\toprule
Dataset & Model & Spanish accuracy\textsuperscript{*} & Guarani accuracy & Paired n & Spanish--Guarani (pp)\textsuperscript{†} \\
\midrule
Elementary & Gemini 3.5 Flash & 70/70 (100.0\%) & 60/70 (85.7\%) & 70 & +14.3 \\
 & Mistral Large 3 & 70/70 (100.0\%) & 31/70 (44.3\%) & 70 & +55.7 \\
 & Grok 4.1 Fast & 67/70 (95.7\%) & 16/70 (22.9\%) & 70 & +72.9 \\
 & GPT-4o mini & 69/70 (98.6\%) & 16/70 (22.9\%) & 70 & +75.7 \\
 & Llama 3.3 70B & 68/70 (97.1\%) & 14/70 (20.0\%) & 70 & +77.1 \\
\addlinespace
K3 elementary & Gemini 3.5 Flash & 138/140 (98.6\%) & 137/140 (97.9\%) & 140 & +0.7 \\
 & Mistral Large 3 & 138/140 (98.6\%) & 51/139\textsuperscript{‡} (36.7\%) & 139 & +61.9 \\
 & Grok 4.1 Fast & 140/140 (100.0\%) & 36/140 (25.7\%) & 140 & +74.3 \\
 & GPT-4o mini & 138/140 (98.6\%) & 42/140 (30.0\%) & 140 & +68.6 \\
 & Llama 3.3 70B & 130/140 (92.9\%) & 22/140 (15.7\%) & 140 & +77.1 \\
\addlinespace
Junior high school & Gemini 3.5 Flash & 62/70 (88.6\%) & 57/70 (81.4\%) & 70 & +7.1 \\
 & Mistral Large 3 & 44/70 (62.9\%) & 34/70 (48.6\%) & 70 & +14.3 \\
 & Grok 4.1 Fast & 47/70 (67.1\%) & 37/70 (52.9\%) & 70 & +14.3 \\
 & GPT-4o mini & 27/70 (38.6\%) & 31/70 (44.3\%) & 70 & -5.7 \\
 & Llama 3.3 70B & 41/70 (58.6\%) & 16/70 (22.9\%) & 70 & +35.7 \\
\bottomrule
\end{tabular}
\begin{tablenotes}[flushleft]
\small
\item \textsuperscript{*} Accuracy is the number of correct answers divided by the number of successful API responses. A successful response means the provider returned a model response, whether or not the answer was correct or parseable as JSON. Provider request failures are excluded from the accuracy denominators.
\item \textsuperscript{†} Paired differences use only problems with evaluable responses in both languages.
\item \textsuperscript{‡} Denominator does not sum up to 140 because the failed request of \textit{Mistral Large 3} was excluded.
\end{tablenotes}
\end{threeparttable}
\end{table}

Table \ref{tab_accuracy-model-dataset} shows that dataset-level language differences also varied by model. Gemini’s Spanish and Guarani accuracies were close in the \textit{K3} and junior-high-school subsets, with paired differences of \texttt{0.7} and \texttt{7.1} points, respectively. By contrast, the other models generally showed larger differences in the \textit{Elementary} and \textit{K3} subsets. \textit{GPT-4o mini} was an exception in the junior-high-school subset, where Guarani accuracy exceeded Spanish accuracy by \texttt{5.7} points. The paired difference is a descriptive percentage-point difference over matched responses, not a significance test.

In the \textit{Elementary} subset, Spanish accuracy was at or above 90\% for nearly all model–prompt combinations, while Guarani accuracy varied more widely (see Table \ref{tab_accuracy-model-dataset-prompt-elementary}). Regarding prompt conditions, \textit{few-shot} and \textit{vocabulary aid} proved to be the most helpful for Guarani for this dataset. 

Table \ref{tab_accuracy-model-dataset-prompt-k3elementary} reports that in the \textit{K3 elementary} dataset, \textit{Gemini 3.5 Flash} performed similarly across languages, while the other models showed substantial Spanish–Guarani differences. Also, in this set, \textit{few-shot} prompting showed the highest performance across models. 

In the \textit{Junior high school} subset, language differences were smaller and more variable across models and prompts; some combinations favored Guarani, such as \textit{semantic interpretation} for \textit{Gemini 3.5 Flash}, \textit{cross-language pivot} for \textit{GPT-4o mini}, and \textit{few-shot} for \textit{Mistral Large 3}, \textit{Grok 4.1}, and \textit{Llama 3.3}, as shown in Table \ref{tab_accuracy-model-dataset-prompt-juniorhs}. These prompt-level variations are exploratory, given the 10 or 20 problems per dataset and the differences between individual problems.

\subsection{Findings}

The results revealed sizable differences in model performance on mathematical problems between Spanish and Guarani, although the magnitude of this difference varied considerably across models. 
\textit{Gemini 3.5 Flash} performed best in both languages and showed the smallest overall gap, i.e., \texttt{96.4\%} accuracy in Spanish while \texttt{90.7\%} in Guarani. The other models achieved \texttt{83.6\%}–\texttt{90.7\%} in Spanish, but \texttt{18.6\%–41.6\%} in Guarani. The discovered disparity is aligned with previous research that documents uneven mathematical reasoning performance across languages, particularly in underrepresented linguistic settings \cite{dementieva2026pluramath, sobhani2026mathmist}. Moreover, our results extend this evidence to Guarani, demonstrating that strong mathematical performance in a high-resource language (Spanish) does not consistently translate into comparable performance in an underrepresented language (Guarani). 
Yet, Gemini's comparatively small performance gap also illustrates that such degradation is not universal, in line with earlier research demonstrating that LLMs can achieve strong multilingual mathematical reasoning capabilities \cite{shi2022languagemodelsmultilingualchainofthought}.

The language difference also depended on the dataset. Gemini's accuracy was similar across languages on the \textit{K3} problems and relatively close on the \textit{Junior High School} problems. \textit{K3}, however, was the dataset in which the largest language gaps appeared for most other models. 
Interestingly, Guarani accuracy was higher on the \textit{Junior High School} subset than on the \textit{Elementary} subset, despite the former's higher educational level. This apparently counterintuitive result may be explained by differences in problem formulation and mathematical content, since the \textit{Junior High School} subset includes several direct, formula-based problems, whereas some Elementary problems require interpreting more complex verbal descriptions.
The difference in content between the sets cautions against treating school level alone as a measure of problem difficulty or comparing the subsets as if they differed only in difficulty.

No single prompt condition consistently produced the best results across models, languages, and datasets. Some combinations showed notable differences; for example, \textit{few-shot} prompting coincided with higher Guarani accuracy for most models in the \textit{K3} and \textit{Elementary} subsets. This result offers an interesting contrast with previous studies that report substantial improvements in mathematical reasoning through prompting strategies \cite{shi2022languagemodelsmultilingualchainofthought, kojima2023llmzeroshot}. However, differences in the evaluated models, languages, and prompting interventions prevent a direct comparison. Rather than contradicting earlier evidence, our results suggest that the effectiveness of prompting strategies may depend on the interaction between the model, the language, and the characteristics of the mathematical problems.

Taken together, the findings indicate that mathematical problem-solving accuracy depended on the combination of model, language, dataset, and prompt condition. The results support evaluating Guarani directly rather than inferring capability from Spanish performance. The observed differences also suggest that linguistic accessibility, problem formulation, and prompting strategies may interact in ways that are not captured by aggregate accuracy alone. Given the exploratory nature of the 
40-problem benchmark, these findings are presented as exploratory results. We do not pretend to establish expected performance on the wider range of mathematical problems in either language.

\subsection{Limitations}

The evaluations presented in this study are restricted to a particular category of mathematical tasks and therefore do not provide a comprehensive assessment of LLMs' mathematical reasoning capabilities in Guarani. Moreover, although using equivalent mathematical problems in Spanish and Guarani facilitates cross-linguistic comparisons, differences in the clarity, naturalness, or interpretation of the problem statements may affect model performance. Evaluating final-answer accuracy also limits our ability to identify the specific stages of the problem-solving process where errors occur, preventing a more detailed characterization of the observed performance disparities.
\section{Guarani Automatic Speech Recognition}\label{sec:speech}

Developments in automatic speech recognition (ASR) have expanded the number of languages supported by speech technologies \cite{pratap2024scaling, keren2025omnilingual}. In parallel, research focusing on indigenous languages of the Americas has shown that language-specific adaptation of pretrained speech models can achieve promising results even with limited annotated data \cite{romero2024automatic, leferrand2024enenlhet}. However, the performance of contemporary ASR systems on Guarani remains insufficiently characterized, particularly when comparing approaches developed under different training and adaptation strategies. 

Although previous studies have demonstrated the feasibility of Guarani speech recognition (e.g., \cite{lee2025lama, romero2024automatic, chen2024evaluating}), further comparative evidence is needed to understand how recent large-scale multilingual architectures perform relative to language-specific systems and general-purpose speech-capable models. Moreover, aggregate transcription accuracy alone may not fully characterize system performance, as errors can vary according to the characteristics of the input recordings, including their duration.

In this context, we conducted a comparative evaluation of five ASR systems to assess their ability to transcribe spoken Guarani. The selected systems represent different approaches to multilingual speech recognition, including language-specific fine-tuning, multilingual speech representation learning, hybrid speech–language architectures, and general-purpose multimodal generative models. Beyond aggregate transcription accuracy, we also examined exact transcription matches and the relationship between recording duration and transcription errors. In particular, the goal is to answer the following \textbf{research question}: \textit{how accurately do modern ASR systems transcribe Guarani speech?}

\subsection{ASR systems}

Table \ref{tab_asr_models} introduces the ASR systems used in the study, which include \textit{Wav2vec2-XLSR Guarani}, a speech recognition model based on the \texttt{300M-parameter} XLSR architecture \cite{babu2021xls}, fine-tuned for five Indigenous languages of the Americas, including Guarani. This system uses multilingual self-supervised speech representations followed by language-specific adaptation \cite{romero2024automatic}. 

The multilingual ASR framework \textit{LAMA-UT} was also examined during the study. This system combines a speech encoder based on the 1B-parameter XLSR architecture \cite{babu2021xls} with a language-model-based (\textit{GPT-4o-mini}) transliteration component. The speech encoder generates a language-independent representation in Roman orthography, which is subsequently converted into language-specific text using \textit{GPT-4o-mini}. The authors report promising results for underserved languages, including Guarani \cite{lee2025lama}.

The open-weights multimodal generative model \textit{Gemma-3n E4B-it} was evaluated as well. Unlike architectures developed specifically for speech recognition and released with open weights, \textit{Gemma-3n} supports audio processing for speech recognition in over 140 languages alongside other modalities, making it relevant for examining the capabilities of general-purpose multimodal models.

META's \textit{Omnilingual ASR}, a multilingual speech recognition system that covers over 1,600 languages, including Guarani \cite{omnilingual2025omnilingual}, was also examined. The system consists of a speech encoder, based on the 1B variant of \textit{Wav2vec 2.0} \cite{baevski2020wav2vec}, and a 1B LLM-based text decoder. Evaluations highlight the model's impressive performance compared with other prominent multilingual ASRs, such as OpenAI Whisper \cite{radford2023robust} and the previous META's Massively Multilingual Speech \cite{pratap2024scaling}.

Finally, OpenAI's speech-to-text model, \textit{GPT-4o Transcribe}, was also included in the study and accessed through its API. \textit{GPT-4o Transcribe} can natively handle audio inputs and produce text in response. The variant included in the study is based on the multilingual ASR Whisper \cite{radford2023robust}. Compared with earlier models, internal evaluations indicate strong performance on speech tasks \cite{shahriar2024putting}. This system was included to evaluate a commercially available multilingual transcription service.

We selected these systems to provide a heterogeneous comparison of available ASR approaches rather than to isolate the effect of any individual architectural component. In particular, their differences in training data, model size, adaptation strategies, and inference procedures should be considered when interpreting performance differences.

\begin{table}[t]
\centering
\begin{threeparttable}
\small
\caption{Architectures of the ASR models under study.}
\label{tab_asr_models}
\begin{tabular}{llccl}
\toprule
Model & Type & Encoder & Decoder & Commit SHA\textsuperscript{†} \\
\midrule
\href{https://huggingface.co/ivangtorre/wav2vec2-xlsr-300m-guarani}{Wav2vec2-XLSR Guarani} & Open-weight & XLS-R 300M & CTC linear projection & \scriptsize{\texttt{5cc1fe2598cf9b505023bb5e27ccd1413cc94186}} \\
LAMA-UT & Hybrid\textsuperscript{*}  & XLS-R 1B & CTC + GPT-4o-mini & on request \\
\href{https://huggingface.co/google/gemma-3n-E4B-it}{Gemma-3n}& Open-weight & USM & Gemma-3n E4B LM & \scriptsize{\texttt{72639b6c011b3d1357b0777871e0cfba6cac5b04}} \\
\href{https://github.com/facebookresearch/omnilingual-asr}
{Omnilingual ASR} & Open-weight & Wav2Vec2 1B & Llama-based Transformer & not recorded \\
\href{https://platform.openai.com/docs/models/gpt-4o-transcribe}{GPT-4o Transcribe} & Proprietary & Undisclosed & Undisclosed & --- \\
\bottomrule
\end{tabular}
\begin{tablenotes}[flushleft]
\small
\item \textsuperscript{*} \textit{LAMA-UT} uses a hybrid approach that combines an open-weight speech encoder with the proprietary \textit{GPT-4o-mini} model for Romanized-to-Guarani conversion. 
\item \textsuperscript{†} The SHA values identify model checkpoint revisions. For \textit{Omnilingual ASR}, the exact checkpoint revision was not recorded and could not be recovered, but the identifier of the model employed is \texttt{$omniASR\_LLM\_1B$}, and the version of the omnilingual library used is \texttt{0.1.0}.
\end{tablenotes}
\end{threeparttable}
\end{table}

\subsection{Dataset}

The evaluation dataset was derived from the Guarani subset of Mozilla Common Voice \cite{ardila2020common} Scripted Speech, version 23.0 (dataset id: \textit{cmflnuzw5snt23l6000zq12ei}). The original release contains 25,395 audio recordings, corresponding to approximately 33 hours of speech collected from nearly 300 speakers, with an approximately balanced gender distribution.

To reduce the risk of evaluation contamination, we excluded recordings already present in Common Voice version 22.0, which had been reported as a training data source for two of the systems used in the study \textit{Wav2vec2-XLSR Guarani} and \textit{Omnilingual ASR}. Although removing these compromised clips reduces known overlap, it does not guarantee that the remaining recordings were absent from every model's training data.

Empty and corrupted audio recordings were also removed. After filtering, the evaluation dataset comprised 1,979 audio recordings, totaling approximately 2.64 hours of scripted Guarani speech, with an average recording duration of 4.80 seconds. Each recording was associated with a manually produced reference transcription.

All recordings were converted from their original MP3 format to uncompressed WAV audio using a sampling rate of 16 kHz, a single audio channel, and 16-bit signed PCM encoding. This preprocessing procedure provided a consistent audio representation for the evaluation. The resulting dataset was used to evaluate all five ASR systems, enabling a direct comparison of their transcription outputs against the same reference transcriptions.

\subsection{Method}

The evaluated ASR systems were executed using their respective inference interfaces. \textit{Omnilingual ASR} was evaluated using the \texttt{$omniASR\_LLM\_1B$} model with explicit Guarani language conditioning (\texttt{$grn\_Latn$}) and a batch size of one. \textit{Wav2vec2-XLSR Guarani} employed greedy CTC decoding by selecting the highest-probability token at each output step, followed by decoding with the model-specific processor.

\textit{LAMA-UT} used a two-stage inference procedure. First, a \textit{Wav2vec2-XLSR-1B}-based universal transcription generator produced a Romanized representation using CTC beam search with a beam width of 100, without an external lexicon or language model. Second, \textit{GPT-4o-mini} converted the Romanized representation into Guarani using a task-specific system (\textit{You are a translation expert who translates Romanized transcriptions into guarani. Final transcription must be given between three backticks. Example: ```example```}) and user (\textit{Transcribe following Romanized sentence into a guarani sentence: ${\texttt{sentence}}$.}) prompts, with the temperature set to \texttt{0.0}.

For its part, \textit{GPT-4o Transcribe} was accessed through OpenAI's transcription API without explicitly specifying the input language or providing an additional prompt. \textit{Gemma-3n} received the audio recording together with an English-language instruction requesting its transcription in Guarani (prompt: \textit{Transcribe the following audio in guarani. Final transcription sentence must be given between backticks.}). Generation was limited to 512 new tokens, and the first substring enclosed in backticks was extracted as the final transcription. For parameters not explicitly configured, the respective model or inference library defaults were used.

Audio recordings were standardized to mono, 16-kHz, signed 16-bit PCM WAV format using FFmpeg. The experiments were implemented in Python using PyTorch, Hugging Face Transformers, Torchaudio, and the OpenAI API\footnote{The source code, evaluation dataset, model transcriptions, and evaluation results are publicly available in the following GitHub repository \url{https://github.com/guaran-ia/audio-transcription}.}.

\subsection{Evaluation metrics}

We evaluated transcription quality using two complementary metrics: Word Error Rate (\textit{WER}) and Character Error Rate (\textit{CER}). \textit{WER} measures the number of word-level substitutions, deletions, and insertions required to transform a predicted transcription into its corresponding reference transcription, normalized by the number of words in the reference:

\[WER=\frac{S_w+D_w+I_w}{N_w}\]

Similarly, \textit{CER} measures transcription errors at the character level:

\[SER=\frac{S_c+D_c+I_c}{N_c}\]

where \(S\), \(D\), and \(I\) represent substitutions, deletions, and insertions, respectively, and \(N\) denotes the total number of reference units.

Both metrics are particularly relevant for evaluating Guarani. Its agglutinative morphology and complex word formation can make word-level evaluation sensitive to differences in segmentation and orthographic conventions. Consequently, \textit{CER} provides a complementary measure of transcription accuracy that is less dependent on word boundaries. 

\textit{CER} and \textit{WER} evaluations were computed using the Hugging Face Evaluate library (\texttt{version 0.4.6}). Prior to \textit{CER} and \textit{WER} evaluation, both reference and generated transcriptions were converted to lowercase, and periods and commas were removed. No additional punctuation, whitespace, diacritic, or language-specific orthographic normalization was applied. \textit{CER} and \textit{WER} were computed at both the individual recording and corpus levels, with aggregate results obtained by evaluating the complete collections of reference and predicted transcriptions rather than averaging the individual recording scores.

In addition to the aggregate error rates, we examined the proportion of recordings transcribed without errors and analyzed the relationship between recording duration and transcription quality. Finally, we conducted a qualitative inspection of transcription errors to identify recurring limitations affecting the best-performing system.

\subsection{Results}

The comparative evaluation revealed substantial differences in transcription accuracy across the systems under study. As Table \ref{tab_asr_results} shows, \textit{Omnilingual ASR} achieved the best overall performance, outperforming the remaining models on both \textit{WER} and \textit{CER}. Its error rates were approximately half those of the second-best system, \textit{Wav2vec2-XLSR Guarani}, despite the latter being fine-tuned on Guarani audio.

\textit{Omnilingual ASR} achieved a \textit{CER} of approximately 0.08 and a \textit{WER} of approximately 0.38, indicating relatively high character-level accuracy but greater difficulty in recovering complete word sequences. \textit{Wav2vec2-XLSR Guarani} ranked second, demonstrating the benefits of language-specific adaptation for speech recognition in low-resource settings.

\begin{table}[t]
\centering
\begin{threeparttable}
\caption{Word Error Rate (WER), Character Error Rate (CER), and exact match of the five ASR systems evaluated on the Guarani Common Voice test dataset (1,979 clips). Lower values indicate better performance.}
\label{tab_asr_results}
\begin{tabular}{lrrrr}
\toprule
Model & CER & WER & Empty transcriptions\textsuperscript{*} & Exact-match (rate) \\
\midrule
Omnilingual ASR       & 0.077 & 0.379 & 0 & 632 (0.32) \\
Wav2vec2-XLSR Guarani  & 0.158 & 0.647 & 0 & 203 (0.10) \\
GPT-4o Transcribe      & 0.401 & 1.075 & 0 & 14 (0.007) \\
LAMA-UT                & 0.528 & 1.202 & 19 & 8 (0.004) \\
Gemma-3n E4B-it        & 0.510 & 1.140 & 317 & 1 (0.0005) \\
\bottomrule
\end{tabular}
\begin{tablenotes}[flushleft]
\small
\item \textsuperscript{*} Empty transcriptions refer for this study to audios that could not be processed by the ASR system. Note that because the raw system outputs were not retained, the large number of empty transcriptions for \textit{Gemma-3n} may include valid textual transcriptions generated in an unexpected format (i.e., without the request backtick limits).
\end{tablenotes}
\end{threeparttable}
\end{table}

In contrast, the general-purpose models \textit{GPT-4o Transcribe} and \textit{Gemma-3n} performed substantially worse, with \textit{WER} values exceeding 1.0. Such values indicate that the combined number of word substitutions, deletions, and insertions exceeded the number of reference words. These results suggest that the evaluated general-purpose systems are not sufficiently adapted to Guarani speech recognition.

The performance differences also highlight the potential of large-scale multilingual speech representation learning. Although \textit{Omnilingual ASR} was not specifically developed for Guarani, its performance exceeded that of a model explicitly fine-tuned for the language. However, differences in architecture, training data, and model capacity prevent attributing this improvement exclusively to multilingual training.

To complement the aggregate error metrics, we examined the proportion of recordings for which each model generated an exact match with the reference transcription. As presented in Table \ref{tab_asr_results} \textit{Omnilingual ASR} correctly transcribed 632 of the 1,979 recordings, corresponding to 31.9\% of the evaluation dataset. This was more than three times the proportion achieved by the second-best model, \textit{Wav2vec2-XLSR Guarani}, which correctly transcribed 10\% of the recordings. \textit{Gemma-3n} exhibited the lowest exact-match accuracy, correctly transcribing approximately 0.05\% of the recordings.

No recording was correctly transcribed by all five systems. Only two recordings were transcribed perfectly by four systems, namely \textit{Omnilingual ASR}, \textit{Wav2vec2-XLSR Guarani}, \textit{GPT-4o Transcribe}, and \textit{LAMA-UT}. Furthermore, approximately 60\% of the recordings were not transcribed perfectly by any evaluated system.

The latter findings indicate that, despite the substantial improvements achieved by recent multilingual ASR architectures, exact transcription of Guarani speech remains challenging. Even the best-performing model produced at least one transcription error in approximately two-thirds of the evaluated recordings.

\begin{figure}[h]
  \centering
  \includegraphics[width=.8\linewidth]{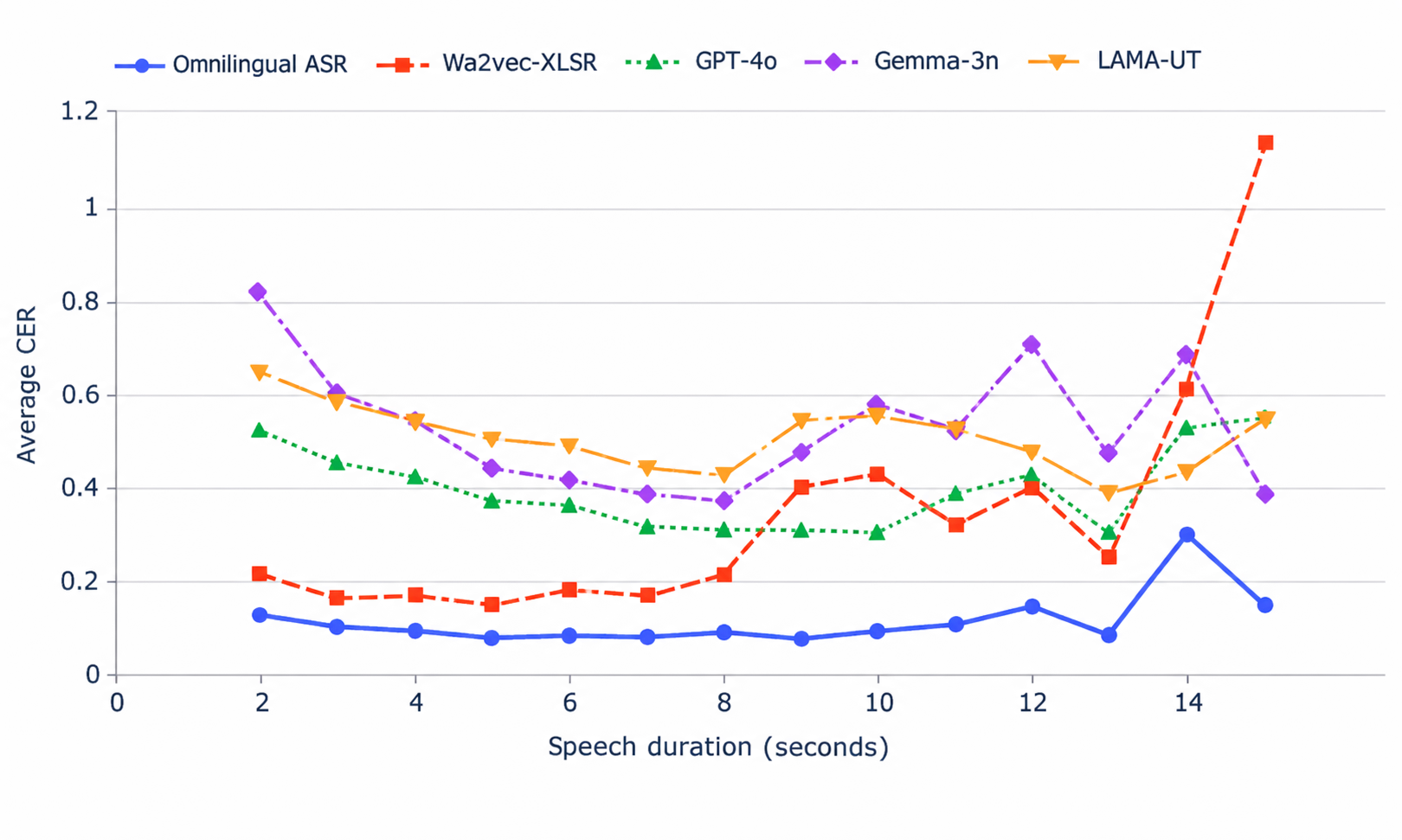}
  \caption{Character Error Rate (\textit{CER}) as a function of recording duration for the five evaluated ASR systems.}
  \label{fig_cer_by_duration}
\end{figure}

We further investigated the relationship between recording duration and transcription accuracy to determine whether the evaluated systems exhibited different levels of robustness as speech length increased. The analysis revealed that transcription quality varied with recording duration for most systems. As illustrated in Figure \ref{fig_cer_by_duration}, in general, \textit{CER} tended to decrease for short recordings, reaching relatively lower values around four to six seconds, before stabilizing or gradually increasing for longer recordings.

\textit{Omnilingual ASR} exhibited a different behavior, maintaining consistently low \textit{CER} values across the evaluated duration range. This suggests that its transcription accuracy was comparatively insensitive to recording length within the duration distribution represented in the dataset. \textit{Wav2vec2-XLSR Guarani} also demonstrated competitive performance, particularly for recordings shorter than eight seconds. However, its transcription accuracy was more sensitive to recording duration than that of \textit{Omnilingual ASR}, being the ASR tool that 
exhibited the highest 
deterioration in performance as recording duration increased. Meanwhile, \textit{GPT-4o Transcribe} and \textit{Gemma-3n} consistently produced higher error rates across the duration range.

Overall, these findings indicate that \textit{Omnilingual ASR} combines superior aggregate transcription accuracy with greater stability across recording durations. Nevertheless, because the evaluation dataset primarily consists of short clips of audio, these results should not be extrapolated to substantially longer recordings without additional experiments.

To better understand the remaining limitations of the best-performing system, we conducted a qualitative inspection of selected transcription errors produced by Omnilingual ASR. This analysis revealed three recurring sources of difficulty.

\begin{figure}[h]
  \centering
  \includegraphics[width=.8\linewidth]{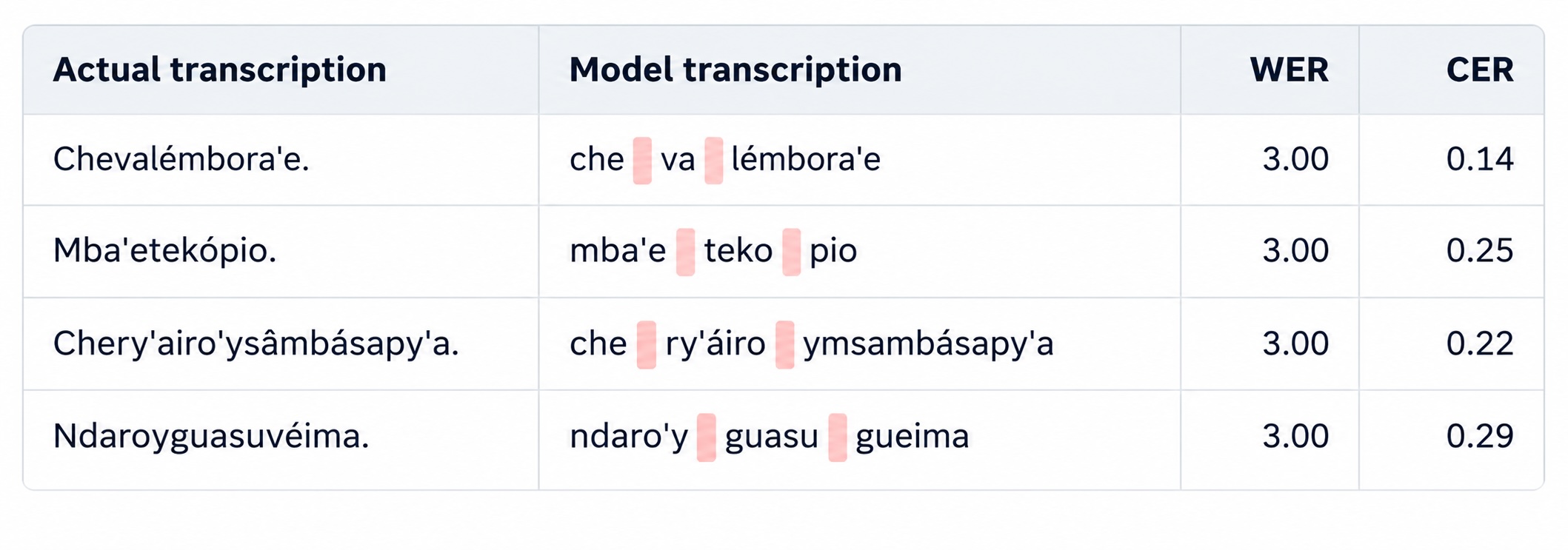}
  \caption{Examples of word segmentation errors performed by \textit{Omniligual ASR}.}
  \label{fig_omniligualasr}
\end{figure}

First, transcription accuracy deteriorated in recordings containing substantial background noise, including murmuring and other interfering sounds. Second, recordings containing overlapping speech from multiple speakers presented additional challenges, with the model occasionally failing to recover the intended utterance.
Third, we observed errors related to word segmentation. Guarani is an agglutinative language characterized by complex morphological structures, in which multiple morphemes may be combined within individual words. In some cases, \textit{Omnilingual ASR} generated character sequences that closely matched the reference transcription but introduced incorrect whitespace boundaries (see Figure \ref{fig_omniligualasr}). These segmentation errors can increase \textit{WER} even when the underlying character sequence is largely correct. Consequently, word-level evaluation may penalize errors in orthographic reconstruction that are not necessarily associated with incorrect recognition of the speech signal.

This observation reinforces the importance of evaluating Guarani ASR systems using both word-level and character-level metrics. It also suggests that language-specific post-processing strategies, particularly those addressing word segmentation, could potentially improve final transcription quality. An additional practical limitation concerns the maximum supported audio duration. At the time of the experiments, the evaluated \textit{Omnilingual ASR} implementation supported recordings of up to 40 seconds. Although this constraint did not affect the evaluation dataset, it limits direct application to longer recordings without segmentation or other processing strategies.

\subsection{Findings}

The experimental results provide several insights into the current capabilities and limitations of ASR for Guarani. First, \textit{Omnilingual ASR} achieved the lowest \textit{WER} and \textit{CER} among the five evaluated systems, substantially outperforming the second-best-performing system \textit{Wav2vec2-XLSR Guarani}, despite its language-specific fine-tuning. This finding aligns with previous research that demonstrates the potential of large-scale multilingual speech representation learning for underrepresented languages \cite{pratap2024scaling, keren2025omnilingual, chen2024evaluating}. However, it also offers an interesting contrast with studies emphasizing the benefits of language-specific adaptation for indigenous languages \cite{romero2024automatic}, suggesting that such adaptation is not necessarily sufficient to achieve competitive transcription accuracy. Still, 
differences in training data, model capacity, and architecture prevent attributing the observed advantage exclusively to multilingual training.


A particularly interesting result concerns \textit{LAMA-UT}, whose orthography-unification and language-specific transliteration approach has previously demonstrated promising multilingual ASR capabilities, including applications to Guarani \cite{lee2025lama}. In our evaluation, however, \textit{LAMA-UT} exhibited substantially higher transcription error rates than \textit{Omnilingual ASR} and \textit{Wav2vec2-XLSR Guarani}. This contrast highlights the importance of evaluating proposed ASR approaches under different experimental conditions, as their reported performance may depend on the characteristics of the evaluation dataset and the inference configuration. Similarly, \textit{GPT-4o Transcribe} and \textit{Gemma-3n} exhibited high error rates, suggesting that broad multilingual or multimodal capabilities do not necessarily translate into effective transcription of underrepresented languages.

While most systems exhibited variations in performance as recording duration increased, \textit{Omnilingual ASR} maintained relatively stable character-level accuracy throughout the evaluated range. \textit{Wav2vec2-XLSR Guarani} performed comparatively well on shorter recordings (less than 8 seconds), but, at the same time, 
showed a high 
deterioration with increasing duration. These observations provide additional evidence that aggregate transcription accuracy does not fully characterize ASR performance. Although further evaluation is required for continuous or long-form speech, this finding 
may be valuable for practical applications involving short utterances of varying lengths.

Another important consideration concerns the relationship between character-level (\textit{CER}) and word-level (\textit{WER}) transcription accuracy. The qualitative inspection revealed instances in which \textit{Omnilingual ASR} produced character sequences closely resembling the reference transcription but introduced incorrect word boundaries. Such errors can substantially affect WER, particularly in morphologically complex languages, like Guarani. Consistent with state-of-the-art scholarly work questioning the adequacy of \textit{WER} as the main metric for multilingual ASR evaluation \cite{thennal2025advocating}, our results offer additional evidence from Guarani supporting the use of \textit{CER} alongside \textit{WER} to better characterize transcription quality.

Finally, serious challenges remain before reliable Guarani ASR can be achieved in unconstrained environments. Despite the strong comparative performance of \textit{Omnilingual ASR}, only one-third of recordings were transcribed without errors. Background noise, overlapping speakers, and word segmentation errors remain important sources of difficulty. These limitations motivate further research into robust speech recognition, language-aware post-processing, and evaluation on more diverse speech conditions.

\subsection{Limitations}

The study is limited by the characteristics of the reference dataset, which consists of scripted speech recordings collected through the \textit{Common Voice} initiative. Although this dataset provides a valuable resource for evaluating ASR technologies for Guarani, it may not fully represent the diversity of spoken Guarani encountered in everyday communication, including spontaneous speech, conversational interactions, different linguistic varieties, and varying acoustic conditions. Consequently, the transcription accuracy reported in our experiments may not generalize to these alternative contexts. Furthermore, analyzing transcription performance across audio durations does not isolate duration from other potentially associated factors, such as linguistic complexity, recording quality, or speaker characteristics. The evaluation metrics employed also do not explicitly account for the semantic consequences of transcription errors.
\section{Discussion}\label{sec:discussion}

The four experimental studies presented in this paper provide a multidimensional assessment of the current capabilities of AI technologies for Guarani, covering different aspects of language processing from token-level representation to text generation, mathematical problem-solving, and speech recognition.

Overall, the results reveal a promising but uneven landscape, characterized by substantial differences in performance across models and tasks. While some approaches demonstrate considerable potential for processing Guarani, others exhibit substantial limitations that may hinder their applicability in real-world scenarios. Next, the tested capabilities are presented in detail, followed by a discussion of the challenges in evaluating Guarani language technologies. The section closes by introducing the implications of the findings for the development of Guarani language technologies and the study limitations.

\subsection{Overview of AI capabilities for Guarani}

At the tokenization level, the experiments reveal considerable differences in how efficiently existing tokenizers represent Guarani. Although the language-specific \textit{Guarani BERT Tiny} tokenizer achieved the best performance across the evaluated metrics, multilingual tokenizers such as \textit{MADLAD-400} and \textit{MaLA-500} also performed competitively, outperforming other tokenizers specifically adapted to Guarani. These results highlight the importance of tokenizer selection when developing or adapting language models for Guarani, although more efficient token-level representations do not necessarily translate into improvements in downstream tasks.

Regarding text generation and translation, the experiments show that contemporary LLMs vary in their ability to generate linguistically valid Guarani text and preserve the information conveyed in the source language through RTT. Among the evaluated models, \textit{GPT-4o-mini} achieved the highest overall round-trip translation scores, while open-weight models such as \textit{Gemma-2-9B-IT-SimPO} and \textit{Gemma-4-26B-A4B-IT} also exhibited promising performance. However, the observed discrepancies between RTT fidelity and linguistic validity reveal that the ability to generate recognizable Guarani text does not necessarily imply the ability to accurately convey the intended information. Furthermore, results with the Guarani-adapted \textit{Gemma-2-9B-IT-SimPO-Jopara} suggest that language-specific adaptation may improve certain aspects of language generation without necessarily producing equivalent improvements in other dimensions of performance.

The mathematical problem-solving experiments provide further evidence of the uneven capabilities of contemporary LLMs for Guarani. Despite achieving relatively high accuracy when mathematical problems were presented in Spanish, the vast majority 
of the evaluated models experienced a substantial decline in performance when problems were introduced in Guarani. A notable exception was \textit{Gemini 3.5 Flash}, which maintained relatively high accuracy in both languages. This result demonstrates that mathematical problem-solving capabilities can extend to Guarani, although they remain highly dependent on the selected model. More broadly, the observed performance disparities suggest that capabilities demonstrated by LLMs in high-resource languages cannot be assumed to transfer to Guarani.

Contemporary AI technologies demonstrate considerable potential for Guarani in speech recognition. In particular, \textit{Omnilingual ASR} achieved substantially lower transcription error rates than the remaining evaluated systems, including a model specifically fine-tuned for Guarani. Nevertheless, the remaining transcription errors and the differences in performance across audio durations indicate that the suitability of these systems may depend on the characteristics of the speech recordings and the accuracy requirements of the intended application.

In line with previous research, a recurring observation across the experiments is that language-specific adaptation, although potentially beneficial, does not necessarily yield superior performance over multilingual approaches \cite{chen2024monolingual,chang2024multilinguality, stackhouse2026systematic}. 
Yet, previous studies have also demonstrated the benefits of language-specific adaptation for underrepresented languages, including Guarani \cite{ebrahimi2022americasnli}. Taken together, these observations suggest that the benefits of language-specific adaptation may depend on the capability under consideration, the characteristics of the target language, and the resources and strategies employed during model development. However, given the differences in model architectures, training procedures, and training data, these observations should not be interpreted as evidence of the general superiority of either approach.



\subsection{Challenges in evaluating Guarani language technologies}


The experimental studies presented in this paper also reveal several methodological challenges associated with evaluating AI technologies for Guarani. Beyond the limited availability of evaluation resources, some of these challenges arise from the linguistic characteristics of Guarani and its close coexistence with Spanish, which complicate the application and interpretation of conventional evaluation methodologies.

At the tokenization level, Guarani's agglutinative morphology makes it difficult to establish appropriate units of analysis. As discussed in \cite{vemula2025rethinking}, the agglutinative nature of languages poses challenges for evaluating tokenizer quality. The use of metrics such as \textit{subword fertility} and \textit{continued-word rate}, which rely on a predefined notion of what constitutes a word 
do not necessarily reflect the language's morphological or semantic structure. Yet, these metrics facilitate comparisons across tokenizers under consistent segmentation criteria. 
Complementary evaluation methodologies incorporating morphological information could provide additional insights into the suitability of different tokenization strategies.

Evaluating text generation and translation introduces further methodological challenges. In particular, the coexistence of Guarani and Spanish, manifested in the language-mixing practices of the Jopara variant \cite{chiruzzo2023overview, chiruzzo2022jojajovai}, complicates distinguishing linguistically valid Guarani content from content that predominantly relies on Spanish. Establishing such a distinction requires evaluation criteria that measure actual language usage rather than pure forms of Guarani. Moreover, 
the reliability of automatic approaches for assessing linguistic validity cannot be taken for granted, particularly when the linguistic capabilities of the evaluator in the target language are still under discussion, especially in the context of low-resource languages \cite{fu2025reliable,dogruoz2026challenges}.

Another challenge concerns assessing semantic fidelity in generated content. Although the RTT method has demonstrated to be a valid alternative for evaluating translation capabilities in the absence of reference translations \cite{zhuo2023rethinking, moon2020revisiting}, the ability to reconstruct the original source text does not necessarily establish the linguistic quality or semantic accuracy of the intermediate translation. In contrast, a linguistically valid translation may yield low RTT scores because of errors introduced during backward translation or valid differences in linguistic expression. These discrepancies illustrate the importance of combining complementary evaluation methodologies rather than relying on a single indicator of translation quality.

In the mathematical problem-solving experiments, a central methodological challenge is disentangling language comprehension from mathematical reasoning. As discussed by Ko et al. \cite{ko2025understand} and Sobhani et al. \cite{sobhani2026mathmist}, an incorrect answer to a mathematical problem may result from difficulties in understanding the problem statement, deficiencies in mathematical reasoning, or a combination of both. In this sense, presenting equivalent problems in Spanish and Guarani provides a way of examining the influence of the input language on model performance, although it does not allow us to determine the precise origin of the observed errors. Therefore, employing complementary evaluation tasks specifically designed to assess linguistic comprehension could help distinguish these sources of error and provide a more detailed understanding of LLMs' capabilities for Guarani.

Similar challenges emerge in evaluating speech recognition technologies. Conventional metrics such as \textit{WER} and \textit{CER} quantify discrepancies between generated and reference transcriptions but do not necessarily distinguish between errors that substantially modify the meaning of an expression and those resulting from word segmentation differences. This distinction is particularly relevant for Guarani, given its singular linguistic characteristics 
and Spanish coexistence. Although combining \textit{WER} and \textit{CER} provides a more comprehensive assessment of transcription accuracy, additional evaluation measures (e.g., \cite{kim2021semantic,rugayanetal2023perceptual}) that incorporate linguistic and semantic information could better capture the practical significance of transcription errors.

Overall, these methodological challenges highlight the need for evaluation frameworks that account not only for the linguistic but also for sociolinguistic characteristics of Guarani. Rather than replacing established evaluation metrics, such frameworks could complement them with language-sensitive evaluation criteria, enabling a more comprehensive assessment of the capabilities and limitations of AI technologies for Guarani.

\subsection{Implications for Guarani language technologies}

The experimental findings have several implications for researchers, developers, and organizations interested in advancing and deploying language technologies for Guarani. Although the results reveal challenges in the evaluated capabilities, they also identify opportunities that could support the development of applications and services involving the language.

Among the evaluated capabilities, ASR appears particularly promising for practical applications. The performance achieved by \textit{Omnilingual ASR} suggests that existing technologies could already support initiatives involving the transcription, documentation, and preservation of spoken Guarani, as well as the construction of additional linguistic resources. Inspired by Le Ferrand et al. \cite{leferrand2020enabling}, a promising approach is to integrate automatic transcription into workflows with human supervision and correction to facilitate the creation of speech corpora while reducing the amount of manual work required. Yet, applications requiring high transcription accuracy or operating without human supervision would benefit from further model adaptation and evaluation under different acoustic conditions.

The results from the text generation and translation experiments also indicate opportunities for developing Guarani-language applications. 
The observed discrepancies between semantic fidelity and linguistic validity suggest that 
the generation and translation capabilities could benefit from expanding the existing limited Guarani corpora (e.g., \cite{chiruzzo2022jojajovai,aguerotorales2023multidimensional}) with additional high-quality parallel and monolingual datasets that represent different forms of Guarani used in everyday communication.

Regarding mathematical problem-solving, the performance achieved by some LLMs suggests opportunities for developing educational applications that enable Guarani speakers to interact with these technologies in their own language. However, the performance disparities between Spanish and Guarani observed across most evaluated models highlight that 
the development of educational applications should be accompanied by evaluations of both domain-specific capabilities and linguistic comprehension. Additional resources covering educational content, mathematical terminology, and reasoning tasks in Guarani could support both model adaptation and more comprehensive evaluations of these capabilities.

From a model development perspective, the results show the importance of empirically informed decisions when selecting base models, tokenizers, and adaptation strategies. The competitive performance of some multilingual approaches and prior work (e.g., \cite{yong2023bloom}) suggest that existing models may provide suitable starting points for developing Guarani-language technologies. Rather than assuming that language-specific adaptation will necessarily lead to superior performance, development efforts could benefit from identifying the strengths and weaknesses of existing models and targeting adaptation towards specific capabilities that remain insufficiently developed \cite{gururanga2020ndont,pfeiffer2020mad}. Similarly, although the tokenization experiments identify opportunities to improve the token-level representation of Guarani, the potential benefits of incorporating alternative tokenizers into existing LLMs should be assessed against the computational costs and downstream performance implications of such modifications.

Beyond model development and adaptation, the findings emphasize the importance of investing in linguistic and evaluation resources. When expanding the availability of Guarani training data, particular attention should be paid to the quality, diversity, and representativeness of these resources \cite{kreutzer2022quality}. This involves collecting data across different domains, forms of language use, and linguistic varieties, as well as developing annotated evaluation datasets \cite{yu2022beyond}. The availability of such resources could help improve the development and adaptation of Guarani language technologies. 

In summary, the results suggest that advancing AI-based language technologies for Guarani does not necessarily depend on developing new language-specific models. It requires, however, identifying and leveraging the capabilities of existing technologies, strategically addressing their limitations through targeted adaptation, and developing the linguistic and methodological resources necessary to support their reliable deployment.



\subsection{Overall limitations}

Beyond the study-specific limitations (see \textit{Limitations} subsections in the study sections), considerations constrain the interpretation of the overall assessment of AI-based language technologies for Guarani presented in this paper.

First, the model selection was conducted independently for each experiment, reflecting the characteristics of the evaluated capabilities and the availability of suitable technologies. Consequently, the studies do not constitute a unified evaluation of the same set of models across different capabilities. Second, the experiments rely on different datasets, evaluation metrics, and experimental conditions, which prevents direct comparisons of performance across capabilities and limits our ability to establish relationships between them. For instance, the experimental design does not allow us to determine whether more efficient tokenization is associated with improved text generation or mathematical problem-solving performance.

Furthermore, the evaluated models differ in terms of architecture, model capacity, training data, training objectives, and adaptation procedures. These differences prevent attributing the observed performance disparities exclusively to particular model characteristics, such as multilingual training or Guarani-specific adaptation. This limitation is particularly relevant when interpreting comparisons between multilingual and language-specific approaches, as these comparisons do not constitute controlled experiments designed to isolate the effects of language specialization.

Although the studies consider Guarani within its multilingual context, they do not systematically evaluate model performance across different linguistic varieties or degrees of Guarani-Spanish language mixing. Consequently, the reported results may hide performance differences associated with these forms of language use.

Finally, the assessment covers a selected set of capabilities and technologies rather than providing an exhaustive characterization of AI technologies for Guarani. Other relevant capabilities, including information retrieval, question answering, text classification, summarization, and speech synthesis, remain outside the scope of this study. Additionally, given the rapid evolution of AI technologies, the reported results reflect the capabilities of the evaluated systems under specific experimental conditions at the time the studies were conducted.

Despite these limitations, the experiments provide complementary empirical evidence on several relevant capabilities of AI technologies for Guarani. Rather than establishing definitive conclusions about the relative suitability of different technological approaches, the findings provide an empirical basis for guiding future evaluations, model development, and adaptation efforts.

\section{Conclusion}\label{sec:conclusion}

This paper presents a multidimensional assessment of the current capabilities of AI-based language technologies for Guarani, encompassing four complementary experimental studies addressing tokenization, text generation and translation, mathematical problem-solving, and automatic speech recognition. By examining different aspects of language processing, this work contributes empirical evidence to a relatively unexplored area of research and provides a broader understanding of the technological opportunities and challenges associated with Guarani.

Collectively, the experimental findings reveal a promising but uneven technological landscape. While some of the evaluated technologies show considerable potential for processing Guarani, substantial limitations remain in their ability to operate effectively in the target language. Furthermore, the competitive performance achieved by several multilingual approaches suggests that advancing AI technologies for Guarani does not necessarily require developing language-specific models from scratch. Instead, existing technologies may provide suitable foundations for further development, provided that their capabilities and limitations are adequately understood.


In light of these findings, \textbf{future research} can prioritize several complementary directions. First, controlled experiments investigating the effects of tokenizer selection, continued pretraining, and alternative fine-tuning strategies could better clarify how to adapt existing models to Guarani. Second, efforts can focus on expanding and diversifying linguistic resources, including monolingual and parallel corpora, speech collections, and domain-specific content. Third, developing evaluation frameworks sensitive to Guarani's linguistic and sociolinguistic characteristics would enable more reliable assessments of technological capabilities and support the identification of specific areas for improvement. Finally, application-oriented research involving Guarani-speaking communities would help establish the extent to which advances observed under experimental conditions translate into meaningful benefits in real-world contexts.

Although this work focuses specifically on Guarani, the methodological challenges and technological opportunities identified throughout the experiments may also be relevant to other low-resource languages, particularly those characterized by morphological complexity, frequent language mixing, and limited digital resources. In this sense, advancing AI technologies for Guarani represents not only an opportunity to expand the technological support available to its speakers but also a contribution towards a more linguistically inclusive AI landscape.


\begin{acks}
This work is partially funded by the IDB-Lab (grant agreement: No. ATN/OC-21347-PR) through the GuaranIA project. We thank the GuaranIA project team, in particular Ramón Araujo, Carlos Lugo, and Raquel Insfrán, for their valuable contributions in making the studies possible.
\end{acks}

\bibliographystyle{ACM-Reference-Format}
\bibliography{bibliography}

@String{Computer = "{IEEE} Computer" }

@String{Springer = "Springer-Verlag" }

@inproceedings{zhuo2023rethinking,
  title={Rethinking round-trip translation for machine translation evaluation},
  author={Zhuo, Terry Yue and Xu, Qiongkai and He, Xuanli and Cohn, Trevor},
  booktitle={Findings of the Association for Computational Linguistics: ACL 2023},
  pages={319--337},
  year={2023}
}

@article{meng2024simpo,
  title={Simpo: Simple preference optimization with a reference-free reward},
  author={Meng, Yu and Xia, Mengzhou and Chen, Danqi},
  journal={Advances in Neural Information Processing Systems},
  volume={37},
  pages={124198--124235},
  year={2024}
}

@misc{zamir2026byolbringlanguagellms,
      title={BYOL: Bring Your Own Language Into LLMs}, 
      author={Syed Waqas Zamir and Wassim Hamidouche and Boulbaba Ben Amor and Luana Marotti and Inbal Becker-Reshef and Juan Lavista Ferres},
      year={2026},
      eprint={2601.10804},
      archivePrefix={arXiv},
      primaryClass={cs.CL},
      url={https://arxiv.org/abs/2601.10804}, 
}

@inproceedings{post2018call,
  title={A call for clarity in reporting BLEU scores},
  author={Post, Matt},
  booktitle={Proceedings of the third conference on machine translation: Research papers},
  pages={186--191},
  year={2018}
}

@inproceedings{popovic2017chrf++,
  title={chrF++: words helping character n-grams},
  author={Popovi{\'c}, Maja},
  booktitle={Proceedings of the second conference on machine translation},
  pages={612--618},
  year={2017}
}

@inproceedings{papineni2002bleu,
  title={Bleu: a method for automatic evaluation of machine translation},
  author={Papineni, Kishore and Roukos, Salim and Ward, Todd and Zhu, Wei-Jing},
  booktitle={Proceedings of the 40th annual meeting of the Association for Computational Linguistics},
  pages={311--318},
  year={2002}
}

@article{babu2021xls,
  title={XLS-R: Self-supervised cross-lingual speech representation learning at scale},
  author={Babu, Arun and Wang, Changhan and Tjandra, Andros and Lakhotia, Kushal and Xu, Qiantong and Goyal, Naman and Singh, Kritika and Von Platen, Patrick and Saraf, Yatharth and Pino, Juan and others},
  journal={arXiv preprint arXiv:2111.09296},
  year={2021}
}

@article{romero2024automatic,
  title={Automatic speech recognition advancements for indigenous languages of the Americas},
  author={Romero, Monica and G{\'o}mez-Canaval, Sandra and Torre, Ivan G},
  journal={Applied Sciences},
  volume={14},
  number={15},
  pages={6497},
  year={2024},
  publisher={MDPI}
}

@inproceedings{lee2025lama,
  title={LAMA-UT: Language Agnostic Multilingual ASR Through Orthography Unification and Language-Specific Transliteration},
  author={Lee, Sangmin and Chung, Woojin and Kang, Hong-Goo},
  booktitle={Proceedings of the AAAI Conference on Artificial Intelligence},
  volume={39},
  number={23},
  pages={24393--24401},
  year={2025}
}

@inproceedings{radford2023robust,
  title={Robust speech recognition via large-scale weak supervision},
  author={Radford, Alec and Kim, Jong Wook and Xu, Tao and Brockman, Greg and McLeavey, Christine and Sutskever, Ilya},
  booktitle={International conference on machine learning},
  pages={28492--28518},
  year={2023},
  organization={PMLR}
}

@article{shahriar2024putting,
  title={Putting gpt-4o to the sword: A comprehensive evaluation of language, vision, speech, and multimodal proficiency},
  author={Shahriar, Sakib and Lund, Brady D and Mannuru, Nishith Reddy and Arshad, Muhammad Arbab and Hayawi, Kadhim and Bevara, Ravi Varma Kumar and Mannuru, Aashrith and Batool, Laiba},
  journal={Applied Sciences},
  volume={14},
  number={17},
  pages={7782},
  year={2024},
  publisher={MDPI}
}

@article{omnilingual2025omnilingual,
  title={Omnilingual asr: Open-source multilingual speech recognition for 1600+ languages},
  author={Omnilingual, ASR and Keren, Gil and Kozhevnikov, Artyom and Meng, Yen and Ropers, Christophe and Setzler, Matthew and Wang, Skyler and Adebara, Ife and Auli, Michael and Balioglu, Can and others},
  journal={arXiv preprint arXiv:2511.09690},
  year={2025}
}

@article{baevski2020wav2vec,
  title={wav2vec 2.0: A framework for self-supervised learning of speech representations},
  author={Baevski, Alexei and Zhou, Yuhao and Mohamed, Abdelrahman and Auli, Michael},
  journal={Advances in neural information processing systems},
  volume={33},
  pages={12449--12460},
  year={2020}
}

@article{pratap2024scaling,
  title={Scaling speech technology to 1,000+ languages},
  author={Pratap, Vineel and Tjandra, Andros and Shi, Bowen and Tomasello, Paden and Babu, Arun and Kundu, Sayani and Elkahky, Ali and Ni, Zhaoheng and Vyas, Apoorv and Fazel-Zarandi, Maryam and others},
  journal={Journal of Machine Learning Research},
  volume={25},
  number={97},
  pages={1--52},
  year={2024}
}

@inproceedings{ardila2020common,
  title={Common voice: A massively-multilingual speech corpus},
  author={Ardila, Rosana and Branson, Megan and Davis, Kelly and Kohler, Michael and Meyer, Josh and Henretty, Michael and Morais, Reuben and Saunders, Lindsay and Tyers, Francis and Weber, Gregor},
  booktitle={Proceedings of the twelfth language resources and evaluation conference},
  pages={4218--4222},
  year={2020}
}

@article{penedo2025fineweb2,
  title={FineWeb2: One Pipeline to Scale Them All--Adapting Pre-Training Data Processing to Every Language},
  author={Penedo, Guilherme and Kydl{\'\i}{\v{c}}ek, Hynek and Sabol{\v{c}}ec, Vinko and Messmer, Bettina and Foroutan, Negar and Kargaran, Amir Hossein and Raffel, Colin and Jaggi, Martin and Von Werra, Leandro and Wolf, Thomas},
  journal={arXiv preprint arXiv:2506.20920},
  year={2025}
}

@book{vasiliev2020natural,
  title={Natural language processing with Python and spaCy: A practical introduction},
  author={Vasiliev, Yuli},
  year={2020},
  publisher={No Starch Press}
}

@inproceedings{rust2021good,
  title={How good is your tokenizer? on the monolingual performance of multilingual language models},
  author={Rust, Phillip and Pfeiffer, Jonas and Vuli{\'c}, Ivan and Ruder, Sebastian and Gurevych, Iryna},
  booktitle={Proceedings of the 59th Annual Meeting of the Association for Computational Linguistics and the 11th International Joint Conference on Natural Language Processing (Volume 1: Long Papers)},
  pages={3118--3135},
  year={2021}
}

@online{openai_gpt4omini,
  author       = {{OpenAI}},
  title        = {GPT-4o mini --- OpenAI API Documentation},
  year         = {2024},
  url          = {https://developers.openai.com/api/docs/models/gpt-4o-mini},
  urldate      = {2026-11-16},
  organization = {OpenAI}
}

@techreport{xai_grok41_2025,
  author       = {{xAI}},
  title        = {Grok 4.1 Model Card},
  institution  = {xAI},
  year         = {2025},
  month        = nov,
  day          = {17},
  date         = {2025-11-17},
  url          = {https://data.x.ai/2025-11-17-grok-4-1-model-card.pdf},
  urldate      = {2026-11-16}
}

@online{google_gemini35flash_2026,
  author       = {{Google}},
  title        = {Gemini 3.5 Flash --- Gemini API Documentation},
  year         = {2026},
  month        = may,
  url          = {https://ai.google.dev/gemini-api/docs/models/gemini-3.5-flash},
  urldate      = {2026-11-16},
  organization = {Google AI for Developers}
}

@online{meta_llama3_modelcard_2024,
  author       = {{Meta AI}},
  title        = {Meta Llama 3 Model Card},
  year         = {2024},
  month        = apr,
  day          = {18},
  date         = {2024-04-18},
  url          = {https://github.com/meta-llama/llama-models/blob/main/models/llama3/MODEL_CARD.md},
  urldate      = {2026-11-16},
  organization = {Meta}
}

@online{mistral_large3_2025,
  author       = {{Mistral AI}},
  title        = {Mistral Large 3 --- Mistral AI Documentation},
  year         = {2025},
  month        = dec,
  day          = {2},
  date         = {2025-12-02},
  url          = {https://docs.mistral.ai/models/mistral-large-3-25-12},
  urldate      = {2026-11-16},
  organization = {Mistral AI}
}

@article{brown2001interval,
  title={Interval estimation for a binomial proportion},
  author={Brown, Lawrence D and Cai, T Tony and DasGupta, Anirban},
  journal={Statistical science},
  pages={101--117},
  year={2001},
  publisher={JSTOR}
}

@inproceedings{joshi-etal-2020-state,
    title = "The State and Fate of Linguistic Diversity and Inclusion in the {NLP} World",
    author = "Joshi, Pratik  and
      Santy, Sebastin  and
      Budhiraja, Amar  and
      Bali, Kalika  and
      Choudhury, Monojit",
    editor = "Jurafsky, Dan  and
      Chai, Joyce  and
      Schluter, Natalie  and
      Tetreault, Joel",
    booktitle = "Proceedings of the 58th Annual Meeting of the {A}ssociation for {C}omputational {L}inguistics",
    month = jul,
    year = "2020",
    address = "Online",
    publisher = "Association for Computational Linguistics",
    url = "https://aclanthology.org/2020.acl-main.560/",
    doi = "10.18653/v1/2020.acl-main.560",
    pages = "6282--6293"
}

@inproceedings{hu2020xtreme,
  title={Xtreme: A massively multilingual multi-task benchmark for evaluating cross-lingual generalisation},
  author={Hu, Junjie and Ruder, Sebastian and Siddhant, Aditya and Neubig, Graham and Firat, Orhan and Johnson, Melvin},
  booktitle={International conference on machine learning},
  pages={4411--4421},
  year={2020},
  organization={PMLR}
}

@misc{garces2024lenguas,
  author       = {Garces, Shantal},
  title        = {{¿Cuáles son las lenguas indígenas más habladas en América Latina?}},
  howpublished = {Babbel Magazine. \url{https://es.babbel.com/es/magazine/lenguas-indigenas-mas-habladas-en-america-latina}},
  year         = {2024},
  month        = {aug},
  day          = {9},
  note         = {Accessed: 2026-11-17}
}

@article{estigarribia2018analyzing,
  title={Analyzing the structure of code-switched written texts: The case of Guarani-Spanish Jopara in the novel Ramona Quebranto},
  author={Estigarribia, Bruno and Wilkins, Zachary},
  journal={Linguistic Variation},
  volume={18},
  number={1},
  pages={120--143},
  year={2018},
  publisher={John Benjamins Publishing Company, Amsterdam/Philadelphia}
}

@article{ortega2020neural,
  title={Neural machine translation with a polysynthetic low resource language: JE Ortega et al.},
  author={Ortega, John E and Castro Mamani, Richard and Cho, Kyunghyun},
  journal={Machine Translation},
  volume={34},
  number={4},
  pages={325--346},
  year={2020},
  publisher={Springer}
}

@inproceedings{marchisio-etal-2024-understanding,
    title = "Understanding and Mitigating Language Confusion in {LLM}s",
    author = "Marchisio, Kelly  and
      Ko, Wei-Yin  and
      Berard, Alexandre  and
      Dehaze, Th{\'e}o  and
      Ruder, Sebastian",
    editor = "Al-Onaizan, Yaser  and
      Bansal, Mohit  and
      Chen, Yun-Nung",
    booktitle = "Proceedings of the 2024 Conference on Empirical Methods in Natural Language Processing",
    month = nov,
    year = "2024",
    address = "Miami, Florida, USA",
    publisher = "Association for Computational Linguistics",
    url = "https://aclanthology.org/2024.emnlp-main.380/",
    doi = "10.18653/v1/2024.emnlp-main.380",
    pages = "6653--6677"
}

@inproceedings{gupta-etal-2025-found,
    title = "Found in Translation: Measuring Multilingual {LLM} Consistency as Simple as Translate then Evaluate",
    author = "Gupta, Ashim  and
      Mehta, Maitrey  and
      Xu, Zhichao  and
      Srikumar, Vivek",
    editor = "Inui, Kentaro  and
      Sakti, Sakriani  and
      Wang, Haofen  and
      Wong, Derek F.  and
      Bhattacharyya, Pushpak  and
      Banerjee, Biplab  and
      Ekbal, Asif  and
      Chakraborty, Tanmoy  and
      Singh, Dhirendra Pratap",
    booktitle = "Proceedings of the 14th International Joint Conference on Natural Language Processing and the 4th Conference of the {A}sia-Pacific Chapter of the {A}ssociation for {C}omputational {L}inguistics",
    month = dec,
    year = "2025",
    address = "Mumbai, India",
    publisher = "The Asian Federation of Natural Language Processing and The Association for Computational Linguistics",
    url = "https://aclanthology.org/2025.ijcnlp-long.185/",
    doi = "10.18653/v1/2025.ijcnlp-long.185",
    pages = "3477--3496",
    ISBN = "979-8-89176-298-5"
}

@article{goyal-etal-2022-flores,
    title = "The {F}lores-101 Evaluation Benchmark for Low-Resource and Multilingual Machine Translation",
    author = "Goyal, Naman  and
      Gao, Cynthia  and
      Chaudhary, Vishrav  and
      Chen, Peng-Jen  and
      Wenzek, Guillaume  and
      Ju, Da  and
      Krishnan, Sanjana  and
      Ranzato, Marc{'}Aurelio  and
      Guzm{\'a}n, Francisco  and
      Fan, Angela",
    editor = "Roark, Brian  and
      Nenkova, Ani",
    journal = "Transactions of the Association for Computational Linguistics",
    volume = "10",
    year = "2022",
    address = "Cambridge, MA",
    publisher = "MIT Press",
    url = "https://aclanthology.org/2022.tacl-1.30/",
    doi = "10.1162/tacl_a_00474",
    pages = "522--538"
}

@misc{cobbe2021trainingverifierssolvemath,
      title={Training Verifiers to Solve Math Word Problems}, 
      author={Karl Cobbe and Vineet Kosaraju and Mohammad Bavarian and Mark Chen and Heewoo Jun and Lukasz Kaiser and Matthias Plappert and Jerry Tworek and Jacob Hilton and Reiichiro Nakano and Christopher Hesse and John Schulman},
      year={2021},
      eprint={2110.14168},
      archivePrefix={arXiv},
      primaryClass={cs.LG},
      url={https://arxiv.org/abs/2110.14168}, 
}

@misc{shi2022languagemodelsmultilingualchainofthought,
      title={Language Models are Multilingual Chain-of-Thought Reasoners}, 
      author={Freda Shi and Mirac Suzgun and Markus Freitag and Xuezhi Wang and Suraj Srivats and Soroush Vosoughi and Hyung Won Chung and Yi Tay and Sebastian Ruder and Denny Zhou and Dipanjan Das and Jason Wei},
      year={2022},
      eprint={2210.03057},
      archivePrefix={arXiv},
      primaryClass={cs.CL},
      url={https://arxiv.org/abs/2210.03057}, 
}

@misc{dementieva2026pluramath,
      title={PluraMath: Extending Mathematical Reasoning Evaluation Beyond High-Resource Languages}, 
      author={Daryna Dementieva and Nikolay Babakov and Kathy Hämmerl and Ilseyar Alimova and Jindřich Libovický and Shu Okabe and Miras Baisbay and Lukas Edman and Abrorkhon Inomkhujaev and Antonia Karamolegkou and Mateusz Lango and Volkan Özer and Nikola Selic and Subhankar Swain and Tsedeniya Kinfe Temesgen and Galit Bary Weisberg and Alexander Fraser},
      year={2026},
      eprint={2607.05992},
      archivePrefix={arXiv},
      primaryClass={cs.CL},
      url={https://arxiv.org/abs/2607.05992}, 
}

@article{pratap2024mms,
  author  = {Vineel Pratap and Andros Tjandra and Bowen Shi and Paden Tomasello and Arun Babu and Sayani Kundu and Ali Elkahky and Zhaoheng Ni and Apoorv Vyas and Maryam Fazel-Zarandi and Alexei Baevski and Yossi Adi and Xiaohui Zhang and Wei-Ning Hsu and Alexis Conneau and Michael Auli},
  title   = {Scaling Speech Technology to 1,000+ Languages},
  journal = {Journal of Machine Learning Research},
  year    = {2024},
  volume  = {25},
  number  = {97},
  pages   = {1--52},
  url     = {http://jmlr.org/papers/v25/23-1318.html}
}

@article{petrov2023language,
  title={Language model tokenizers introduce unfairness between languages},
  author={Petrov, Aleksandar and La Malfa, Emanuele and Torr, Philip and Bibi, Adel},
  journal={Advances in neural information processing systems},
  volume={36},
  pages={36963--36990},
  year={2023}
}

@inproceedings{limisiewicz2023tokenization,
    title = "Tokenization Impacts Multilingual Language Modeling: Assessing Vocabulary Allocation and Overlap Across Languages",
    author = "Limisiewicz, Tomasz  and
      Balhar, Ji{\v{r}}{\'i}  and
      Mare{\v{c}}ek, David",
    editor = "Rogers, Anna  and
      Boyd-Graber, Jordan  and
      Okazaki, Naoaki",
    booktitle = "Findings of the {A}ssociation for {C}omputational {L}inguistics: {ACL} 2023",
    month = jul,
    year = "2023",
    address = "Toronto, Canada",
    publisher = "Association for Computational Linguistics",
    url = "https://aclanthology.org/2023.findings-acl.350/",
    doi = "10.18653/v1/2023.findings-acl.350",
    pages = "5661--5681"
}

@inproceedings{zhu2024multilingual,
    title = "Multilingual Machine Translation with Large Language Models: Empirical Results and Analysis",
    author = "Zhu, Wenhao  and
      Liu, Hongyi  and
      Dong, Qingxiu  and
      Xu, Jingjing  and
      Huang, Shujian  and
      Kong, Lingpeng  and
      Chen, Jiajun  and
      Li, Lei",
    editor = "Duh, Kevin  and
      Gomez, Helena  and
      Bethard, Steven",
    booktitle = "Findings of the {A}ssociation for {C}omputational {L}inguistics: {NAACL} 2024",
    month = jun,
    year = "2024",
    address = "Mexico City, Mexico",
    publisher = "Association for Computational Linguistics",
    url = "https://aclanthology.org/2024.findings-naacl.176/",
    doi = "10.18653/v1/2024.findings-naacl.176",
    pages = "2765--2781"
}

@inproceedings{liu2025conditions,
    title = "Conditions for Catastrophic Forgetting in Multilingual Translation",
    author = "Liu, Danni  and
      Niehues, Jan",
    editor = "Adelani, David Ifeoluwa  and
      Arnett, Catherine  and
      Ataman, Duygu  and
      Chang, Tyler A.  and
      Gonen, Hila  and
      Raja, Rahul  and
      Schmidt, Fabian  and
      Stap, David  and
      Wang, Jiayi",
    booktitle = "Proceedings of the 5th Workshop on Multilingual Representation Learning ({MRL} 2025)",
    month = nov,
    year = "2025",
    address = "Suzhuo, China",
    publisher = "Association for Computational Linguistics",
    url = "https://aclanthology.org/2025.mrl-main.23/",
    doi = "10.18653/v1/2025.mrl-main.23",
    pages = "347--359",
    ISBN = "979-8-89176-345-6"
}

@inproceedings{sobhani2026mathmist,
    title = "{M}ath{M}ist: A Parallel Multilingual Benchmark Dataset for Mathematical Problem Solving and Reasoning",
    author = "E Sobhani, Mahbub  and
      Sayeedi, Md. Faiyaz Abdullah  and
      Mohiuddin, Tasnim  and
      Islam, Md Mofijul  and
      Shatabda, Swakkhar",
    editor = "Demberg, Vera  and
      Inui, Kentaro  and
      Marquez, Llu{\'i}s",
    booktitle = "Findings of the {A}ssociation for {C}omputational {L}inguistics: {EACL} 2026",
    month = mar,
    year = "2026",
    address = "Rabat, Morocco",
    publisher = "Association for Computational Linguistics",
    url = "https://aclanthology.org/2026.findings-eacl.131/",
    doi = "10.18653/v1/2026.findings-eacl.131",
    pages = "2524--2550",
    ISBN = "979-8-89176-386-9"
}

@misc{kojima2023llmzeroshot,
      title={Large Language Models are Zero-Shot Reasoners}, 
      author={Takeshi Kojima and Shixiang Shane Gu and Machel Reid and Yutaka Matsuo and Yusuke Iwasawa},
      year={2023},
      eprint={2205.11916},
      archivePrefix={arXiv},
      primaryClass={cs.CL},
      url={https://arxiv.org/abs/2205.11916}, 
}

@misc{keren2025omnilingual,
      title={Omnilingual ASR: Open-Source Multilingual Speech Recognition for 1600+ Languages}, 
      author={Gil Keren and Artyom Kozhevnikov and Yen Meng and Christophe Ropers and Matthew Setzler and Skyler Wang and Ife Adebara and Michael Auli and Can Balioglu and Kevin Chan and Chierh Cheng and Joe Chuang and Caley Droof and Mark Duppenthaler and Paul-Ambroise Duquenne and Alexander Erben and Cynthia Gao and Gabriel Mejia Gonzalez and Kehan Lyu and Sagar Miglani and Vineel Pratap and Kaushik Ram Sadagopan and Safiyyah Saleem and Arina Turkatenko and Albert Ventayol-Boada and Zheng-Xin Yong and Yu-An Chung and Jean Maillard and Rashel Moritz and Alexandre Mourachko and Mary Williamson and Shireen Yates},
      year={2025},
      eprint={2511.09690},
      archivePrefix={arXiv},
      primaryClass={cs.CL},
      url={https://arxiv.org/abs/2511.09690}, 
}

@inproceedings{chen2024evaluating,
    title = "Evaluating Self-Supervised Speech Representations for Indigenous {A}merican Languages",
    author = "Chen, Chih-Chen  and
      Chen, William  and
      Zevallos, Rodolfo Joel  and
      Ortega, John E.",
    editor = "Calzolari, Nicoletta  and
      Kan, Min-Yen  and
      Hoste, Veronique  and
      Lenci, Alessandro  and
      Sakti, Sakriani  and
      Xue, Nianwen",
    booktitle = "Proceedings of the 2024 Joint International Conference on Computational Linguistics, Language Resources and Evaluation ({LREC}-{COLING} 2024)",
    month = may,
    year = "2024",
    address = "Torino, Italia",
    publisher = "ELRA and ICCL",
    url = "https://aclanthology.org/2024.lrec-main.571/",
    pages = "6444--6450"
}

@inproceedings{thennal2025advocating,
    title = "Advocating Character Error Rate for Multilingual {ASR} Evaluation",
    author = "K, Thennal D  and
      James, Jesin  and
      Gopinath, Deepa Padmini  and
      K, Muhammed Ashraf",
    editor = "Chiruzzo, Luis  and
      Ritter, Alan  and
      Wang, Lu",
    booktitle = "Findings of the {A}ssociation for {C}omputational {L}inguistics: {NAACL} 2025",
    month = apr,
    year = "2025",
    address = "Albuquerque, New Mexico",
    publisher = "Association for Computational Linguistics",
    url = "https://aclanthology.org/2025.findings-naacl.277/",
    doi = "10.18653/v1/2025.findings-naacl.277",
    pages = "4941--4950",
    ISBN = "979-8-89176-195-7"
}

@inproceedings{chen2024monolingual,
    title = "Monolingual or Multilingual Instruction Tuning: Which Makes a Better Alpaca",
    author = "Chen, Pinzhen  and
      Ji, Shaoxiong  and
      Bogoychev, Nikolay  and
      Kutuzov, Andrey  and
      Haddow, Barry  and
      Heafield, Kenneth",
    editor = "Graham, Yvette  and
      Purver, Matthew",
    booktitle = "Findings of the {A}ssociation for {C}omputational {L}inguistics: {EACL} 2024",
    month = mar,
    year = "2024",
    address = "St. Julian{'}s, Malta",
    publisher = "Association for Computational Linguistics",
    url = "https://aclanthology.org/2024.findings-eacl.90/",
    doi = "10.18653/v1/2024.findings-eacl.90",
    pages = "1347--1356"
}

@inproceedings{chang2024multilinguality,
    title = "When Is Multilinguality a Curse? Language Modeling for 250 High- and Low-Resource Languages",
    author = "Chang, Tyler A.  and
      Arnett, Catherine  and
      Tu, Zhuowen  and
      Bergen, Benjamin K.",
    editor = "Al-Onaizan, Yaser  and
      Bansal, Mohit  and
      Chen, Yun-Nung",
    booktitle = "Proceedings of the 2024 Conference on Empirical Methods in Natural Language Processing",
    month = nov,
    year = "2024",
    address = "Miami, Florida, USA",
    publisher = "Association for Computational Linguistics",
    url = "https://aclanthology.org/2024.emnlp-main.236/",
    doi = "10.18653/v1/2024.emnlp-main.236",
    pages = "4074--4096"
}

@inproceedings{stackhouse2026systematic,
    title = "A Systematic Comparison of Parameter-Efficient Fine-Tuning Techniques for Low-Resource Neural Machine Translation: Evidence from Indigenous Languages of the {A}mericas",
    author = "Stackhouse, Drew  and
      Debenedetto, Justin",
    editor = "Mager, Manuel  and
      Ebrahimi, Abteen  and
      Bui, Minh Duc  and
      Pugh, Robert  and
      Oncevay, Arturo  and
      Chiruzzo, Luis  and
      Solano, Rolando Coto  and
      Rijhwani, Shruti  and
      von der Wense, Katharina",
    booktitle = "Proceedings of the Sixth Workshop on {NLP} for Indigenous Languages of the {A}mericas ({A}mericas{NLP})",
    month = jul,
    year = "2026",
    address = "San Diego, California, USA",
    publisher = "Association for Computational Linguistics",
    url = "https://aclanthology.org/2026.americasnlp-6.4/",
    doi = "10.18653/v1/2026.americasnlp-6.4",
    pages = "33--45",
    ISBN = "979-8-89176-415-6"
}

@inproceedings{ebrahimi2022americasnli,
    title = "{A}mericas{NLI}: Evaluating Zero-shot Natural Language Understanding of Pretrained Multilingual Models in Truly Low-resource Languages",
    author = "Ebrahimi, Abteen  and
      Mager, Manuel  and
      Oncevay, Arturo  and
      Chaudhary, Vishrav  and
      Chiruzzo, Luis  and
      Fan, Angela  and
      Ortega, John  and
      Ramos, Ricardo  and
      Rios, Annette  and
      Meza Ruiz, Ivan Vladimir  and
      Gim{\'e}nez-Lugo, Gustavo  and
      Mager, Elisabeth  and
      Neubig, Graham  and
      Palmer, Alexis  and
      Coto-Solano, Rolando  and
      Vu, Thang  and
      Kann, Katharina",
    editor = "Muresan, Smaranda  and
      Nakov, Preslav  and
      Villavicencio, Aline",
    booktitle = "Proceedings of the 60th Annual Meeting of the {A}ssociation for {C}omputational {L}inguistics (Volume 1: Long Papers)",
    month = may,
    year = "2022",
    address = "Dublin, Ireland",
    publisher = "Association for Computational Linguistics",
    url = "https://aclanthology.org/2022.acl-long.435/",
    doi = "10.18653/v1/2022.acl-long.435",
    pages = "6279--6299"
}

@inproceedings{vemula2025rethinking,
    title = "Rethinking Tokenization for Rich Morphology: The Dominance of Unigram over {BPE} and Morphological Alignment",
    author = "Vemula, Saketh Reddy  and
      Dandapat, Sandipan  and
      Sharma, Dipti  and
      Krishnamurthy, Parameswari",
    editor = "T.Y.S.S, Santosh  and
      Shimizu, Shuichiro  and
      Gong, Yifan",
    booktitle = "The 14th International Joint Conference on Natural Language Processing and The 4th Conference of the {A}sia-Pacific Chapter of the {A}ssociation for {C}omputational {L}inguistics: Student Research Workshop",
    month = dec,
    year = "2025",
    address = "Mumbai, India",
    publisher = "Association for Computational Linguistics",
    url = "https://aclanthology.org/2025.ijcnlp-srw.20/",
    doi = "10.18653/v1/2025.ijcnlp-srw.20",
    pages = "232--252",
    ISBN = "979-8-89176-304-3"
}

@inproceedings{chiruzzo2022jojajovai,
    title = "Jojajovai: A Parallel {G}uarani-{S}panish Corpus for {MT} Benchmarking",
    author = {Chiruzzo, Luis  and
      G{\'o}ngora, Santiago  and
      Alvarez, Aldo  and
      Gim{\'e}nez-Lugo, Gustavo  and
      Ag{\"u}ero-Torales, Marvin  and
      Rodr{\'i}guez, Yliana},
    editor = "Calzolari, Nicoletta  and
      B{\'e}chet, Fr{\'e}d{\'e}ric  and
      Blache, Philippe  and
      Choukri, Khalid  and
      Cieri, Christopher  and
      Declerck, Thierry  and
      Goggi, Sara  and
      Isahara, Hitoshi  and
      Maegaard, Bente  and
      Mariani, Joseph  and
      Mazo, H{\'e}l{\`e}ne  and
      Odijk, Jan  and
      Piperidis, Stelios",
    booktitle = "Proceedings of the Thirteenth Language Resources and Evaluation Conference",
    month = jun,
    year = "2022",
    address = "Marseille, France",
    publisher = "European Language Resources Association",
    url = "https://aclanthology.org/2022.lrec-1.226/",
    pages = "2098--2107"
}

@inproceedings{fu2025reliable,
    title = "How Reliable is Multilingual {LLM}-as-a-Judge?",
    author = "Fu, Xiyan  and
      Liu, Wei",
    editor = "Christodoulopoulos, Christos  and
      Chakraborty, Tanmoy  and
      Rose, Carolyn  and
      Peng, Violet",
    booktitle = "Findings of the {A}ssociation for {C}omputational {L}inguistics: {EMNLP} 2025",
    month = nov,
    year = "2025",
    address = "Suzhou, China",
    publisher = "Association for Computational Linguistics",
    url = "https://aclanthology.org/2025.findings-emnlp.587/",
    doi = "10.18653/v1/2025.findings-emnlp.587",
    pages = "11040--11053",
    ISBN = "979-8-89176-335-7"
}

@inproceedings{dogruoz2026challenges,
    title = "Challenges and Recommendations for {LLM}-as-a-Judge in Multilingual Settings and for Low-Resource Languages",
    author = {Do{\u{g}}ru{\"o}z, A. Seza  and
      Liao, Xixian  and
      Blaschke, Verena  and
      Prange, Jakob  and
      Li, Senyu  and
      Adelani, David Ifeoluwa},
    editor = "Lee, Hung-Yi  and
      Dev, Sunipa  and
      Li, Jessy  and
      Elliott, Desmond",
    booktitle = "Findings of the {A}ssociation for {C}omputational {L}inguistics: {EMNLP} 2026",
    month = oct,
    year = "2026",
    address = "Budapest, Hungary",
    publisher = "Association for Computational Linguistics",
    url = "https://aclanthology.org/2026.findings-emnlp.2021/",
    doi = "10.18653/2026.findings-emnlp.2021",
    pages = "43001--43026",
    ISBN = "979-8-89176-462-0"
}

@inproceedings{moon2020revisiting,
    title = "Revisiting Round-trip Translation for Quality Estimation",
    author = "Moon, Jihyung  and
      Cho, Hyunchang  and
      Park, Eunjeong L.",
    editor = "Martins, Andr{\'e}  and
      Moniz, Helena  and
      Fumega, Sara  and
      Martins, Bruno  and
      Batista, Fernando  and
      Coheur, Luisa  and
      Parra, Carla  and
      Trancoso, Isabel  and
      Turchi, Marco  and
      Bisazza, Arianna  and
      Moorkens, Joss  and
      Guerberof, Ana  and
      Nurminen, Mary  and
      Marg, Lena  and
      Forcada, Mikel L.",
    booktitle = "Proceedings of the 22nd Annual Conference of the {E}uropean Association for Machine Translation",
    month = nov,
    year = "2020",
    address = "Lisboa, Portugal",
    publisher = "European Association for Machine Translation",
    url = "https://aclanthology.org/2020.eamt-1.11/",
    pages = "91--104"
}

@inproceedings{ko2025understand,
    title = "Understand, Solve and Translate: Bridging the Multilingual Mathematical Reasoning Gap",
    author = "Ko, Hyunwoo  and
      Son, Guijin  and
      Choi, Dasol",
    editor = "Adelani, David Ifeoluwa  and
      Arnett, Catherine  and
      Ataman, Duygu  and
      Chang, Tyler A.  and
      Gonen, Hila  and
      Raja, Rahul  and
      Schmidt, Fabian  and
      Stap, David  and
      Wang, Jiayi",
    booktitle = "Proceedings of the 5th Workshop on Multilingual Representation Learning ({MRL} 2025)",
    month = nov,
    year = "2025",
    address = "Suzhuo, China",
    publisher = "Association for Computational Linguistics",
    url = "https://aclanthology.org/2025.mrl-main.6/",
    doi = "10.18653/v1/2025.mrl-main.6",
    pages = "78--95",
    ISBN = "979-8-89176-345-6"
}

@misc{kim2021semantic,
      title={Semantic Distance: A New Metric for ASR Performance Analysis Towards Spoken Language Understanding}, 
      author={Suyoun Kim and Abhinav Arora and Duc Le and Ching-Feng Yeh and Christian Fuegen and Ozlem Kalinli and Michael L. Seltzer},
      year={2021},
      eprint={2104.02138},
      archivePrefix={arXiv},
      primaryClass={cs.CL},
      url={https://arxiv.org/abs/2104.02138}, 
}

@article{rugayanetal2023perceptual,
  author  = {Rugayan, Janine and Salvi, Giampiero and Svendsen, Torbjørn},
  title   = {Perceptual and Task-Oriented Assessment of a Semantic Metric for ASR Evaluation},
  journal = {INTERSPEECH 2023},
  year    = {2023},
  pages   = {2158--2162},
  doi     = {10.21437/interspeech.2023-1778}
}

@inproceedings{leferrand2020enabling,
    title = "Enabling Interactive Transcription in an Indigenous Community",
    author = "Le Ferrand, Eric  and
      Bird, Steven  and
      Besacier, Laurent",
    editor = "Scott, Donia  and
      Bel, Nuria  and
      Zong, Chengqing",
    booktitle = "Proceedings of the 28th International Conference on Computational Linguistics",
    month = dec,
    year = "2020",
    address = "Barcelona, Spain (Online)",
    publisher = "International Committee on Computational Linguistics",
    url = "https://aclanthology.org/2020.coling-main.303/",
    doi = "10.18653/v1/2020.coling-main.303",
    pages = "3422--3428"
}

@inproceedings{leferrand2024enenlhet,
    title = "Enenlhet as a case-study to investigate {ASR} model generalizability for language documentation",
    author = "Le Ferrand, {\'E}ric  and
      Heaton, Raina  and
      Prud{'}hommeaux, Emily",
    editor = "Mager, Manuel  and
      Ebrahimi, Abteen  and
      Rijhwani, Shruti  and
      Oncevay, Arturo  and
      Chiruzzo, Luis  and
      Pugh, Robert  and
      von der Wense, Katharina",
    booktitle = "Proceedings of the 4th Workshop on Natural Language Processing for Indigenous Languages of the {A}mericas ({A}mericas{NLP} 2024)",
    month = jun,
    year = "2024",
    address = "Mexico City, Mexico",
    publisher = "Association for Computational Linguistics",
    url = "https://aclanthology.org/2024.americasnlp-1.15/",
    doi = "10.18653/v1/2024.americasnlp-1.15",
    pages = "132--137"
}

@article{aguerotorales2023multidimensional,
  author  = {Ag{\"u}ero-Torales, Marvin M. and L{\'o}pez-Herrera, Antonio G. and Vilares, David},
  title   = {Multidimensional Affective Analysis for Low-Resource Languages: A Use Case with Guarani-Spanish Code-Switching Language},
  journal = {Cognitive Computation},
  year    = {2023},
  volume  = {15},
  number  = {4},
  pages   = {1391--1406},
  doi     = {10.1007/s12559-023-10165-0}
}

@inproceedings{yong2023bloom,
    title = "{BLOOM}+1: Adding Language Support to {BLOOM} for Zero-Shot Prompting",
    author = "Yong, Zheng Xin  and
      Schoelkopf, Hailey  and
      Muennighoff, Niklas  and
      Aji, Alham Fikri  and
      Adelani, David Ifeoluwa  and
      Almubarak, Khalid  and
      Bari, M Saiful  and
      Sutawika, Lintang  and
      Kasai, Jungo  and
      Baruwa, Ahmed  and
      Winata, Genta  and
      Biderman, Stella  and
      Raff, Edward  and
      Radev, Dragomir  and
      Nikoulina, Vassilina",
    editor = "Rogers, Anna  and
      Boyd-Graber, Jordan  and
      Okazaki, Naoaki",
    booktitle = "Proceedings of the 61st Annual Meeting of the {A}ssociation for {C}omputational {L}inguistics (Volume 1: Long Papers)",
    month = jul,
    year = "2023",
    address = "Toronto, Canada",
    publisher = "Association for Computational Linguistics",
    url = "https://aclanthology.org/2023.acl-long.653/",
    doi = "10.18653/v1/2023.acl-long.653",
    pages = "11682--11703"
}

@inproceedings{gururanga2020ndont,
    title = "Don{'}t Stop Pretraining: Adapt Language Models to Domains and Tasks",
    author = "Gururangan, Suchin  and
      Marasovi{\'c}, Ana  and
      Swayamdipta, Swabha  and
      Lo, Kyle  and
      Beltagy, Iz  and
      Downey, Doug  and
      Smith, Noah A.",
    editor = "Jurafsky, Dan  and
      Chai, Joyce  and
      Schluter, Natalie  and
      Tetreault, Joel",
    booktitle = "Proceedings of the 58th Annual Meeting of the {A}ssociation for {C}omputational {L}inguistics",
    month = jul,
    year = "2020",
    address = "Online",
    publisher = "Association for Computational Linguistics",
    url = "https://aclanthology.org/2020.acl-main.740/",
    doi = "10.18653/v1/2020.acl-main.740",
    pages = "8342--8360"
}

@inproceedings{pfeiffer2020mad,
    title = "{MAD-X}: {A}n {A}dapter-{B}ased {F}ramework for {M}ulti-{T}ask {C}ross-{L}ingual {T}ransfer",
    author = "Pfeiffer, Jonas  and
      Vuli{\'c}, Ivan  and
      Gurevych, Iryna  and
      Ruder, Sebastian",
    editor = "Webber, Bonnie  and
      Cohn, Trevor  and
      He, Yulan  and
      Liu, Yang",
    booktitle = "Proceedings of the 2020 Conference on Empirical Methods in Natural Language Processing ({EMNLP})",
    month = nov,
    year = "2020",
    address = "Online",
    publisher = "Association for Computational Linguistics",
    url = "https://aclanthology.org/2020.emnlp-main.617/",
    doi = "10.18653/v1/2020.emnlp-main.617",
    pages = "7654--7673"
}

@article{kreutzer2022quality,
    title = "Quality at a Glance: An Audit of Web-Crawled Multilingual Datasets",
    author = {Kreutzer, Julia  and
      Caswell, Isaac  and
      Wang, Lisa  and
      Wahab, Ahsan  and
      van Esch, Daan  and
      Ulzii-Orshikh, Nasanbayar  and
      Tapo, Allahsera  and
      Subramani, Nishant  and
      Sokolov, Artem  and
      Sikasote, Claytone  and
      Setyawan, Monang  and
      Sarin, Supheakmungkol  and
      Samb, Sokhar  and
      Sagot, Beno{\^i}t  and
      Rivera, Clara  and
      Rios, Annette  and
      Papadimitriou, Isabel  and
      Osei, Salomey  and
      Suarez, Pedro Ortiz  and
      Orife, Iroro  and
      Ogueji, Kelechi  and
      Rubungo, Andre Niyongabo  and
      Nguyen, Toan Q.  and
      M{\"u}ller, Mathias  and
      M{\"u}ller, Andr{\'e}  and
      Muhammad, Shamsuddeen Hassan  and
      Muhammad, Nanda  and
      Mnyakeni, Ayanda  and
      Mirzakhalov, Jamshidbek  and
      Matangira, Tapiwanashe  and
      Leong, Colin  and
      Lawson, Nze  and
      Kudugunta, Sneha  and
      Jernite, Yacine  and
      Jenny, Mathias  and
      Firat, Orhan  and
      Dossou, Bonaventure F. P.  and
      Dlamini, Sakhile  and
      de Silva, Nisansa  and
      {\c{C}}abuk Ball{\i}, Sakine  and
      Biderman, Stella  and
      Battisti, Alessia  and
      Baruwa, Ahmed  and
      Bapna, Ankur  and
      Baljekar, Pallavi  and
      Azime, Israel Abebe  and
      Awokoya, Ayodele  and
      Ataman, Duygu  and
      Ahia, Orevaoghene  and
      Ahia, Oghenefego  and
      Agrawal, Sweta  and
      Adeyemi, Mofetoluwa},
    editor = "Roark, Brian  and
      Nenkova, Ani",
    journal = "Transactions of the Association for Computational Linguistics",
    volume = "10",
    year = "2022",
    address = "Cambridge, MA",
    publisher = "MIT Press",
    url = "https://aclanthology.org/2022.tacl-1.4/",
    doi = "10.1162/tacl_a_00447",
    pages = "50--72"
}

@inproceedings{yu2022beyond,
    title = "Beyond Counting Datasets: A Survey of Multilingual Dataset Construction and Necessary Resources",
    author = "Yu, Xinyan  and
      Chatterjee, Trina  and
      Asai, Akari  and
      Hu, Junjie  and
      Choi, Eunsol",
    editor = "Goldberg, Yoav  and
      Kozareva, Zornitsa  and
      Zhang, Yue",
    booktitle = "Findings of the {A}ssociation for {C}omputational {L}inguistics: {EMNLP} 2022",
    month = dec,
    year = "2022",
    address = "Abu Dhabi, United Arab Emirates",
    publisher = "Association for Computational Linguistics",
    url = "https://aclanthology.org/2022.findings-emnlp.273/",
    doi = "10.18653/v1/2022.findings-emnlp.273",
    pages = "3725--3743"
}

@misc{kudugunta2023madlad400,
      title={MADLAD-400: A Multilingual And Document-Level Large Audited Dataset}, 
      author={Sneha Kudugunta and Isaac Caswell and Biao Zhang and Xavier Garcia and Christopher A. Choquette-Choo and Katherine Lee and Derrick Xin and Aditya Kusupati and Romi Stella and Ankur Bapna and Orhan Firat},
      year={2023},
      eprint={2309.04662},
      archivePrefix={arXiv},
      primaryClass={cs.CL}
}

@inproceedings{chiruzzo2023overview,
  author    = {Chiruzzo, Luis and Ag{\"u}ero-Torales, Marvin and Gim{\'e}nez-Lugo, Gustavo and Alvarez, Aldo and Rodr{\'i}guez, Yliana and G{\'o}ngora, Santiago and Solorio, Thamar},
  title     = {Overview of {GUA-SPA} at {IberLEF} 2023: {Guaran{\'i}}--{Spanish} Code-Switching Analysis},
  booktitle = {Proceedings of the IberLEF 2023 Conference},
  year      = {2023},
  note      = {arXiv:2309.06163}
}

@inproceedings{kuznetsova-tyers-2021-finite,
    title = "A finite-state morphological analyser for {P}araguayan {G}uaran{\'i}",
    author = "Kuznetsova, Anastasia  and
      Tyers, Francis",
    editor = "Mager, Manuel  and
      Oncevay, Arturo  and
      Rios, Annette  and
      Ruiz, Ivan Vladimir Meza  and
      Palmer, Alexis  and
      Neubig, Graham  and
      Kann, Katharina",
    booktitle = "Proceedings of the First Workshop on Natural Language Processing for Indigenous Languages of the {A}mericas",
    month = jun,
    year = "2021",
    address = "Online",
    publisher = "Association for Computational Linguistics",
    url = "https://aclanthology.org/2021.americasnlp-1.9/",
    doi = "10.18653/v1/2021.americasnlp-1.9",
    pages = "81--89"
}

@misc{schwartz2020neuralpolysyntheticlanguagemodelling,
      title={Neural Polysynthetic Language Modelling}, 
      author={Lane Schwartz and Francis Tyers and Lori Levin and Christo Kirov and Patrick Littell and Chi-kiu Lo and Emily Prud'hommeaux and Hyunji Hayley Park and Kenneth Steimel and Rebecca Knowles and Jeffrey Micher and Lonny Strunk and Han Liu and Coleman Haley and Katherine J. Zhang and Robbie Jimmerson and Vasilisa Andriyanets and Aldrian Obaja Muis and Naoki Otani and Jong Hyuk Park and Zhisong Zhang},
      year={2020},
      eprint={2005.05477},
      archivePrefix={arXiv},
      primaryClass={cs.CL},
      url={https://arxiv.org/abs/2005.05477}, 
}

@inproceedings{pfeiffer-etal-2021-unks,
    title = "{UNK}s Everywhere: {A}dapting Multilingual Language Models to New Scripts",
    author = "Pfeiffer, Jonas  and
      Vuli{\'c}, Ivan  and
      Gurevych, Iryna  and
      Ruder, Sebastian",
    editor = "Moens, Marie-Francine  and
      Huang, Xuanjing  and
      Specia, Lucia  and
      Yih, Scott Wen-tau",
    booktitle = "Proceedings of the 2021 Conference on Empirical Methods in Natural Language Processing",
    month = nov,
    year = "2021",
    address = "Online and Punta Cana, Dominican Republic",
    publisher = "Association for Computational Linguistics",
    url = "https://aclanthology.org/2021.emnlp-main.800/",
    doi = "10.18653/v1/2021.emnlp-main.800",
    pages = "10186--10203"
}

@inproceedings{lucas-etal-2024-grammar,
    title = "Grammar-based Data Augmentation for Low-Resource Languages: The Case of {G}uarani-{S}panish Neural Machine Translation",
    author = {Lucas, Agust{\'i}n  and
      Balad{\'o}n, Alexis  and
      Pardi{\~n}as, Victoria  and
      Ag{\"u}ero-Torales, Marvin  and
      G{\'o}ngora, Santiago  and
      Chiruzzo, Luis},
    editor = "Duh, Kevin  and
      Gomez, Helena  and
      Bethard, Steven",
    booktitle = "Proceedings of the 2024 Conference of the {N}orth {A}merican Chapter of the {A}ssociation for {C}omputational {L}inguistics: Human Language Technologies (Volume 1: Long Papers)",
    month = jun,
    year = "2024",
    address = "Mexico City, Mexico",
    publisher = "Association for Computational Linguistics",
    url = "https://aclanthology.org/2024.naacl-long.354/",
    doi = "10.18653/v1/2024.naacl-long.354",
    pages = "6385--6397"
}

@misc{abdulmumin2024correctingfloresevaluationdataset,
      title={Correcting FLORES Evaluation Dataset for Four African Languages}, 
      author={Idris Abdulmumin and Sthembiso Mkhwanazi and Mahlatse S. Mbooi and Shamsuddeen Hassan Muhammad and Ibrahim Said Ahmad and Neo Putini and Miehleketo Mathebula and Matimba Shingange and Tajuddeen Gwadabe and Vukosi Marivate},
      year={2024},
      eprint={2409.00626},
      archivePrefix={arXiv},
      primaryClass={cs.CL},
      url={https://arxiv.org/abs/2409.00626}, 
}

@inproceedings{de-gibert-etal-2025-findings,
    title = "Findings of the {A}mericas{NLP} 2025 Shared Tasks on Machine Translation, Creation of Educational Material, and Translation Metrics for Indigenous Languages of the {A}mericas",
    author = {De Gibert, Ona  and
      Pugh, Robert  and
      Marashian, Ali  and
      Vazquez, Raul  and
      Ebrahimi, Abteen  and
      Denisov, Pavel  and
      Rice, Enora  and
      Gow-Smith, Edward  and
      Prieto, Juan  and
      Robles, Melissa  and
      Manrique, Rub{\'e}n  and
      Moreno, Oscar  and
      Lino, Angel  and
      Coto-Solano, Rolando  and
      Alvarez, Aldo  and
      Ag{\"u}ero-Torales, Marvin  and
      Ortega, John E.  and
      Chiruzzo, Luis  and
      Oncevay, Arturo  and
      Rijhwani, Shruti  and
      von der Wense, Katharina  and
      Mager, Manuel},
    editor = "Mager, Manuel  and
      Ebrahimi, Abteen  and
      Pugh, Robert  and
      Rijhwani, Shruti  and
      von der Wense, Katharina  and
      Chiruzzo, Luis  and
      Coto-Solano, Rolando  and
      Oncevay, Arturo",
    booktitle = "Proceedings of the Fifth Workshop on {NLP} for Indigenous Languages of the {A}mericas ({A}mericas{NLP})",
    month = may,
    year = "2025",
    address = "Albuquerque, New Mexico",
    publisher = "Association for Computational Linguistics",
    url = "https://aclanthology.org/2025.americasnlp-1.16/",
    doi = "10.18653/v1/2025.americasnlp-1.16",
    pages = "134--152",
    ISBN = "979-8-89176-236-7"
}

@inbook{zhao-etal-2026-less-language,
author = {Zhao, Weixiang and Guo, Jiahe and Deng, Yang and Wu, Tongtong and Zhang, Wenxuan and Hu, Yulin and Sui, Xingyu and Zhao, Yanyan and Che, Wanxiang and Qin, Bing and Chua, Tat-Seng and Liu, Ting},
title = {When less language is more: language-reasoning disentanglement makes LLMs better multilingual reasoners},
year = {2026},
publisher = {Curran Associates Inc.},
address = {Red Hook, NY, USA},
url = {https://doi.org/10.52202/085713-1290},
booktitle = {Proceedings of the 39th International Conference on Neural Information Processing Systems},
articleno = {1160},
numpages = {35}
}

@inproceedings{ebrahimi2023findings,
  title={Findings of the second americasnlp competition on speech-to-text translation},
  author={Ebrahimi, Abteen and Mager, Manuel and Wiemerslage, Adam and Denisov, Pavel and Oncevay, Arturo and Liu, Danni and Koneru, Sai and Ugan, Enes Yavuz and Li, Zhaolin and Niehues, Jan and others},
  booktitle={NeurIPS 2022 Competition Track},
  pages={217--232},
  year={2023},
  organization={PMLR}
}

@inproceedings{aksenova-etal-2021-might,
    title = "How Might We Create Better Benchmarks for Speech Recognition?",
    author = {Aks{\"e}nova, Al{\"e}na  and
      van Esch, Daan  and
      Flynn, James  and
      Golik, Pavel},
    editor = "Church, Kenneth  and
      Liberman, Mark  and
      Kordoni, Valia",
    booktitle = "Proceedings of the 1st Workshop on Benchmarking: Past, Present and Future",
    month = aug,
    year = "2021",
    address = "Online",
    publisher = "Association for Computational Linguistics",
    url = "https://aclanthology.org/2021.bppf-1.4/",
    doi = "10.18653/v1/2021.bppf-1.4",
    pages = "22--34"
}

@book{estigarribia2020grammar,
  title={A grammar of Paraguayan Guarani},
  author={Estigarribia, Bruno},
  year={2020},
  publisher={UCL press},
  doi={10.14324/111.9781787352872}
}

@inproceedings{mager-etal-2022-bpe,
    title = "{BPE} vs. Morphological Segmentation: A Case Study on Machine Translation of Four Polysynthetic Languages",
    author = "Mager, Manuel  and
      Oncevay, Arturo  and
      Mager, Elisabeth  and
      Kann, Katharina  and
      Vu, Thang",
    editor = "Muresan, Smaranda  and
      Nakov, Preslav  and
      Villavicencio, Aline",
    booktitle = "Findings of the {A}ssociation for {C}omputational {L}inguistics: {ACL} 2022",
    month = may,
    year = "2022",
    address = "Dublin, Ireland",
    publisher = "Association for Computational Linguistics",
    url = "https://aclanthology.org/2022.findings-acl.78/",
    doi = "10.18653/v1/2022.findings-acl.78",
    pages = "961--971"
}

@inproceedings{qin-etal-2023-cross,
    title = "Cross-lingual Prompting: Improving Zero-shot Chain-of-Thought Reasoning across Languages",
    author = "Qin, Libo  and
      Chen, Qiguang  and
      Wei, Fuxuan  and
      Huang, Shijue  and
      Che, Wanxiang",
    editor = "Bouamor, Houda  and
      Pino, Juan  and
      Bali, Kalika",
    booktitle = "Proceedings of the 2023 Conference on Empirical Methods in Natural Language Processing",
    month = dec,
    year = "2023",
    address = "Singapore",
    publisher = "Association for Computational Linguistics",
    url = "https://aclanthology.org/2023.emnlp-main.163/",
    doi = "10.18653/v1/2023.emnlp-main.163",
    pages = "2695--2709"
}

@inproceedings{kocmi-etal-2024-findings,
    title = "Findings of the {WMT}24 General Machine Translation Shared Task: The {LLM} Era Is Here but {MT} Is Not Solved Yet",
    author = "Kocmi, Tom  and
      Avramidis, Eleftherios  and
      Bawden, Rachel  and
      Bojar, Ond{\v{r}}ej  and
      Dvorkovich, Anton  and
      Federmann, Christian  and
      Fishel, Mark  and
      Freitag, Markus  and
      Gowda, Thamme  and
      Grundkiewicz, Roman  and
      Haddow, Barry  and
      Karpinska, Marzena  and
      Koehn, Philipp  and
      Marie, Benjamin  and
      Monz, Christof  and
      Murray, Kenton  and
      Nagata, Masaaki  and
      Popel, Martin  and
      Popovi{\'c}, Maja  and
      Shmatova, Mariya  and
      Steingr{\'i}msson, Steinth{\'o}r  and
      Zouhar, Vil{\'e}m",
    editor = "Haddow, Barry  and
      Kocmi, Tom  and
      Koehn, Philipp  and
      Monz, Christof",
    booktitle = "Proceedings of the Ninth Conference on Machine Translation",
    month = nov,
    year = "2024",
    address = "Miami, Florida, USA",
    publisher = "Association for Computational Linguistics",
    url = "https://aclanthology.org/2024.wmt-1.1/",
    doi = "10.18653/v1/2024.wmt-1.1",
    pages = "1--46"
}

@article{wang2025uncovering,
  title={Uncovering inequalities in new knowledge learning by large language models across different languages},
  author={Wang, Chenglong and Tang, Haoyu and Yang, Xiyuan and Xie, Yueqi and Suh, Jina and Sitaram, Sunayana and Huang, Junming and Xie, Yu and Zhao, Pengjun and Gong, Zhaoya and others},
  journal={Proceedings of the National Academy of Sciences},
  volume={122},
  number={51},
  pages={e2514626122},
  year={2025},
  publisher={National Academy of Sciences}
}

@article{akindotuni2025resource,
  title={Resource asymmetry in multilingual NLP: A comprehensive review and critique},
  author={Akindotuni, Doyin},
  journal={Journal of Computer and Communications},
  volume={13},
  number={7},
  pages={14--47},
  year={2025}
}

\appendix
\section{Performance of Models Across Prompt Conditions on Guarani and Spanish Mathematical Problems}\label{sec:appendix}

The appendix presents the complete prompt-level accuracy results for each evaluated model, language, and dataset. The tables report the number and proportion of correct responses for each prompt condition, together with 95\% Wilson intervals and the paired Spanish–Guarani accuracy difference where both language responses were available for the same problem. As mentioned before, these results are descriptive and exploratory, given the limited number of problems in each dataset.

\begin{table}[p]
\centering
\begin{threeparttable}
\small
\caption{Accuracy by model, prompt, and language in the \textit{Elementary} dataset.}
\label{tab_accuracy-model-dataset-prompt-elementary}
\begin{tabular}{llccc}
\toprule
Model & Prompt & Spanish accuracy\textsuperscript{*} & Guarani accuracy & Difference (pp; n)\textsuperscript{†}\\
\midrule
Gemini 3.5 Flash & Minimal & 10/10 (100.0\%; 72.2-100.0) & 7/10 (70.0\%; 39.7-89.2) & +30.0; 10 \\
 & Standard & 10/10 (100.0\%; 72.2-100.0) & 9/10 (90.0\%; 59.6-98.2) & +10.0; 10 \\
 & Cross-language pivot & 10/10 (100.0\%; 72.2-100.0) & 9/10 (90.0\%; 59.6-98.2) & +10.0; 10 \\
 & Semantic interpretation & 10/10 (100.0\%; 72.2-100.0) & 9/10 (90.0\%; 59.6-98.2) & +10.0; 10 \\
 & Vocabulary aid & 10/10 (100.0\%; 72.2-100.0) & 9/10 (90.0\%; 59.6-98.2) & +10.0; 10 \\
 & Few-shot & 10/10 (100.0\%; 72.2-100.0) & 9/10 (90.0\%; 59.6-98.2) & +10.0; 10 \\
 & Reasoning-type hint & 10/10 (100.0\%; 72.2-100.0) & 8/10 (80.0\%; 49.0-94.3) & +20.0; 10 \\
Mistral Large 3 & Minimal & 10/10 (100.0\%; 72.2-100.0) & 4/10 (40.0\%; 16.8-68.7) & +60.0; 10 \\
 & Standard & 10/10 (100.0\%; 72.2-100.0) & 5/10 (50.0\%; 23.7-76.3) & +50.0; 10 \\
 & Cross-language pivot & 10/10 (100.0\%; 72.2-100.0) & 4/10 (40.0\%; 16.8-68.7) & +60.0; 10 \\
 & Semantic interpretation & 10/10 (100.0\%; 72.2-100.0) & 4/10 (40.0\%; 16.8-68.7) & +60.0; 10 \\
 & Vocabulary aid & 10/10 (100.0\%; 72.2-100.0) & 6/10 (60.0\%; 31.3-83.2) & +40.0; 10 \\
 & Few-shot & 10/10 (100.0\%; 72.2-100.0) & 5/10 (50.0\%; 23.7-76.3) & +50.0; 10 \\
 & Reasoning-type hint & 10/10 (100.0\%; 72.2-100.0) & 3/10 (30.0\%; 10.8-60.3) & +70.0; 10 \\
Grok 4.1 Fast & Minimal & 10/10 (100.0\%; 72.2-100.0) & 1/10 (10.0\%; 1.8-40.4) & +90.0; 10 \\
 & Standard & 10/10 (100.0\%; 72.2-100.0) & 2/10 (20.0\%; 5.7-51.0) & +80.0; 10 \\
 & Cross-language pivot & 9/10 (90.0\%; 59.6-98.2) & 2/10 (20.0\%; 5.7-51.0) & +70.0; 10 \\
 & Semantic interpretation & 9/10 (90.0\%; 59.6-98.2) & 2/10 (20.0\%; 5.7-51.0) & +70.0; 10 \\
 & Vocabulary aid & 9/10 (90.0\%; 59.6-98.2) & 4/10 (40.0\%; 16.8-68.7) & +50.0; 10 \\
 & Few-shot & 10/10 (100.0\%; 72.2-100.0) & 3/10 (30.0\%; 10.8-60.3) & +70.0; 10 \\
 & Reasoning-type hint & 10/10 (100.0\%; 72.2-100.0) & 2/10 (20.0\%; 5.7-51.0) & +80.0; 10 \\
GPT-4o mini & Minimal & 10/10 (100.0\%; 72.2-100.0) & 3/10 (30.0\%; 10.8-60.3) & +70.0; 10 \\
 & Standard & 10/10 (100.0\%; 72.2-100.0) & 2/10 (20.0\%; 5.7-51.0) & +80.0; 10 \\
 & Cross-language pivot & 10/10 (100.0\%; 72.2-100.0) & 2/10 (20.0\%; 5.7-51.0) & +80.0; 10 \\
 & Semantic interpretation & 10/10 (100.0\%; 72.2-100.0) & 2/10 (20.0\%; 5.7-51.0) & +80.0; 10 \\
 & Vocabulary aid & 10/10 (100.0\%; 72.2-100.0) & 3/10 (30.0\%; 10.8-60.3) & +70.0; 10 \\
 & Few-shot & 9/10 (90.0\%; 59.6-98.2) & 2/10 (20.0\%; 5.7-51.0) & +70.0; 10 \\
 & Reasoning-type hint & 10/10 (100.0\%; 72.2-100.0) & 2/10 (20.0\%; 5.7-51.0) & +80.0; 10 \\
Llama 3.3 70B & Minimal & 10/10 (100.0\%; 72.2-100.0) & 2/10 (20.0\%; 5.7-51.0) & +80.0; 10 \\
 & Standard & 10/10 (100.0\%; 72.2-100.0) & 0/10 (0.0\%; 0.0-27.8) & +100.0; 10 \\
 & Cross-language pivot & 10/10 (100.0\%; 72.2-100.0) & 1/10 (10.0\%; 1.8-40.4) & +90.0; 10 \\
 & Semantic interpretation & 10/10 (100.0\%; 72.2-100.0) & 2/10 (20.0\%; 5.7-51.0) & +80.0; 10 \\
 & Vocabulary aid & 9/10 (90.0\%; 59.6-98.2) & 3/10 (30.0\%; 10.8-60.3) & +60.0; 10 \\
 & Few-shot & 10/10 (100.0\%; 72.2-100.0) & 4/10 (40.0\%; 16.8-68.7) & +60.0; 10 \\
 & Reasoning-type hint & 9/10 (90.0\%; 59.6-98.2) & 2/10 (20.0\%; 5.7-51.0) & +70.0; 10 \\
\bottomrule
\end{tabular}
\begin{tablenotes}[flushleft]
\small
\item \textsuperscript{*} Accuracy is the number of correct answers divided by the number of successful API responses. A successful response means the provider returned a model response, whether or not the answer was correct or parseable as JSON. Provider request failures are excluded from the accuracy denominators. In parentheses, the Wilson intervals describe the uncertainty of the estimated accuracy.
\item \textsuperscript{†} Paired differences use only problems with evaluable responses in both languages.
\end{tablenotes}
\end{threeparttable}
\end{table}

\begin{table}[p]
\centering
\begin{threeparttable}
\small
\caption{Accuracy by model, prompt, and language in the \textit{K3 Elementary} dataset.}
\label{tab_accuracy-model-dataset-prompt-k3elementary}
\begin{tabular}{llccc}
\toprule
Model & Prompt & Spanish accuracy\textsuperscript{*} & Guarani accuracy & Difference (pp; n)\textsuperscript{†}\\
\midrule
Gemini 3.5 Flash & Minimal & 20/20 (100.0\%; 83.9--100.0) & 20/20 (100.0\%; 83.9--100.0) & +0.0; 20 \\
 & Standard & 20/20 (100.0\%; 83.9--100.0) & 20/20 (100.0\%; 83.9--100.0) & +0.0; 20 \\
 & Cross-language pivot & 20/20 (100.0\%; 83.9--100.0) & 19/20 (95.0\%; 76.4--99.1) & +5.0; 20 \\
 & Semantic interpretation & 19/20 (95.0\%; 76.4--99.1) & 18/20 (90.0\%; 69.9--97.2) & +5.0; 20 \\
 & Vocabulary aid & 19/20 (95.0\%; 76.4--99.1) & 20/20 (100.0\%; 83.9--100.0) & -5.0; 20 \\
 & Few-shot & 20/20 (100.0\%; 83.9--100.0) & 20/20 (100.0\%; 83.9--100.0) & +0.0; 20 \\
 & Reasoning-type hint & 20/20 (100.0\%; 83.9--100.0) & 20/20 (100.0\%; 83.9--100.0) & +0.0; 20 \\
Mistral Large 3 & Minimal & 20/20 (100.0\%; 83.9--100.0) & 8/20 (40.0\%; 21.9--61.3) & +60.0; 20 \\
 & Standard & 19/20 (95.0\%; 76.4--99.1) & 6/20 (30.0\%; 14.5--51.9) & +65.0; 20 \\
 & Cross-language pivot & 20/20 (100.0\%; 83.9--100.0) & 8/19 (42.1\%; 23.1--63.7) & +57.9; 19 \\
 & Semantic interpretation & 19/20 (95.0\%; 76.4--99.1) & 5/20 (25.0\%; 11.2--46.9) & +70.0; 20 \\
 & Vocabulary aid & 20/20 (100.0\%; 83.9--100.0) & 5/20 (25.0\%; 11.2--46.9) & +75.0; 20 \\
 & Few-shot & 20/20 (100.0\%; 83.9--100.0) & 10/20 (50.0\%; 29.9--70.1) & +50.0; 20 \\
 & Reasoning-type hint & 20/20 (100.0\%; 83.9--100.0) & 9/20 (45.0\%; 25.8--65.8) & +55.0; 20 \\
Grok 4.1 Fast & Minimal & 20/20 (100.0\%; 83.9--100.0) & 5/20 (25.0\%; 11.2--46.9) & +75.0; 20 \\
 & Standard & 20/20 (100.0\%; 83.9--100.0) & 5/20 (25.0\%; 11.2--46.9) & +75.0; 20 \\
 & Cross-language pivot & 20/20 (100.0\%; 83.9--100.0) & 5/20 (25.0\%; 11.2--46.9) & +75.0; 20 \\
 & Semantic interpretation & 20/20 (100.0\%; 83.9--100.0) & 5/20 (25.0\%; 11.2--46.9) & +75.0; 20 \\
 & Vocabulary aid & 20/20 (100.0\%; 83.9--100.0) & 6/20 (30.0\%; 14.5--51.9) & +70.0; 20 \\
 & Few-shot & 20/20 (100.0\%; 83.9--100.0) & 5/20 (25.0\%; 11.2--46.9) & +75.0; 20 \\
 & Reasoning-type hint & 20/20 (100.0\%; 83.9--100.0) & 5/20 (25.0\%; 11.2--46.9) & +75.0; 20 \\
GPT-4o mini & Minimal & 20/20 (100.0\%; 83.9--100.0) & 4/20 (20.0\%; 8.1--41.6) & +80.0; 20 \\
 & Standard & 20/20 (100.0\%; 83.9--100.0) & 5/20 (25.0\%; 11.2--46.9) & +75.0; 20 \\
 & Cross-language pivot & 20/20 (100.0\%; 83.9--100.0) & 6/20 (30.0\%; 14.5--51.9) & +70.0; 20 \\
 & Semantic interpretation & 19/20 (95.0\%; 76.4--99.1) & 6/20 (30.0\%; 14.5--51.9) & +65.0; 20 \\
 & Vocabulary aid & 19/20 (95.0\%; 76.4--99.1) & 7/20 (35.0\%; 18.1--56.7) & +60.0; 20 \\
 & Few-shot & 20/20 (100.0\%; 83.9--100.0) & 7/20 (35.0\%; 18.1--56.7) & +65.0; 20 \\
 & Reasoning-type hint & 20/20 (100.0\%; 83.9--100.0) & 7/20 (35.0\%; 18.1--56.7) & +65.0; 20 \\
Llama 3.3 70B & Minimal & 19/20 (95.0\%; 76.4--99.1) & 6/20 (30.0\%; 14.5--51.9) & +65.0; 20 \\
 & Standard & 20/20 (100.0\%; 83.9--100.0) & 0/20 (0.0\%; 0.0--16.1) & +100.0; 20 \\
 & Cross-language pivot & 19/20 (95.0\%; 76.4--99.1) & 0/20 (0.0\%; 0.0--16.1) & +95.0; 20 \\
 & Semantic interpretation & 18/20 (90.0\%; 69.9--97.2) & 3/20 (15.0\%; 5.2--36.0) & +75.0; 20 \\
 & Vocabulary aid & 19/20 (95.0\%; 76.4--99.1) & 4/20 (20.0\%; 8.1--41.6) & +75.0; 20 \\
 & Few-shot & 15/20 (75.0\%; 53.1--88.8) & 9/20 (45.0\%; 25.8--65.8) & +30.0; 20 \\
 & Reasoning-type hint & 20/20 (100.0\%; 83.9--100.0) & 0/20 (0.0\%; 0.0--16.1) & +100.0; 20 \\
\bottomrule
\end{tabular}
\begin{tablenotes}[flushleft]
\small
\item \textsuperscript{*} Accuracy is the number of correct answers divided by the number of successful API responses. A successful response means the provider returned a model response, whether or not the answer was correct or parseable as JSON. Provider request failures are excluded from the accuracy denominators. In parentheses, the Wilson intervals describe the uncertainty of the estimated accuracy.
\item \textsuperscript{†} Paired differences use only problems with evaluable responses in both languages.
\end{tablenotes}
\end{threeparttable}
\end{table}

\begin{table}[p]
\centering
\begin{threeparttable}
\small
\caption{Accuracy by model, prompt, and language in the \textit{Junior High School} dataset.}
\label{tab_accuracy-model-dataset-prompt-juniorhs}
\begin{tabular}{llccc}
\toprule
Model & Prompt & Spanish accuracy\textsuperscript{*} & Guarani accuracy & Difference (pp; n)\textsuperscript{†}\\
\midrule
Gemini 3.5 Flash & Minimal & 9/10 (90.0\%; 59.6--98.2) & 8/10 (80.0\%; 49.0--94.3) & +10.0; 10 \\
 & Standard & 7/10 (70.0\%; 39.7--89.2) & 7/10 (70.0\%; 39.7--89.2) & +0.0; 10 \\
 & Cross-language pivot & 9/10 (90.0\%; 59.6--98.2) & 8/10 (80.0\%; 49.0--94.3) & +10.0; 10 \\
 & Semantic interpretation & 10/10 (100.0\%; 72.2--100.0) & 10/10 (100.0\%; 72.2--100.0) & +0.0; 10 \\
 & Vocabulary aid & 8/10 (80.0\%; 49.0--94.3) & 7/10 (70.0\%; 39.7--89.2) & +10.0; 10 \\
 & Few-shot & 10/10 (100.0\%; 72.2--100.0) & 9/10 (90.0\%; 59.6--98.2) & +10.0; 10 \\
 & Reasoning-type hint & 9/10 (90.0\%; 59.6--98.2) & 8/10 (80.0\%; 49.0--94.3) & +10.0; 10 \\
Mistral Large 3 & Minimal & 7/10 (70.0\%; 39.7--89.2) & 4/10 (40.0\%; 16.8--68.7) & +30.0; 10 \\
 & Standard & 7/10 (70.0\%; 39.7--89.2) & 2/10 (20.0\%; 5.7--51.0) & +50.0; 10 \\
 & Cross-language pivot & 7/10 (70.0\%; 39.7--89.2) & 4/10 (40.0\%; 16.8--68.7) & +30.0; 10 \\
 & Semantic interpretation & 5/10 (50.0\%; 23.7--76.3) & 4/10 (40.0\%; 16.8--68.7) & +10.0; 10 \\
 & Vocabulary aid & 6/10 (60.0\%; 31.3--83.2) & 7/10 (70.0\%; 39.7--89.2) & -10.0; 10 \\
 & Few-shot & 5/10 (50.0\%; 23.7--76.3) & 7/10 (70.0\%; 39.7--89.2) & -20.0; 10 \\
 & Reasoning-type hint & 7/10 (70.0\%; 39.7--89.2) & 6/10 (60.0\%; 31.3--83.2) & +10.0; 10 \\
Grok 4.1 Fast & Minimal & 7/10 (70.0\%; 39.7--89.2) & 5/10 (50.0\%; 23.7--76.3) & +20.0; 10 \\
 & Standard & 7/10 (70.0\%; 39.7--89.2) & 5/10 (50.0\%; 23.7--76.3) & +20.0; 10 \\
 & Cross-language pivot & 5/10 (50.0\%; 23.7--76.3) & 5/10 (50.0\%; 23.7--76.3) & +0.0; 10 \\
 & Semantic interpretation & 7/10 (70.0\%; 39.7--89.2) & 6/10 (60.0\%; 31.3--83.2) & +10.0; 10 \\
 & Vocabulary aid & 7/10 (70.0\%; 39.7--89.2) & 4/10 (40.0\%; 16.8--68.7) & +30.0; 10 \\
 & Few-shot & 5/10 (50.0\%; 23.7--76.3) & 6/10 (60.0\%; 31.3--83.2) & -10.0; 10 \\
 & Reasoning-type hint & 9/10 (90.0\%; 59.6--98.2) & 6/10 (60.0\%; 31.3--83.2) & +30.0; 10 \\
GPT-4o mini & Minimal & 4/10 (40.0\%; 16.8--68.7) & 4/10 (40.0\%; 16.8--68.7) & +0.0; 10 \\
 & Standard & 3/10 (30.0\%; 10.8--60.3) & 4/10 (40.0\%; 16.8--68.7) & -10.0; 10 \\
 & Cross-language pivot & 4/10 (40.0\%; 16.8--68.7) & 6/10 (60.0\%; 31.3--83.2) & -20.0; 10 \\
 & Semantic interpretation & 4/10 (40.0\%; 16.8--68.7) & 5/10 (50.0\%; 23.7--76.3) & -10.0; 10 \\
 & Vocabulary aid & 3/10 (30.0\%; 10.8--60.3) & 3/10 (30.0\%; 10.8--60.3) & +0.0; 10 \\
 & Few-shot & 5/10 (50.0\%; 23.7--76.3) & 4/10 (40.0\%; 16.8--68.7) & +10.0; 10 \\
 & Reasoning-type hint & 4/10 (40.0\%; 16.8--68.7) & 5/10 (50.0\%; 23.7--76.3) & -10.0; 10 \\
Llama 3.3 70B & Minimal & 7/10 (70.0\%; 39.7--89.2) & 3/10 (30.0\%; 10.8--60.3) & +40.0; 10 \\
 & Standard & 6/10 (60.0\%; 31.3--83.2) & 0/10 (0.0\%; 0.0--27.8) & +60.0; 10 \\
 & Cross-language pivot & 5/10 (50.0\%; 23.7--76.3) & 1/10 (10.0\%; 1.8--40.4) & +40.0; 10 \\
 & Semantic interpretation & 6/10 (60.0\%; 31.3--83.2) & 3/10 (30.0\%; 10.8--60.3) & +30.0; 10 \\
 & Vocabulary aid & 7/10 (70.0\%; 39.7--89.2) & 2/10 (20.0\%; 5.7--51.0) & +50.0; 10 \\
 & Few-shot & 3/10 (30.0\%; 10.8--60.3) & 4/10 (40.0\%; 16.8--68.7) & -10.0; 10 \\
 & Reasoning-type hint & 7/10 (70.0\%; 39.7--89.2) & 3/10 (30.0\%; 10.8--60.3) & +40.0; 10 \\
\bottomrule
\end{tabular}
\begin{tablenotes}[flushleft]
\small
\item \textsuperscript{*} Accuracy is the number of correct answers divided by the number of successful API responses. A successful response means the provider returned a model response, whether or not the answer was correct or parseable as JSON. Provider request failures are excluded from the accuracy denominators. In parentheses, the Wilson intervals describe the uncertainty of the estimated accuracy.
\item \textsuperscript{†} Paired differences use only problems with evaluable responses in both languages.
\end{tablenotes}
\end{threeparttable}
\end{table}

\end{document}